\documentclass[11pt]{article}
\usepackage[a4paper,textwidth=31pc,textheight=228mm,centering]{geometry}

\newcommand{\authorOdaGiven}{Yuki}
\newcommand{\authorOdaFamily}{Oda}
\newcommand{\authorOda}{\authorOdaGiven{} \authorOdaFamily}
\newcommand{\authorOdaEmail}{yukioda@g.ecc.u-tokyo.ac.jp}

\newcommand{\authorIzumiGiven}{Kiyoshi}
\newcommand{\authorIzumiFamily}{Izumi}
\newcommand{\authorIzumi}{\authorIzumiGiven{} \authorIzumiFamily}
\newcommand{\authorIzumiEmail}{izumi@sys.t.u-tokyo.ac.jp}

\newcommand{\affilUTokyoOrg}{The University of Tokyo}

\newcommand{\affilUTokyoCity}{Tokyo}

\newcommand{\affilUTokyoCountry}{Japan}
{}
\usepackage[numbers,sort&compress]{natbib}
\usepackage{amsmath,amssymb,booktabs,pgfplots,graphicx,longtable,array,calc,adjustbox,placeins}
\usepackage{flafter}
\pgfplotsset{compat=1.18}
\providecommand{\tightlist}{\setlength{\itemsep}{0pt}\setlength{\parskip}{0pt}}
\newcommand{\tabeight}{\fontsize{8}{9.5}\selectfont}
\newcommand{\tabseven}{\fontsize{7}{8}\selectfont}

\newcommand{\hsc}[1]{\MakeUppercase{#1}}
\long\def\byvenue#1#2{\ifdim\textwidth<400pt #2\else #1\fi}
\newlength{\procw}\newlength{\proctitle}\newlength{\procbody}
\newcommand{\procmeasure}[2]{%
  \sbox0{\parbox[t]{\procw}{\tabseven\raggedright #1}}\ifdim\dimexpr\ht0+\dp0\relax>\proctitle\setlength{\proctitle}{\dimexpr\ht0+\dp0\relax}\fi
  \sbox0{\parbox[t]{\procw}{\tabseven\raggedright #2}}\ifdim\dimexpr\ht0+\dp0\relax>\procbody\setlength{\procbody}{\dimexpr\ht0+\dp0\relax}\fi}
\newcommand{\procbox}[2]{\parbox[t][\proctitle][t]{\procw}{\raggedright #1}\par\vspace{3pt}\parbox[t][\procbody][t]{\procw}{\raggedright #2}}
\makeatletter
\newif\ifwf@narrow
\newenvironment{widefloat}{\ifdim\textwidth<400pt\global\wf@narrowtrue\else\global\wf@narrowfalse\fi
  \ifwf@narrow\expandafter\@secondoftwo\else\expandafter\@firstoftwo\fi
  {\begin{table*}[t]}{\begin{landscape}\begin{table}[!htbp]}}%
 {\ifwf@narrow\expandafter\@secondoftwo\else\expandafter\@firstoftwo\fi
  {\end{table*}}{\end{table}\end{landscape}}}
\makeatother
\newlength{\ltgap}%
\newcommand{\ltcontinued}[1]{\multicolumn{#1}{l}{\textit{\tablename~\thetable{} (continued)}}\\}
\newcommand{\ltcontinues}[1]{\midrule\multicolumn{#1}{r}{\textit{Continued on next page}}\\}
\usepackage{pdflscape}
\makeatletter
\def\Url@OTnonTT{\do\<{\langle}\do\>{\mathbin{\rangle}}\do
  \_{\mbox{\fontfamily{cmtt}\fontsize{7}{7}\selectfont\char95}\penalty\@m}\do\|{\mid}\do\{{\lbrace}\do
  \}{\mathbin{\rbrace}}\do\\{\mathbin{\backslash}}\UrlTildeSpecial}
\@ifundefined{@tablecaption}{%
  \def\LT@makecaption#1#2#3{\LT@mcol\LT@cols c{\hbox to\z@{\hss\parbox[t]\linewidth{\normalsize
    \sbox\@tempboxa{#1{#2: }#3}\ifdim\wd\@tempboxa>\hsize #1{#2: }#3\else\hbox to\hsize{\hfil\box\@tempboxa\hfil}\fi
    \endgraf\vskip\belowcaptionskip}\hss}}}%
}{%
  \def\LT@makecaption#1#2#3{\LT@mcol\LT@cols c{\hbox to\z@{\hss\parbox[t]\linewidth{\@tablecaption{#2}{#3}%
    \vskip\belowcaptionskip}\hss}}}%
}
\makeatother
\newcommand{\papertitle}{Beyond Numerical Accuracy: Assessing the Temporal Resolution of LLM Recall in Government Bond Yields}
\usepackage{needspace,afterpage}
\providecommand{\yearsuffix}[1]{}
{}
\usepackage{microtype}
\usepackage[font=small,labelfont=bf]{caption}
\usepackage[hidelinks]{hyperref}
\newcommand{\closinglistpage}{\enlargethispage{\baselineskip}}
\newcommand{\supplementname}{the Supplementary Information}
\newcommand{\Supplementname}{The Supplementary Information}
\newcommand{\encSampleSeed}{20261202}
\newcommand{\encBootSeed}{20261204}
\newcommand{\encBootMain}{2,000}
\newcommand{\encSims}{500}

\newcommand{\encCells}{28}
\newcommand{\encDetected}{12}
\newcommand{\encUntestedND}{16}
\newcommand{\encSeedExact}{26}
\newcommand{\encBTwentyMatch}{28}

\newcommand{\encRankYRange}{2--4}
\newcommand{\encRankMRange}{2--6}
\newcommand{\encRankWRange}{10--15}
\newcommand{\encDfWRange}{6--11}

\newcommand{\encWorstNullMax}{5.8\%}

\newcommand{\encResAllWeekMidMax}{100.0\%}

\newcommand{\encConstPureEncMax}{0.2\%}

\newcommand{\encMonthEndDCMin}{10.4\%}
\newcommand{\encMonthEndDCMax}{77.8\%}
\newcommand{\encWeekIsoHPMin}{37.4\%}
\newcommand{\encWeekIsoHPMax}{100.0\%}
\newcommand{\encMonthEndEncMax}{3.2\%}

\newcommand{\encWeekMidRESMax}{100.0\%}

\newcommand{\encDailyEightJP}{64.0\%}

\newcommand{\encPostNullMax}{0.6\%}
\newcommand{\encShiftDailyTwoMax}{6.2\%}
\newcommand{\encShiftDailyTwoMin}{1.2\%}
\newcommand{\encCovJointIIDMin}{76.2\%}
\newcommand{\encCovJointARMin}{75.4\%}
\newcommand{\encCovMin}{91.0\%}
\newcommand{\encCovMax}{95.0\%}
\newcommand{\encCovJointMin}{75.4\%}
\newcommand{\encCovJointMax}{79.6\%}
\newcommand{\encWidenNeeded}{1.16}

\newcommand{\encOpusUSW}{0.65}
\newcommand{\encOpusUSWCI}{[0.46, 0.80]}
\newcommand{\encMiniUSW}{0.53}
\newcommand{\encMiniUSWCI}{[0.27, 0.70]}
\newcommand{\encOpusJPMAE}{1.0}
\newcommand{\encOpusUSMAE}{1.0}
\newcommand{\encMiniUSMAE}{1.0}

\newcommand{\encOpusJPW}{\ensuremath{-}0.03}
\newcommand{\encOpusJPWCI}{[\ensuremath{-}0.11, 0.05]}

\newcommand{\encOpusDEWThree}{0.108}

\newcommand{\encOpusDEWThreeCI}{[\ensuremath{-}0.004, 0.202]}

\newcommand{\encMiniJPMAE}{1.5}

\newcommand{\encMiniJPM}{0.02}
\newcommand{\encMiniJPMCI}{[\ensuremath{-}0.04, 0.09]}
\newcommand{\encMiniJPW}{\ensuremath{-}0.07}
\newcommand{\encMiniJPWCI}{[\ensuremath{-}0.28, 0.12]}

\newcommand{\encMiniFRPostVal}{0.124}

\newcommand{\encMiniFRPostCI}{[0.007, 0.203]}
\newcommand{\encMiniFRPostLvl}{\ensuremath{-}0.11}
\newcommand{\encMiniFRPostLvlCI}{[\ensuremath{-}0.52, 0.03]}

\newcommand{\encLlamaUSY}{0.33}
\newcommand{\encLlamaUSYCI}{[0.15, 0.48]}
\newcommand{\encLlamaDEY}{0.23}
\newcommand{\encLlamaDEYCI}{[0.06, 0.40]}
\newcommand{\encGemmaBigUSM}{0.18}
\newcommand{\encGemmaBigUSMCI}{[0.03, 0.28]}
\newcommand{\encGemmaSmallUSY}{0.19}
\newcommand{\encGemmaSmallUSYCI}{[0.06, 0.34]}

\newcommand{\encOpusDiffUSJP}{+0.68 [0.48, 0.82]}
\newcommand{\encOpusDiffUSDE}{+0.54 [0.31, 0.73]}
\newcommand{\encOpusDiffUSFR}{+0.55 [0.33, 0.66]}
\newcommand{\encMiniDiffUSJP}{+0.60 [0.28, 0.88]}
\newcommand{\encMiniDiffUSDE}{+0.48 [0.22, 0.67]}
\newcommand{\encMiniDiffUSFR}{+0.59 [0.07, 0.95]}

\newcommand{\encOpusJAUSW}{0.47}
\newcommand{\encOpusJAUSWCI}{[0.29, 0.60]}
\newcommand{\encOpusJPWSubPre}{\ensuremath{-}0.06}
\newcommand{\encOpusJPWSubPreCI}{[\ensuremath{-}0.14, 0.04]}
\newcommand{\encOpusJPWSubPost}{0.05}
\newcommand{\encOpusJPWSubPostCI}{[\ensuremath{-}0.11, 0.16]}
\newcommand{\encOpusJPWHi}{0.05}
\newcommand{\encOpusUSWLo}{0.46}

\newcommand{\encSDWJP}{0.92}
\newcommand{\encSDWUS}{3.09}
\newcommand{\encSDWDE}{2.65}
\newcommand{\encSDWFR}{3.02}

\newcommand{\encSeqChanged}{1}
\newcommand{\encSeqChangedCell}{gpt-oss-120b Japan}
\newcommand{\encGateZeroDecided}{0}
\newcommand{\encSingleW}{3}
\newcommand{\encOssJPW}{1.54 [0.16, 3.52]}
\newcommand{\encOssJPY}{\ensuremath{-}0.24 [\ensuremath{-}0.88, 0.21]}
\newcommand{\encPostWarnings}{1}

\newcommand{\encOpenMAEMin}{2.3}
\newcommand{\encOpenMAEMax}{72.0}
\newcommand{\encClosedMAEMax}{7.4}
\newcommand{\encCorpusUSJPRatio}{18}
\newcommand{\encCorpusUSDERatio}{43}
{}
\newcommand{\critPostNullMin}{3.2\%}
\newcommand{\critPostNullMax}{7.2\%}
\newcommand{\critOpenDetected}{4}
\newcommand{\critOpenND}{16}
\newcommand{\critJAChanges}{5}

\newcommand{\critOutsideWMax}{12.2\%}
\newcommand{\critOutsideMMax}{18.6\%}

\newcommand{\critWidenContrast}{1.43--1.46}

{}
\newcommand{\revCoarseJPMedAE}{0.48}
\newcommand{\revCoarseJPDC}{0.41}
\newcommand{\revOpusJPDC}{0.25}

\newcommand{\revAnchorTop}{0.88}
\newcommand{\revAnchorTopUS}{0.29}
\newcommand{\revOpusUSWLo}{0.46}
\newcommand{\revMiniUSWLo}{0.27}

\newcommand{\revAblDailyJPCal}{96.2\%}
\newcommand{\revAblDailyJPFull}{64.0\%}
\newcommand{\revAblPhaseNoPhase}{82.2\%}
\newcommand{\revAblPhaseWith}{5.2\%}

\newcommand{\revPairPhaseN}{36}

\newcommand{\revPairPhaseTot}{40}
\newcommand{\revPairPhaseMax}{79}
\newcommand{\revPairCalN}{25}
\newcommand{\revPairCalUp}{1}
\newcommand{\revPairCalTot}{40}
\newcommand{\revPairCalMax}{24}
\newcommand{\revPairPowerN}{14}

\newcommand{\revPairPowerTot}{16}
\newcommand{\revPairPowerMax}{38}
\newcommand{\revAblUSLoMin}{0.27}
\newcommand{\revAblOpusJPCal}{0.16~[0.04, 0.27]}
\newcommand{\revAblOpusJPFull}{$-$0.03~[$-$0.11, 0.05]}
\newcommand{\revOpusUSRho}{0.68~[0.49, 0.81]}
\newcommand{\revOpusUSKappa}{0.95~[0.86, 1.02]}

\newcommand{\revOpusJPRho}{$-$0.04~[$-$0.15, 0.08]}
\newcommand{\revOpusJPKappa}{0.70}
{}
\newcommand{\hoBlocks}{40}
\newcommand{\hoRequests}{3{,}360}
\newcommand{\hoFirstYear}{2011}
\newcommand{\hoLastYear}{2024}
\newcommand{\hoDates}{840}
\newcommand{\hoAskedBefore}{276}
\newcommand{\hoAfterPrimaryYears}{14}
\newcommand{\hoOpusUSW}{0.61}
\newcommand{\hoOpusUSWCI}{[0.41, 0.78]}
\newcommand{\hoOpusJPW}{0.04}
\newcommand{\hoOpusJPWCI}{[$-$0.13, 0.29]}
\newcommand{\hoOpusDiffUSJP}{0.57}
\newcommand{\hoOpusDiffUSJPCI}{[0.29, 0.79]}
\newcommand{\hoOpusSimDiffLo}{0.25}
\newcommand{\hoOpusUSLoMinAll}{0.41}
\newcommand{\hoMiniUSW}{0.44}
\newcommand{\hoMiniUSWCI}{[0.28, 0.57]}
\newcommand{\hoMiniJPW}{$-$0.03}
\newcommand{\hoMiniJPWCI}{[$-$0.18, 0.20]}
\newcommand{\hoMiniDiffUSJP}{0.47}
\newcommand{\hoMiniDiffUSJPCI}{[0.13, 0.70]}
\newcommand{\hoMiniSimDiffLo}{0.10}
\newcommand{\hoMiniUSLoMinAll}{0.28}

{}
\newcommand{\gptfUSW}{0.92}
\newcommand{\gptfUSWCI}{[0.83, 0.98]}
\newcommand{\gptfUSMAE}{0.0}
\newcommand{\gptfJPW}{0.02}
\newcommand{\gptfJPWCI}{[$-$0.07, 0.15]}
\newcommand{\gptfJPMAE}{0.8}
\newcommand{\gptfDEW}{0.34}
\newcommand{\gptfDEWCI}{[0.21, 0.47]}

\newcommand{\gptfUSWLo}{0.83}
\newcommand{\gptfDiffUSJP}{0.90 [0.75, 1.02]}
\newcommand{\gptfDiffUSDE}{0.58 [0.45, 0.72]}
\newcommand{\gptfDiffUSFR}{0.91 [0.77, 1.01]}

\newcommand{\gptfPostBlocks}{7}

\newcommand{\gptfJPTrimW}{0.13 [0.03, 0.24]}

\newcommand{\simCoef}{128}
\newcommand{\simMiniLoMin}{0.042}
\newcommand{\simMiniLoMax}{0.079}
\newcommand{\simGptfLoMin}{0.73}
\newcommand{\simWidenProfile}{2.0--2.3}
\newcommand{\allDetected}{16}
\newcommand{\simGptfDESchemes}{2}
{}
\newcommand{\mfRCRTThr}{$-$0.002}
\newcommand{\mfHPThr}{0.125}

\newcommand{\mfHPOut}{10.6\%}
\newcommand{\mfHPExtra}{10.9\%}
\newcommand{\mfHPCoarseMax}{10.9\%}
\newcommand{\mfResAllExtra}{100.0\%}
\newcommand{\mfRCRTCoarseMax}{4.8\%}
\newcommand{\mfVRNull}{7.0\%}
{}
\title{\papertitle}
\author{\authorOda\thanks{Corresponding author: \texttt{\authorOdaEmail}}
  \qquad \authorIzumi\thanks{\texttt{\authorIzumiEmail}}\\[4pt]
  \normalsize \affilUTokyoOrg, \affilUTokyoCity, \affilUTokyoCountry}
\date{}
\begin{document}
\maketitle
\begin{abstract}
Large language models (LLMs) used for forecasting and backtesting on historical financial data may already contain the outcomes, creating look-ahead bias. Recall probes assess this risk by querying a model for past values and scoring numerical error. For slowly moving series, however, a small error does not show that the answers track short-term movements, because interpolation between weekly values is already accurate. We propose the Resolution-Calibrated Recall Test (RCRT). From a single set of daily answers, RCRT removes the variation explained by specified annual, monthly, or weekly reconstructions from both the answers and the reference series, then estimates the regression slope of the answer residuals on the reference residuals with a block-bootstrap interval. We apply RCRT to ten-year government bond yields from four countries across eight models. Claude Opus 4.5 achieves the same median absolute error on U.S.\ and Japanese yields (\encOpusUSMAE~bp), yet its residual slope beyond weekly reconstructions is \encOpusUSW~\encOpusUSWCI{} for the United States versus \encOpusJPW~\encOpusJPWCI{} for Japan. For each of the three closed models, this slope is largest for U.S.\ yields, even relative to German and French yields with comparable variation beyond weekly reconstructions. The five open-weight models reach only coarser tiers or show no detection, and the U.S.--Japan contrast replicates on disjoint dates for the two closed models tested. Numerical accuracy alone can therefore conceal how finely a model's answers track a series; backtests relying on daily movements should test recall at that scale separately for each series and model.
{}
\end{abstract}
\section{Introduction}\label{sec:intro}
Large language models (LLMs) are increasingly used to forecast financial variables from text and numbers, and their value is commonly judged by a backtest: the model is run on historical data as if each forecast had been made in real time, and its simulated performance is taken as evidence of how it will perform in the future. This evidence is valid only if the forecasts do not draw on information from after each forecast date. An LLM trained on text written after the test period may instead have seen the outcomes it is asked to predict, so a strong backtest can reflect recall of the past rather than forecasting skill, a problem known as look-ahead bias \citep{glasserman2023,lopezlira2025,gao2025}. Researchers who report such backtests, and practitioners who rely on them to select models, therefore need to know what a model already remembers about the test period. A recall probe provides one check: it queries the model for historical values on specified dates and compares its answers with the published values.

For persistent series, numerical accuracy alone can be misleading. A government bond yield is the interest rate implied by the market price of a bond, and the ten-year yield serves as each country's benchmark long-term rate. Published every business day, it moves in small steps around a slowly changing level, so answers that use only coarse information can still achieve small numerical errors. In our Japanese sample, interpolating between weekly endpoints reproduces the daily ten-year yield with a median absolute error (MedAE) of \revCoarseJPMedAE~bp (1~bp equals 0.01 percentage points) without using any intermediate observations, a smaller error than Claude Opus 4.5, one of the models we evaluate, achieves on the same dates (\encOpusJPMAE~bp). A small error therefore does not show that date-elicited answers track day-to-day movements. The distinction matters in practice: a backtest trading on daily yield changes faces direct exposure when a model reproduces those changes, whereas a model capturing only broad levels raises a different concern.

\begin{figure}[!htb]\centering\begin{tikzpicture}\begin{axis}[width=0.68\textwidth,height=4.3cm,xtick={1,2,3,4},xticklabels={level,{beyond\\annual},{beyond\\monthly},{beyond\\weekly}},tick label style={font=\tabeight},x tick label style={align=center},xmin=0.6,xmax=4.4,ymin=-0.2,ymax=1.1,ytick={0,0.5,1.0},ylabel={slope},ylabel style={font=\small},legend style={font=\tabeight,at={(0.5,-0.26)},anchor=north,draw=none,fill=none,legend columns=1},legend cell align=left]
\addplot[black!40,dashed,domain=0.6:4.4,forget plot] {0};
\addplot[black!15,dotted,domain=0.6:4.4,forget plot] {1};
\addplot[color=red!75!black,mark=square*,mark options={solid,fill=red!75!black},mark size=1.8pt,thick,error bars/.cd,y dir=both,y explicit,error bar style={solid},error mark options={solid}] coordinates {(0.94,1.004) += (0,0.004) -= (0,0.003) (1.94,0.889) += (0,0.040) -= (0,0.050) (2.94,0.838) += (0,0.054) -= (0,0.090) (3.94,0.651) += (0,0.152) -= (0,0.193)};\addlegendentry{U.S.: MedAE 1.0 bp, MeanAE 1.7 bp}
\addplot[color=blue!75!black,mark=*,mark options={solid,fill=blue!75!black},mark size=1.8pt,thick,dashed,error bars/.cd,y dir=both,y explicit,error bar style={solid},error mark options={solid}] coordinates {(1.06,0.991) += (0,0.007) -= (0,0.009) (2.06,0.555) += (0,0.159) -= (0,0.165) (3.06,0.275) += (0,0.110) -= (0,0.113) (4.06,-0.028) += (0,0.082) -= (0,0.077)};\addlegendentry{Japan: MedAE 1.0 bp, MeanAE 1.4 bp}\end{axis}\end{tikzpicture}\caption{Opus 4.5's answers for U.S.\ and Japanese ten-year yields have the same median absolute error, yet alignment beyond weekly reconstructions is detected only for its U.S.\ answers. Each point is the slope of the answers on the reference, either across block means (level) or on the part of each 21-day block left after removing the specified annual, monthly, or weekly reconstructions (Section~\ref{sec:rcrt}). A slope of 0 indicates no alignment beyond the removed reconstructions, and exact reproduction gives 1 (a slope of 1 does not by itself imply exact reproduction); bars are 95\% whole-block bootstrap intervals over 60 blocks per series.}\label{fig:teaser}\end{figure}
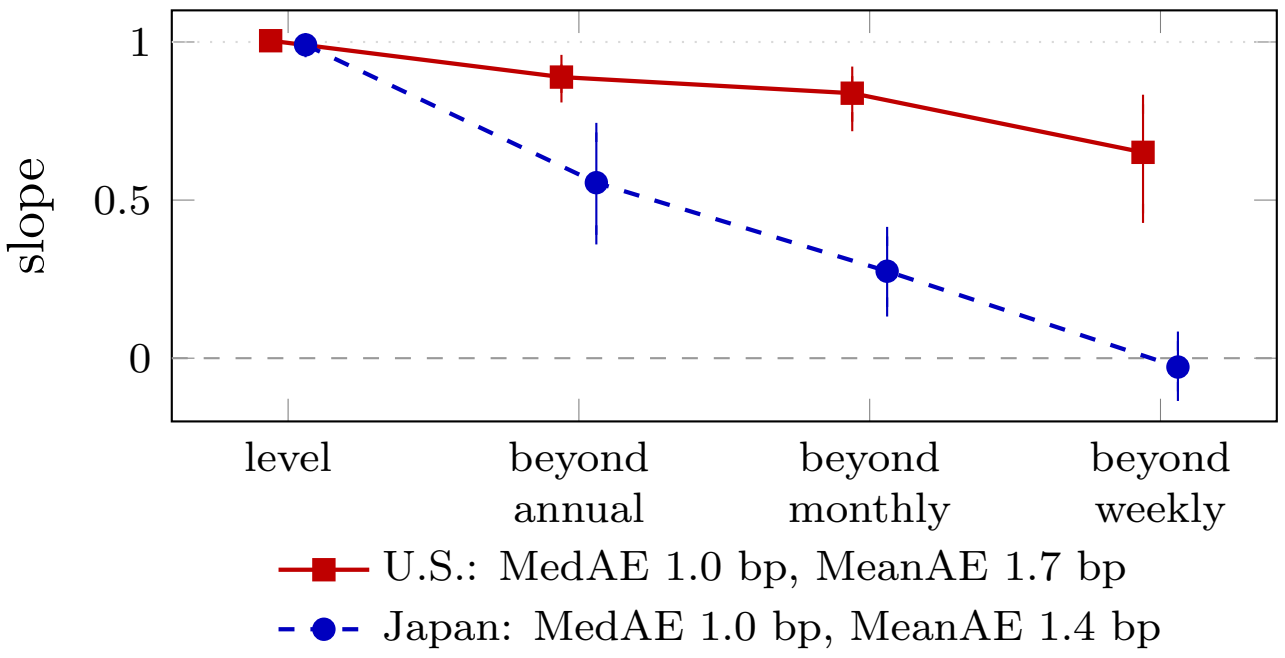
{}
We use the term \emph{temporal resolution} to denote how finely a model's answers track a historical series. Operationally, we measure it as the alignment that remains after removing specified annual, monthly, or weekly reconstructions of the series, and we address two research questions:
\begin{itemize}\tightlist
\item \textbf{RQ1.} Do numerical accuracy and temporal resolution diverge? That is, can answers with the same numerical error differ in how closely they track the series beyond coarse reconstructions?
\item \textbf{RQ2.} Does temporal resolution vary across countries and across models?
\end{itemize}
Figure~\ref{fig:teaser} previews the answer to RQ1. Claude Opus 4.5 (Opus 4.5) produces answers for U.S.\ and Japanese ten-year yields with the same MedAE (\encOpusUSMAE~bp). Once weekly reconstructions are removed, however, the residual slope of its answers on the reference series is \encOpusUSW~\encOpusUSWCI{} for the United States versus \encOpusJPW~\encOpusJPWCI{} for Japan.

\Needspace{5\baselineskip}
This paper makes two contributions.
\begin{itemize}\tightlist
\item \textbf{A method for measuring temporal resolution.} The Resolution-Calibrated Recall Test (RCRT) uses a single set of daily answers to measure alignment at progressively finer scales. At each scale, it removes the same coarse reconstructions from both the answers and the reference series, then estimates the regression slope of the answer residuals on the reference residuals with a block-bootstrap interval. Tests on synthetic answers show what the method removes, what it detects, where it can be misled, and what it gains and gives up relative to simpler diagnostics.
\item \textbf{Empirical findings on historical yield recall.} We apply RCRT to four countries and eight models. For RQ1, answers with the same MedAE differ in their alignment beyond weekly reconstructions. For RQ2, the above-weekly slope is largest for U.S.\ yields in each of the three closed models, whereas the five open-weight models reach only coarser tiers or show no detection. In addition, the U.S.--Japan contrast replicates on disjoint dates for the two closed models tested.
\end{itemize}

The remainder of the paper is organized as follows. Section~\ref{sec:related} reviews related work. Section~\ref{sec:rcrt} defines RCRT, and Section~\ref{sec:setup} describes the data, models, and experimental setup. Section~\ref{sec:calibration} validates the method on synthetic answers. Section~\ref{sec:results} presents the empirical results for RQ1 and RQ2, the replication, and the robustness checks. Section~\ref{sec:discussion} discusses potential explanations, practical guidance, connections to prior findings, generalization, and limitations, and Section~\ref{sec:conclusion} concludes. %
{}
\section{Related work}\label{sec:related}
Recent empirical work probes whether language models recall historical financial and macroeconomic series. Across historical economic and financial values, including month-end Treasury yields, \citet*{lopezlira2025} document large recall differences around training cutoffs. In quarterly macroeconomic series, \citet*{crane2025} use unexpected next-quarter shocks to investigate smoothing. When stock returns are elicited separately at daily, monthly, and annual horizons, recall signals weaken at finer horizons \citep{didisheim2025}. Other probes score answers to dated stock-price questions \citep{li2025profit} or measure recall of monthly factor returns and other public series \citep{kotawala2026}. NumLeak validates its diagnostics by varying exposure to synthetic date-indexed values during fine-tuning. RCRT checks what its residual slopes detect using synthetic answers with known temporal resolution and applies the same measure to a single set of daily answers after removing specified coarse reconstructions. Table~\ref{tab:related} compares the elicitation, measures, and controls of selected closely related studies.
\begin{table*}[!htbp]\centering\tabseven
\caption{Comparison of closely related studies of historical financial-data recall. The columns distinguish elicitation, measured quantities, treatment of coarse reconstruction, and calibration or controls. ``Not reported'' means the feature was not identified in the reviewed text.}\label{tab:related}
\setlength{\tabcolsep}{4pt}
\begin{tabular}{@{}>{\raggedright\arraybackslash}p{\dimexpr.13\linewidth-2\tabcolsep\relax}>{\raggedright\arraybackslash}p{\dimexpr.17\linewidth-2\tabcolsep\relax}>{\raggedright\arraybackslash}p{\dimexpr.17\linewidth-2\tabcolsep\relax}>{\raggedright\arraybackslash}p{\dimexpr.17\linewidth-2\tabcolsep\relax}>{\raggedright\arraybackslash}p{\dimexpr.15\linewidth-2\tabcolsep\relax}>{\raggedright\arraybackslash}p{\dimexpr.21\linewidth-2\tabcolsep\relax}@{}}\toprule
Study & Series & Question & Measured quantity & Explicit coarse reconstruction & Calibration and controls\\\midrule
\citet*{lopezlira2025} & U.S.\ economic and financial series & Examples: month-end 10-year yields, daily index levels, and monthly index returns. & Numerical and directional accuracy & Not reported & Periods before and after the cutoff; instructed cutoff; masking\\
\addlinespace[5pt]
\citet*{crane2025} & U.S.\ quarterly macro series and release dates & Value for a reference period, first print or revised & Value errors and a smoothing diagnostic based on subsequent surprises & Not reported (smoothing tested via next quarter's shock) & Instruction not to use later information; ten repetitions per query; errors after cutoff\\
\addlinespace[5pt]
\citet*{didisheim2025} & U.S.\ stock returns and major equity indexes, 2018--2023 & Stocks: daily, monthly, or yearly returns given firm name, ticker, and date. Indexes: daily or monthly returns. & Return correlation and directional accuracy & Not reported & Smaller models; same-day market return added as context\\
\addlinespace[5pt]
\citet*{kotawala2026} (NumLeak) & Monthly Fama--French factors and other public series & Value for a given series and month & Correlation, absolute error, precision-band and sign accuracy, plus numeric response rate & Not reported & Controlled fine-tuning on synthetic values; fabricated series and recent-release holdout\\
\addlinespace[5pt]
This paper (RCRT) & 10-year government bond yields of Japan, the U.S., Germany, and France & Yield on a given date; one fixed set of daily answers & Residual slopes $(\beta_{\mathrm{level}}, \beta_{\perp Y},$ $\beta_{\perp M}, \beta_{\perp W})$ with intervals, and summary labels & Yes (nested annual, monthly, and weekly reconstructions within each block) & Synthetic calibration; shifted-date and post-boundary controls\\
\bottomrule\end{tabular}
\end{table*}

A parallel literature examines potential leakage in financial forecasting and backtests. Near a training cutoff, recency can mimic look-ahead effects, motivating placebo cutoffs and matched controls \citep{zhang2026leakage}. Other studies examine potential leakage using recall probes \citep{gao2025}, masked or perturbed inputs \citep{glasserman2023,levy2026}, comparisons of trading performance across periods \citep{benhenda2026}, and out-of-sample evaluations of Japanese earnings forecasts \citep{shirai2025,shirai2026sig,shirai2026}. MemGuard-Alpha evaluates membership-inference scores against cutoff-based labels and tests whether filtering financial signals improves performance after transaction costs \citep{roy2026}. Knowledge-boundary tests also depend on the precise meaning of the stated cutoff \citep{yamashita2026,levy2026}; models with documented historical information boundaries offer a complementary setting \citep{he2025chrono,drinkall2024}. Our shifted-date and post-boundary controls diagnose alternative explanations for recall alignment; they do not measure its effect on downstream forecasts.

Broader research on factual memorization relates recall to exposure in the training corpus \citep{kandpal2023,ishihara2026}. We report phrase frequencies from a public infini-gram index \citep{liu2024infinigram,liu2025olmotrace} as descriptive context for the cross-country differences (Section~\ref{sec:why_us}).
\FloatBarrier
{}
\section{Resolution-Calibrated Recall Test}\label{sec:rcrt}
\subsection{Idea and an example}\label{sec:idea}
\begin{figure*}[!htb]\centering\begin{tikzpicture}\begin{axis}[width=.49\textwidth,height=4.4cm,title={U.S., 2020-02-21 to 2020-03-24},title style={font=\tabeight,text height=1.6ex,text depth=.4ex},xlabel={observation in block},ylabel={yield (\%)},tick label style={font=\tabeight},label style={font=\tabeight},yticklabel style={/pgf/number format/fixed,/pgf/number format/precision=2},legend to name=blocks-figure-legend,legend columns=2,legend style={font=\tabeight,draw=none,column sep=1em},legend cell align=left]\addplot[black,mark=*,mark size=1.2pt,thick] coordinates {(0,1.4600) (1,1.3300) (2,1.3300) (3,1.3000) (4,1.1300) (5,1.1000) (6,1.0200) (7,1.0200) (8,0.9200) (9,0.7400) (10,0.5400) (11,0.7600) (12,0.8200) (13,0.8800) (14,0.9400) (15,0.7300) (16,1.0200) (17,1.1800) (18,1.1200) (19,0.7600) (20,0.8400)};
\addplot[red!75!black,mark=o,mark size=1.4pt,mark options={solid},dashed,thick] coordinates {(0,1.4700) (1,1.3300) (2,1.3300) (3,1.3000) (4,1.1300) (5,1.1000) (6,1.0200) (7,0.9700) (8,0.9200) (9,0.7400) (10,0.5400) (11,0.7600) (12,0.8700) (13,0.8700) (14,0.9500) (15,0.7300) (16,1.0200) (17,1.1800) (18,1.1200) (19,0.7600) (20,0.8500)};
\addplot[blue!75!black,densely dotted,thick] coordinates {(0,1.4600) (1,1.3775) (2,1.2950) (3,1.2125) (4,1.1300) (5,1.0520) (6,0.9740) (7,0.8960) (8,0.8180) (9,0.7400) (10,0.7800) (11,0.8200) (12,0.8600) (13,0.9000) (14,0.9400) (15,0.9850) (16,1.0300) (17,1.0750) (18,1.1200) (19,1.0400) (20,0.9600)};
\addplot[gray,dashdotted] coordinates {(0,1.2194) (1,1.1971) (2,1.1747) (3,1.1524) (4,1.1300) (5,1.1095) (6,1.0890) (7,1.0686) (8,1.0481) (9,1.0276) (10,1.0071) (11,0.9867) (12,0.9662) (13,0.9457) (14,0.9252) (15,0.9048) (16,0.8843) (17,0.8638) (18,0.8433) (19,0.8229) (20,0.8024)};\legend{Reference,Opus 4.5 answers,ISO-week interpolation,Month-end interpolation}\end{axis}\end{tikzpicture}\hfill\begin{tikzpicture}\begin{axis}[width=.49\textwidth,height=4.4cm,title={Japan, 2013-03-14 to 2013-04-16},title style={font=\tabeight,text height=1.6ex,text depth=.4ex},xlabel={observation in block},ylabel={yield (\%)},tick label style={font=\tabeight},label style={font=\tabeight},yticklabel style={/pgf/number format/fixed,/pgf/number format/precision=2}]\addplot[black,mark=*,mark size=1.2pt,thick] coordinates {(0,0.6180) (1,0.6150) (2,0.5850) (3,0.5910) (4,0.5770) (5,0.5620) (6,0.5580) (7,0.5440) (8,0.5190) (9,0.5140) (10,0.5650) (11,0.5550) (12,0.4420) (13,0.5340) (14,0.5250) (15,0.5310) (16,0.5850) (17,0.5550) (18,0.6230) (19,0.6480) (20,0.5950)};
\addplot[red!75!black,mark=o,mark size=1.4pt,mark options={solid},dashed,thick] coordinates {(0,0.6500) (1,0.6000) (2,0.6100) (3,0.5700) (4,0.5600) (5,0.5600) (6,0.5300) (7,0.5250) (8,0.5250) (9,0.5100) (10,0.4250) (11,0.3150) (12,0.3150) (13,0.4250) (14,0.4500) (15,0.5200) (16,0.5200) (17,0.5350) (18,0.5350) (19,0.5850) (20,0.5800)};
\addplot[blue!75!black,densely dotted,thick] coordinates {(0,0.6214) (1,0.6150) (2,0.6018) (3,0.5885) (4,0.5753) (5,0.5620) (6,0.5500) (7,0.5380) (8,0.5260) (9,0.5140) (10,0.5190) (11,0.5240) (12,0.5290) (13,0.5340) (14,0.5518) (15,0.5696) (16,0.5874) (17,0.6052) (18,0.6230) (19,0.6152) (20,0.6074)};
\addplot[gray,dashdotted] coordinates {(0,0.5931) (1,0.5843) (2,0.5755) (3,0.5667) (4,0.5579) (5,0.5492) (6,0.5404) (7,0.5316) (8,0.5228) (9,0.5140) (10,0.5189) (11,0.5237) (12,0.5285) (13,0.5334) (14,0.5383) (15,0.5431) (16,0.5480) (17,0.5528) (18,0.5576) (19,0.5625) (20,0.5674)};\end{axis}\end{tikzpicture}\par\smallskip\pgfplotslegendfromname{blocks-figure-legend}\par\caption{One primary block for each of the U.S.\ and Japan: reference yields, Opus 4.5 answers, and ISO-week and month-end interpolations of the same reference. Each block is the pre-boundary block with the largest short-term reference variation (standard deviation of the high-pass component of a moving-average decomposition), a rule fixed before plotting; the U.S.\ block is therefore the most volatile in the sample. The plotted interpolations connect week-end and month-end values across the full series rather than clamping block endpoints; Section~\ref{sec:subspaces} specifies the block-local estimation spaces. These two blocks illustrate local response patterns; full-profile estimates pool all 60 blocks. Reference sources: FRED (U.S., DGS10) \citep{fred} and the Ministry of Finance, Japan \citep{mof}.}\label{fig:blocks}\end{figure*}
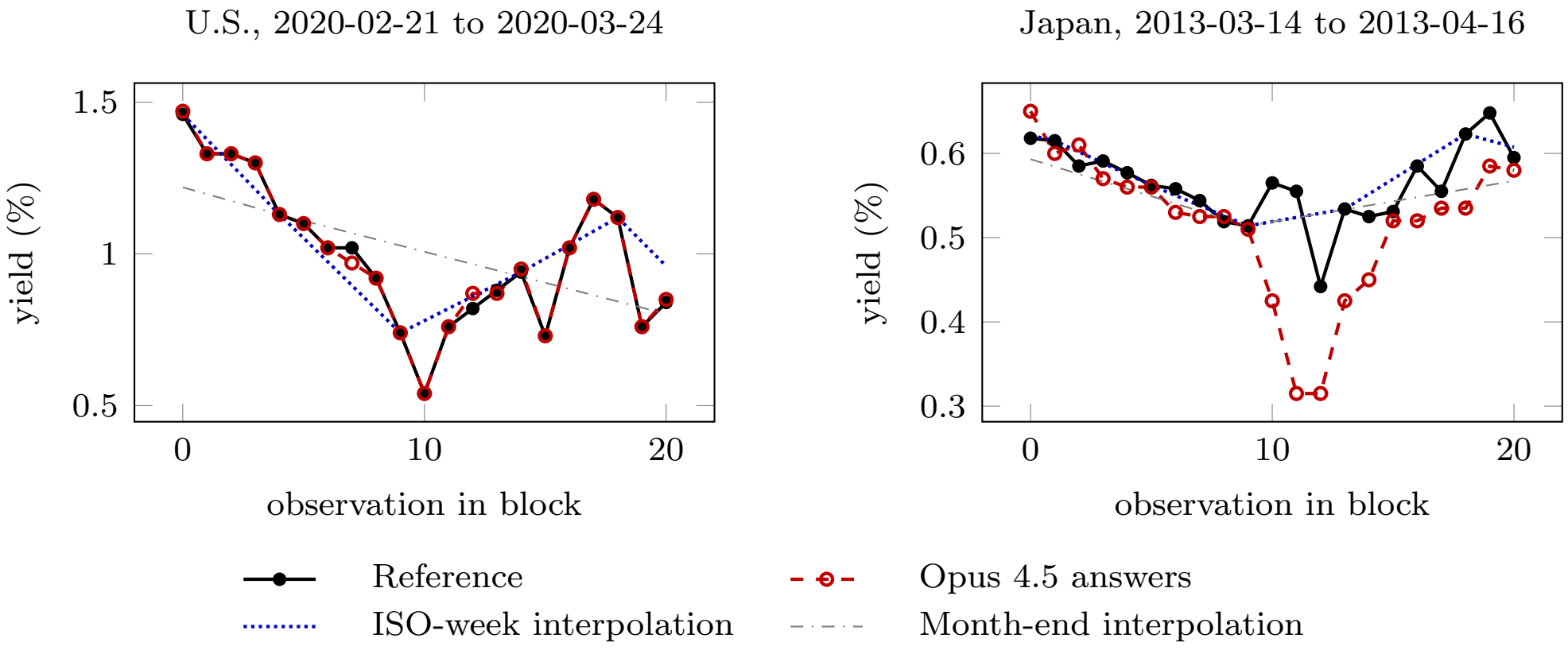

RCRT asks whether date-elicited answers track the reference series beyond what a coarse reconstruction of that series explains. Figure~\ref{fig:blocks} illustrates this idea using two blocks of 21 consecutive observations. Each panel plots the reference yield, one model's answers, and two coarse reconstructions built from the reference alone: interpolations between week-end values and between month-end values. In the U.S.\ block, the answers track the reference from day to day, including movements that the weekly interpolation misses. In the Japanese block, the answers remain close to the reference in level, but their departures from the weekly interpolation do not align with those of the reference. Small numerical errors can arise under either pattern. RCRT therefore tests whether the answers and the reference co-move in the residual component left unexplained by the coarse reconstruction.
{}

\begin{figure*}[!htb]\centering
\setlength{\procw}{\dimexpr(\linewidth-3\dimexpr0.4cm\relax)/4-10pt\relax}\setlength{\proctitle}{0pt}\setlength{\procbody}{0pt}%
\procmeasure{\textbf{1. Answers}}{One date-only numerical answer per date; answers on each non-overlapping block $b$ of 21 consecutive observations form $a_b$.}
\procmeasure{\textbf{2. Nested reconstructions}}{On each block's 21 reference days, build $\mathcal{V}_Y \subset \mathcal{V}_M \subset \mathcal{V}_W$ spanning annual, monthly, and weekly (calendar and phase) reconstructions.}
\procmeasure{\textbf{3. Residual slopes \& labels}}{Mask to answered days, project onto $\mathcal{V}_T^\perp$ via $M_T = I - Q_T Q_T^\top$, bootstrap the profile $\beta_{\mathrm{level}}$, $\beta_{\perp Y}$, $\beta_{\perp M}$, $\beta_{\perp W}$, and assign a label (ND, Y, M, or W).}
\procmeasure{\textbf{4. Controls}}{For detected cells (ND cells excluded), refit the selected tier on 250-step shifted dates and post-boundary blocks; a positive 2.5th percentile is a warning.}
\begin{tikzpicture}
\node[draw,rounded corners=2pt,align=left,text width=\procw,font=\tabseven,inner sep=5pt,anchor=north west] (s0) at ({0*(\procw+10pt+0.4cm)},0) {\procbox{\textbf{1. Answers}}{One date-only numerical answer per date; answers on each non-overlapping block $b$ of 21 consecutive observations form $a_b$.}};
\node[draw,rounded corners=2pt,align=left,text width=\procw,font=\tabseven,inner sep=5pt,anchor=north west] (s1) at ({1*(\procw+10pt+0.4cm)},0) {\procbox{\textbf{2. Nested reconstructions}}{On each block's 21 reference days, build $\mathcal{V}_Y \subset \mathcal{V}_M \subset \mathcal{V}_W$ spanning annual, monthly, and weekly (calendar and phase) reconstructions.}};
\node[draw,rounded corners=2pt,align=left,text width=\procw,font=\tabseven,inner sep=5pt,anchor=north west] (s2) at ({2*(\procw+10pt+0.4cm)},0) {\procbox{\textbf{3. Residual slopes \& labels}}{Mask to answered days, project onto $\mathcal{V}_T^\perp$ via $M_T = I - Q_T Q_T^\top$, bootstrap the profile $\beta_{\mathrm{level}}$, $\beta_{\perp Y}$, $\beta_{\perp M}$, $\beta_{\perp W}$, and assign a label (ND, Y, M, or W).}};
\node[draw,rounded corners=2pt,align=left,text width=\procw,font=\tabseven,inner sep=5pt,anchor=north west] (s3) at ({3*(\procw+10pt+0.4cm)},0) {\procbox{\textbf{4. Controls}}{For detected cells (ND cells excluded), refit the selected tier on 250-step shifted dates and post-boundary blocks; a positive 2.5th percentile is a warning.}};
\draw[->,thick] (s0.east) -- (s1.west);
\draw[->,thick] (s1.east) -- (s2.west);
\draw[->,thick] (s2.east) -- (s3.west);
\end{tikzpicture}
\caption{The RCRT procedure for one model--series cell. Steps 2--4 use only reference values and the fixed answers; each reconstruction space $\mathcal{V}_{T,b}$ is constructed within its block using all 21 observation dates before restricting it to answered positions, ensuring exact invariance to any linear or convex combination of the block-local basis vectors in $\mathcal{V}_{T,b}$. Section~\ref{sec:calibration} evaluates Steps 2--3 on synthetic answers.}\label{fig:procedure}\end{figure*}
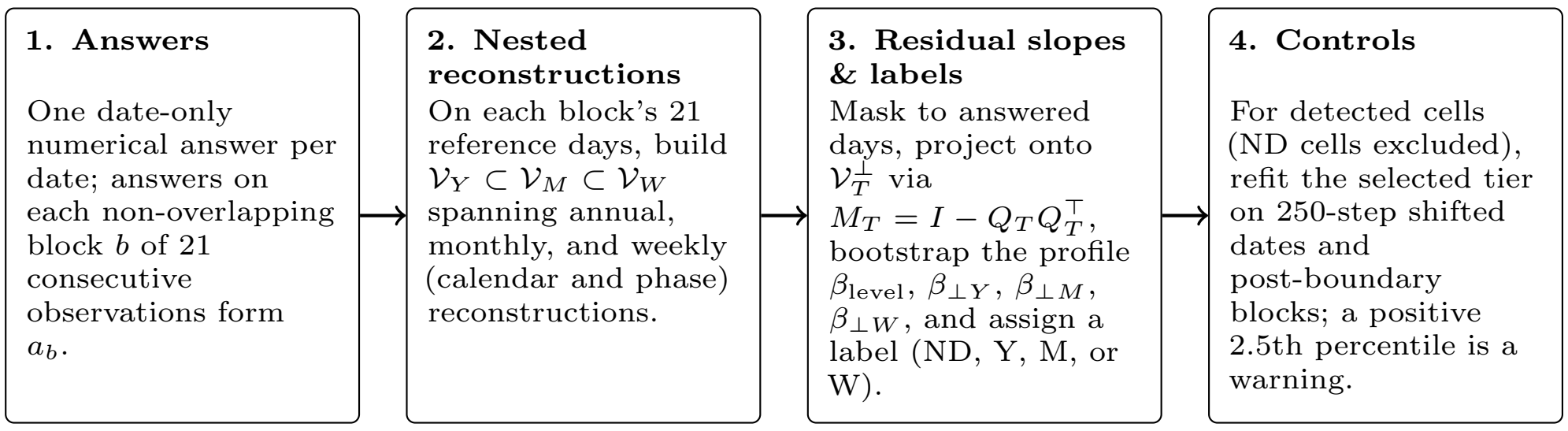

RCRT turns this intuition into a four-step measurement procedure (Figure~\ref{fig:procedure}). It collects one numerical answer per date in non-overlapping blocks, constructs nested sets of annual, monthly, and weekly reconstructions on each block, estimates the slope of the answers on the reference variation left unexplained by each set, and re-estimates the slope under two controls. The method combines three established tools: partial regression after orthogonal projection \citep{frisch1933,lovell1963}, the idea of testing whether one forecast adds information to another \citep{chong1986,harvey1998}, and whole-block resampling to preserve within-block dependence \citep{kunsch1989}.
{}

Table~\ref{tab:notation} lists the symbols and labels used throughout the paper.

\subsection{Nested coarse reconstructions}\label{sec:subspaces}
Let $y_b = (y_{b,0}, \ldots, y_{b,L-1})^\top$ denote the reference values of block $b$, with $L = 21$ consecutive observations (roughly one trading month). Each reconstruction is formed from $y_b$ alone, so no reference information crosses block boundaries. We define three nested linear spaces $\mathcal{V}_{Y,b} \subset \mathcal{V}_{M,b} \subset \mathcal{V}_{W,b}$, each spanned by a stated family of reconstructions:
\begin{itemize}\tightlist
\item \textbf{Annual space $\mathcal{V}_{Y,b}$:} the constant, linear block time, the calendar-year mean, and the within-year linear trend (rank \encRankYRange{}; rank 2 when the block lies within one calendar year).
\item \textbf{Monthly space $\mathcal{V}_{M,b}$:} $\mathcal{V}_{Y,b}$ together with the calendar-month mean, the held month-end value, piecewise-linear interpolation between month endpoints, and a natural cubic spline through month endpoints (rank \encRankMRange{}).
\item \textbf{Weekly space $\mathcal{V}_{W,b}$:} $\mathcal{V}_{M,b}$ together with the ISO-week mean, the held week-end value, piecewise-linear interpolation and a natural cubic spline through ISO-week endpoints, and five interpolations through every fifth observation of the common calendar, one for each phase (rank \encRankWRange{}, leaving \encDfWRange{} residual degrees of freedom per block).
\end{itemize}
The interpolations and splines include both block endpoints as knots, and each held value is the last observation of its calendar month or ISO week within the block. The five phase-shifted interpolations cover weekly anchors that do not coincide with the ISO calendar week. The spaces are nested by construction: every annual reconstruction is also a monthly one, and every monthly reconstruction is also a weekly one. Any linear combination of reconstructions in a space lies in that space, so answers that combine them are covered as well. The spaces are defined by these reconstruction rules; they are not frequency bands of a spectral decomposition, and rules that place knots outside the block can fall outside these spaces near block boundaries (Section~\ref{sec:critical_stress}).

\begin{table*}[!htb]\centering\tabeight
\caption{Notation. A cell is one model--series pair; a tier is one of the three levels of coarse reconstruction.}\label{tab:notation}
\begin{tabular}{@{}lp{0.74\linewidth}@{}}\toprule
Symbol & Meaning\\\midrule
$b$, $\mathcal{B}$, $L$ & A block of $L = 21$ consecutive observations, and the set of blocks retained for a cell\\
$y_b$, $a_b$ & Reference yields and model answers on block $b$\\
$T \in \{Y, M, W\}$ & Tier: annual, monthly, or weekly reconstructions\\
$\mathcal{V}_{T,b}$ & Space spanned by the tier-$T$ reconstructions of block $b$, with $\mathcal{V}_{Y,b} \subset \mathcal{V}_{M,b} \subset \mathcal{V}_{W,b}$\\
$\mathcal{O}_b$ & Set of positions in block $b$ with a valid answer\\
$Q_{T,b}$, $M_{T,b}$ & Orthonormal basis of $\mathcal{V}_{T,b}$ on $\mathcal{O}_b$, and orthogonal projector $I - Q_{T,b} Q_{T,b}^\top$\\
$r_{T,b}$ & Component of the reference on block $b$ left unexplained by tier-$T$ reconstructions\\
$\beta_{\perp T}$ & Residual slope: slope of the answers on $r_{T,b}$, pooled over blocks; $\beta_{\perp W}$ is the above-weekly slope\\
$\beta_{\mathrm{level}}$ & Slope of the answers on the reference across block means\\
$\mathrm{CI}_{2.5}(\cdot)$ & Lower end of the 95\% whole-block bootstrap interval\\
\textbf{Y}, \textbf{M}, \textbf{W} & Labels: alignment detected beyond the annual, monthly, or weekly reconstructions\\
\textbf{ND}, \textbf{UD} & Labels: no alignment detected beyond the annual reconstructions; undetermined\\
$T^*$ & Tier of a cell's label, at which the two controls are evaluated\\
$\mathrm{SD}_{\perp W}$ & Standard deviation of the reference beyond the weekly reconstructions (bp)\\
MedAE & Median absolute error of the answers (bp; 1~bp = 0.01 percentage points)\\
\bottomrule\end{tabular}
\end{table*}

\subsection{Residual slopes}\label{sec:profile}
For block $b$, let $\mathcal{O}_b$ be the set of positions with a valid answer, and let $y_{b,\mathcal{O}}$ and $a_b$ be the reference and answer vectors restricted to $\mathcal{O}_b$. Blocks with fewer than 18 valid answers are dropped. For tier $T \in \{Y, M, W\}$, let $Q_{T,b}$ be an orthonormal basis of $\mathcal{V}_{T,b}$ restricted to $\mathcal{O}_b$, and let $M_{T,b} = I - Q_{T,b} Q_{T,b}^\top$ be the projection onto its orthogonal complement. The tier-$T$ residual slope pools across the retained blocks $\mathcal{B}$:
\begin{equation}
r_{T,b} = M_{T,b}\, y_{b,\mathcal{O}}, \qquad
\beta_{\perp T} = \frac{\sum_{b \in \mathcal{B}} r_{T,b}^\top a_b}{\sum_{b \in \mathcal{B}} \|r_{T,b}\|_2^2}.
\end{equation}
Because $r_{T,b}$ is orthogonal to the tier-$T$ space, $r_{T,b}^\top a_b = r_{T,b}^\top M_{T,b}\, a_b$: the numerator compares the part of the reference left unexplained by the tier-$T$ reconstructions with the corresponding unexplained part of the answers. By the Frisch--Waugh--Lovell theorem \citep{frisch1933,lovell1963}, $\beta_{\perp T}$ is the pooled partial regression slope of the answers on the reference after partialing out the reconstructions in $\mathcal{V}_{T,b}$ block by block. This partial regression follows the intuition of forecast encompassing \citep{chong1986,harvey1998}: a positive $\beta_{\perp T}$ indicates that the answers co-move with reference variation left unexplained by the tier-$T$ reconstructions.

When the denominator is positive, two properties anchor the scale of the residual slope. First, if the answers on every block are a linear combination of the tier-$T$ reconstructions, then $\beta_{\perp T} = 0$ exactly; adding noise with mean zero conditional on the reference, the answered positions, and the retained blocks keeps the slope zero in expectation, because the denominator depends only on those three quantities. Second, if the answers reproduce the reference exactly, then $\beta_{\perp T} = 1$. A residual slope of 1 does not imply exact reproduction: adding a constant offset to exact answers leaves every residual slope equal to 1. To record alignment in levels across blocks as well, we include the slope across block means,
\begin{equation}
\beta_{\mathrm{level}} = \frac{\widehat{\mathrm{Cov}}_{b \in \mathcal{B}}(\bar y_b, \bar a_b)}{\widehat{\mathrm{Var}}_{b \in \mathcal{B}}(\bar y_b)},
\end{equation}
where $\bar y_b$ and $\bar a_b$ are block means on $\mathcal{O}_b$. The profile $(\beta_{\mathrm{level}}, \beta_{\perp Y}, \beta_{\perp M}, \beta_{\perp W})$ is the primary output of RCRT. Each coefficient is accompanied by a 95\% percentile interval from a whole-block bootstrap ($B = \encBootMain$ draws, using the same resampled blocks across all four coefficients).

\subsection{Summary labels}\label{sec:labels}
A summary label records the finest tier at which the lower interval bounds remain positive. Writing $\mathrm{CI}_{2.5}(\cdot)$ for the lower end of the bootstrap interval, the label is assigned from coarse to fine:
\begin{equation}
\text{label} =
\begin{cases}
\text{ND} & \text{if } \mathrm{CI}_{2.5}(\beta_{\mathrm{level}}) \le 0 \text{ or } \mathrm{CI}_{2.5}(\beta_{\perp Y}) \le 0, \\
\text{Y}  & \text{else if } \mathrm{CI}_{2.5}(\beta_{\perp M}) \le 0, \\
\text{M}  & \text{else if } \mathrm{CI}_{2.5}(\beta_{\perp W}) \le 0, \\
\text{W}  & \text{otherwise.}
\end{cases}
\end{equation}
The labels \textbf{Y}, \textbf{M}, and \textbf{W} indicate that the answers align with the reference beyond the annual, monthly, and weekly reconstructions, respectively; \textbf{W} thus denotes positive alignment remaining after weekly reconstructions are removed, not weekly resolution. \textbf{ND} indicates that no alignment beyond the annual reconstructions is detected. The level condition screens out constant, pure-noise, and inverted answers without requiring an error threshold, while the coarse-to-fine order prevents a noisy fine-tier estimate from overriding a failure at a coarser tier. A cell with fewer than 30 valid blocks, or with more than 10\% of bootstrap draws unsolvable, is classified as undetermined (\textbf{UD}). The labels serve as a reading aid for tables; the slopes and intervals carry the measurement.

\subsection{Negative controls}\label{sec:controls}
The main analysis compares answers with the reference for the queried dates, on blocks from the primary sample period. Two negative controls each change one of these features, moving to a setting where recall of published values is not expected to produce alignment, and re-estimate the slope of each detected cell at its assigned tier $T^*$. The shifted-date control changes the pairing: each block of answers is compared with the reference block 250 observations (roughly one year) earlier. The post-boundary control changes the blocks: it uses recent blocks that begin after the model's stated knowledge boundary. A control raises a warning when $\mathrm{CI}_{2.5}(\beta_{\perp T^*}) > 0$, matching the detection rule. A warning does not withdraw the detection; it shows that, for that cell, alignment also appears where recall is not expected.
{}
\section{Data and experimental setup}\label{sec:setup}
\paragraph{Series.}
We study the ten-year government bond yields of Japan, the United States, Germany, and France. Ten-year yields are standardized, widely reported benchmarks free of firm-specific events, allowing a uniform design across all four countries. The reference series are Japan's Ministry of Finance constant-maturity yield \citep{mof}, the U.S.\ Treasury constant-maturity yield (FRED \texttt{DGS10}) \citep{fred}, a German ten-year par yield computed from the Bundesbank's zero-coupon term structure of listed Federal securities \citep{bundesbank}, and the French ten-year TEC reference \citep{bdf}. The four series come from a single fixed export aligned to their common calendar of observed dates (3,906 trading days from 2010-01-04 to 2026-11-06), with yields expressed in percent.

\paragraph{Sample.}
The primary sample consists of 60 non-overlapping blocks of 21 consecutive observations drawn at random from 2011--2022 (2011-06-22 to 2022-10-04), together with 15 recent blocks from 2025--2026 (2025-01-21 to 2026-09-17). The recent blocks beginning after a model's stated knowledge boundary supply its post-boundary control: 15 for the open-weight models, 10 for Opus 4.5 and GPT-5.4-mini, and \gptfPostBlocks{} for GPT-5.5. The same blocks are queried across all four series and every model, giving 1,575 dates per series (6,300 numerical queries per model).

\paragraph{Models and prompts.}
We evaluate eight models (Table~\ref{tab:models}): the closed models Claude Opus 4.5, GPT-5.4-mini, and GPT-5.5, and the open-weight models Llama 3.3 70B, Gemma 3 27B, Gemma 3 12B, Olmo 3.1 32B, and gpt-oss-120b \citep{llama2024,gemma2025,olmo2025,openai2025}. Each English-language prompt names a single series and date and requests the yield in percent, without tools or web search. Closed models return a single numeric JSON field, whereas open-weight models return a bare number at temperature zero. Every model uses identical settings across all four countries. Because model weights, output format, and inference settings vary together, cross-model comparisons reflect differences between model--prompt regimes. Our primary comparisons therefore contrast countries within the same model. Appendix~\ref{app:prompts} details the prompts, model settings, block sampling rule, and construction of the German reference series.
\begin{table*}[!htbp]\centering\setlength{\tabcolsep}{3.5pt}\tabseven
\caption{Evaluated models, developer-stated knowledge boundaries, recent-block counts relative to the boundary (pre/straddle/post; only post-boundary blocks enter the post-boundary control), and format-valid responses. $^\ddagger$Queried after the other seven models.}\label{tab:models}
\byvenue{%
\begin{adjustbox}{max width=\linewidth}\begin{tabular}{l>{\raggedright\arraybackslash}p{2.7cm}>{\raggedright\arraybackslash}p{4.4cm}cr}
\toprule
Model & Type & Stated boundary & \begin{tabular}[b]{@{}c@{}}Recent\\(pre/str/post)\end{tabular} & \begin{tabular}[b]{@{}r@{}}Valid numerical\\answers\end{tabular} \\
\midrule
Llama 3.3 70B Instruct (AWQ) & open, 4-bit & Dec 2023 \citep{llama2024} & 0/0/15 & 6,300/6,300 \\
Gemma 3 27B IT & open & Aug 2024 \citep{gemma2025} & 0/0/15 & 6,300/6,300 \\
Gemma 3 12B IT & open & Aug 2024 \citep{gemma2025} & 0/0/15 & 6,300/6,300 \\
Olmo 3.1 32B Instruct & open & web data to Dec 2024 \citep{olmo2025} & 0/0/15 & 6,202/6,300 \\
gpt-oss-120b & open, reasoning & Jun 2024 \citep{openai2025} & 0/0/15 & 6,300/6,300 \\
\texttt{claude-opus-4-5-20251101} & closed, Batch API & reliable May 2025, training Aug 2025 (vendor) & 2/3/10 & 6,300/6,300 \\
\texttt{gpt-5.4-mini-2026-03-17} & closed, Batch API, low reasoning & Aug 2025 (vendor) & 4/1/10 & 6,300/6,300 \\
\texttt{gpt-5.5-2026-04-23}$^\ddagger$ & closed, Batch API, no reasoning & Dec 2025 (vendor) & 7/1/7 & 6,300/6,300 \\
\bottomrule\end{tabular}\end{adjustbox}
}{%
\setlength{\tabcolsep}{2.5pt}%
\begin{adjustbox}{max width=\linewidth}\begin{tabular}{l>{\raggedright\arraybackslash}p{1.75cm}>{\raggedright\arraybackslash}p{2.9cm}cr}
\toprule
Model & Type & Stated boundary & \begin{tabular}[b]{@{}c@{}}Recent\\(pre/str/post)\end{tabular} & \begin{tabular}[b]{@{}r@{}}Valid numerical\\answers\end{tabular} \\
\midrule
Llama 3.3 70B Instruct (AWQ) & open, 4-bit & Dec 2023 \citep{llama2024} & 0/0/15 & 6,300/6,300 \\
Gemma 3 27B IT & open & Aug 2024 \citep{gemma2025} & 0/0/15 & 6,300/6,300 \\
Gemma 3 12B IT & open & Aug 2024 \citep{gemma2025} & 0/0/15 & 6,300/6,300 \\
Olmo 3.1 32B Instruct & open & web data to Dec 2024 \citep{olmo2025} & 0/0/15 & 6,202/6,300 \\
gpt-oss-120b & open, reasoning & Jun 2024 \citep{openai2025} & 0/0/15 & 6,300/6,300 \\
\texttt{claude-opus-4-5-20251101} & closed, Batch API & reliable May 2025, training Aug 2025 (vendor) & 2/3/10 & 6,300/6,300 \\
\texttt{gpt-5.4-mini-2026-03-17} & closed, Batch API, low reasoning & Aug 2025 (vendor) & 4/1/10 & 6,300/6,300 \\
\texttt{gpt-5.5-2026-04-23}$^\ddagger$ & closed, Batch API, no reasoning & Dec 2025 (vendor) & 7/1/7 & 6,300/6,300 \\
\bottomrule\end{tabular}\end{adjustbox}
}
\end{table*}
{}

\paragraph{Analyses.}
Each model--series cell is scored on the 60 primary blocks using the procedure in Section~\ref{sec:rcrt}. The reconstruction spaces, label rule, and bootstrap scheme were selected on the synthetic answers in Section~\ref{sec:calibration} and applied unchanged to the saved model answers. All cells retain 60 valid blocks except Olmo 3.1 32B on U.S.\ yields, which retains 58. GPT-5.5 was queried after the other seven models using the closed-model prompt and is scored by the same rule. The replication (Section~\ref{sec:replication}) and the prompt and repeated-generation checks (Section~\ref{sec:robust}) were specified before GPT-5.5 was queried, each for the models named in those sections, and were not extended to it. Tables, figures, and sections prefixed with S appear in \supplementname{}, which follows the order of the main text.
{}
\section{Validation on synthetic answers}\label{sec:calibration}
Before turning to model outputs, we validate RCRT on synthetic answers with known temporal content. Four findings emerge: answers constructed from the specified coarse reconstructions yield slopes near zero (Section~\ref{sec:cal_null}); daily information is detected, though with lower power when answer noise is large relative to a series's residual variation (Section~\ref{sec:powerfloor}); coarse rules outside the specified reconstruction spaces can still trigger detections (Section~\ref{sec:critical_stress}); and RCRT states explicitly what it removes, at a cost in power relative to some simpler diagnostics (Section~\ref{sec:cal_compare}). Full details appear in \supplementname{}.

\subsection{Specified coarse reconstructions are removed}\label{sec:cal_null}
RCRT assigns slopes near zero to answers built from the specified coarse reconstructions, even when conventional metrics rate those answers as accurate. On the 60 primary blocks described in Section~\ref{sec:setup}, a weekly interpolation achieves smaller numerical errors and a higher daily-change correlation than Opus 4.5 on Japanese yields (Table~\ref{tab:cal_main}). Its above-weekly slope is close to zero in both countries, whereas Opus 4.5's answers track the remaining movements for U.S.\ yields.
\begin{table*}[!htb]\centering\tabeight\setlength{\tabcolsep}{3.5pt}
\caption{A weekly interpolation and Opus~4.5's answers on the same dates of the primary blocks. The interpolation places its endpoints on the full series rather than within each block, so its slope is close to zero without being identically zero.}\label{tab:cal_main}
\begin{adjustbox}{max width=\linewidth}\begin{tabular}{llrrr}
\toprule
Country & Response & MedAE (bp) & Daily-change corr. & $\beta_{\perp W}$ \\
\midrule
Japan & Weekly interpolation & 0.48 & 0.41 & $-$0.01 \\
Japan & Opus 4.5 & 1.00 & 0.25 & $-$0.03 \\
U.S. & Weekly interpolation & 2.00 & 0.46 & $-$0.01 \\
U.S. & Opus 4.5 & 1.00 & 0.75 & 0.65 \\
\bottomrule\end{tabular}\end{adjustbox}
{}
\end{table*}

In the calibration, each synthetic sample draws 60 non-overlapping blocks from a single reference series and adds 2 or 8~bp of Gaussian noise (\encSims{} samples per condition). Across 24 coarse scenarios---the basic reconstructions and variants that are rounded, serially correlated, partly missing, or built by other coarse rules---a label finer than the scenario's own resolution is assigned in at most \encWorstNullMax{} of samples, and constant or pure-noise answers receive a label above \textbf{ND} in at most \encConstPureEncMax. The \encWorstNullMax{} rate exceeds the 2.5\% level of the one-sided bootstrap bound behind each label decision, and for answers that follow the daily values with 2~bp errors the 95\% intervals cover each true slope in \encCovMin--\encCovMax{} of samples. The labels are therefore somewhat liberal, and cells whose lower bounds lie near zero should be interpreted accordingly; Section~\ref{sec:robust} re-examines the main detections under wider simultaneous bands.

\subsection{Fine-scale signal is detected}\label{sec:powerfloor}
RCRT detects daily information, with detection power governed by answer noise relative to the series's residual variation, which is smallest for Japan: beyond weekly reconstructions, Japanese yields have a residual standard deviation of \encSDWJP~bp, compared with \encSDWUS~bp for U.S.\ yields. Table~\ref{tab:power_floor} reports the smallest share of daily information that RCRT detects reliably when an answer mixes a weekly interpolation with true daily values. In no condition does Japan reach the table's 80\% criterion at a smaller daily share than another country, and with 8~bp of noise it misses that criterion even when the answers are fully daily (\encDailyEightJP{} of samples labeled \textbf{W}). A non-detection for Japan therefore provides weaker evidence of absent detail than a non-detection elsewhere, and the upper bound of the slope interval indicates how large a positive slope remains compatible with the answers. Because a uniform mixture and exact recall on a subset of days can produce the same slope, the slope cannot distinguish between them.
\begin{table*}[!htb]\centering\setlength{\tabcolsep}{3.5pt}\tabeight
\caption{Power floors across 500 synthetic samples per country and noise level (2 or 8~bp). Each floor is the smallest tested share from which the Wilson 95\% lower bound of above-weekly (W) detection is at least 80\% at that share and all larger tested shares. $\lambda$ is the weight of the daily values in a linear mixture with the ISO-week interpolation (tested at 0.05, 0.1, 0.2, 0.3, 0.5, 0.75, and 1.0); a mixture with the month-end interpolation gives the same floor in every row. `--' indicates that the 80\% criterion was not reached within the tested grid. The final column gives the W detection rate of fully daily answers ($\lambda = 1$) with 8~bp of noise; with 2~bp, it is 100\% in all four countries.}\label{tab:power_floor}
\begin{adjustbox}{max width=\linewidth}\begin{tabular}{lrrr}
\toprule
Country & Floor in $\lambda$, 2 bp & Floor in $\lambda$, 8 bp & Daily ($\lambda=1$), 8 bp \\
\midrule
Japan & 0.50 & -- & 64.0\% \\
U.S. & 0.20 & 0.50 & 100.0\% \\
Germany & 0.20 & 0.50 & 100.0\% \\
France & 0.20 & 0.50 & 100.0\% \\
\bottomrule\end{tabular}\end{adjustbox}
\end{table*}
{}

\subsection{Rules outside the specified reconstructions can be detected}\label{sec:critical_stress}
A \textbf{W} label establishes alignment beyond the specified weekly reconstructions; by itself, it does not establish the use of information finer than weekly. The guarantee in Section~\ref{sec:profile} covers reconstructions defined within each block. An interpolator using only weekly or monthly anchors but placing its knots across block boundaries falls outside the specified spaces near block edges. We test six such rules on the primary blocks. Unlike the calibration in Section~\ref{sec:cal_null}, which draws new blocks for every sample, this test holds the 60 primary blocks fixed and varies only the answer noise, so its rates are specific to these blocks. With 2 or 8~bp of noise, rules with weekly anchors are labeled \textbf{W} in up to \critOutsideWMax{} of samples, and a rule with monthly anchors is labeled above \textbf{M} in up to \critOutsideMMax. The resulting slopes are typically near zero but have a wide upper tail: across the six rules, the 97.5th percentile of the above-weekly slope reaches \revAnchorTop{} for Japan and \revAnchorTopUS{} for the United States. The U.S.\ tail lies below the lower bounds of the Opus 4.5 (\revOpusUSWLo) and GPT-5.5 (\gptfUSWLo) U.S.\ slopes reported in Section~\ref{sec:results}, but slightly above that of GPT-5.4-mini (\revMiniUSWLo; point estimate \encMiniUSW). The U.S.\ detection for GPT-5.4-mini is therefore less secure against such rules than the other two. For each of the six rules at both noise levels, the tail is larger for Japan than for the United States, whereas the closed models' slopes are largest for the United States (Section~\ref{sec:countries}).

\subsection{RCRT states what it removes, at a cost in power}\label{sec:cal_compare}
RCRT states the reconstructions it removes in annual, monthly, and weekly units, measures the three tiers on one slope scale, and keeps a threshold of zero; the cost is lower power for a weak daily signal than some simpler diagnostics achieve. Table~\ref{tab:cal_compare} compares the above-weekly slope with three simpler diagnostics, each at a threshold at which nine coarse rules are flagged in at most 5\% of calibration samples.

The calibration leaves the threshold of the above-weekly slope at \mfRCRTThr, close to the zero of the label rule, as expected from a slope that is exactly zero for every linear combination of the stated reconstructions (Section~\ref{sec:profile}). The high-pass slope needs a threshold of \mfHPThr, and the separate residual correlations still flag an equal-weight average of two weekly reconstructions in every sample of some conditions. On the nine further coarse rules, the above-weekly slope stays at or below \mfRCRTCoarseMax{} and the high-pass slope at or below \mfHPCoarseMax. The cost appears in power: with a 30\% daily share and 8~bp of noise, the high-pass slope and the separate residual correlations detect the signal more often than the above-weekly slope in all four countries. The stated reconstructions also delimit what is not removed (Section~\ref{sec:critical_stress}).
\begin{table*}[!htb]\centering\tabeight\setlength{\tabcolsep}{3.5pt}
\caption{Above-weekly detection by four diagnostics, each at a threshold set so that nine coarse rules are flagged in at most 5\% of calibration samples (1,000 evaluation samples per condition). High-pass slope: slope of the answers on the reference after a centered five-observation moving average is subtracted from each. Separate residual correlations: the residual correlation must exceed the threshold against each of the nine weekly reconstructions taken one at a time. Other coarse rules: largest false-detection rate over nine further coarse rules, four countries, and 2 and 8~bp of noise. Last two columns: range across countries of the detection rate when a 30\% daily share is mixed into a weekly interpolation.}\label{tab:cal_compare}
\begin{tabular}{@{}lrrrr@{}}\toprule
Diagnostic & Threshold & Other coarse rules & 30\% daily, 2~bp & 30\% daily, 8~bp\\\midrule
Daily-change correlation & 0.314 & 2.0\% & 0--100\% & 0\%\\
High-pass slope & 0.125 & 10.9\% & 98--100\% & 20--95\%\\
Separate residual correlations & 0.011 & 100.0\% & 100\% & 25--100\%\\
Above-weekly slope $\beta_{\perp W}$ & $-$0.002 & 4.8\% & 75--100\% & 13--61\%\\
\bottomrule\end{tabular}
\end{table*}
{}

The five phase-shifted interpolations in the weekly space (Section~\ref{sec:subspaces}) make the same choice within RCRT. They lower the share of calibration samples in which weekly interpolations with anchors off the calendar week, or averages of them, yield a positive lower bound of the above-weekly slope from up to \revAblPhaseNoPhase{} to at most \revAblPhaseWith. In exchange, the detection of fully daily Japanese answers with 8~bp of noise falls from \revAblDailyJPCal{} to \revAblDailyJPFull, so Japan's lower power in Section~\ref{sec:powerfloor} reflects this design choice as well as the small residual variation of its yields.
{}
\section{Results}\label{sec:results}
Table~\ref{tab:rcrt} reports the label, MedAE, and above-weekly slope for every model--series cell. The sections below first examine the three closed models, then the open-weight models, and finally the controls.
\begin{table*}[!htb]\centering\tabseven
\setlength{\tabcolsep}{3pt}
\caption{Primary results for 60 pre-boundary blocks per cell (1,260 dates; Olmo U.S.\ retains 58 blocks). For each country, the table reports the label with the median absolute error (MedAE, bp) in parentheses, and the above-weekly slope $\beta_{\perp W}$ with its marginal 95\% whole-block bootstrap interval. W/M/Y: positive residual alignment beyond the weekly/monthly/annual reconstructions; ND: no detected alignment beyond the annual reconstructions. $^\dagger$: post-boundary warning under the primary rule (2 of 16 detected cells across the eight models); no detected cell carries a shifted-date warning, and the 16 ND cells are excluded from the warning rule by design. The last row gives the reference residual standard deviation beyond $\mathcal{V}_W$, an indication of how much variation beyond the weekly reconstructions each series offers for detection. $^\ddagger$Queried after the other seven models (Section~\ref{sec:setup}). Figure~\ref{fig:closed} plots the closed-model profiles and controls; Table~\ref{tab:full_tiers} lists all coefficients and mean absolute errors.}\label{tab:rcrt}
\begin{tabular*}{\linewidth}{@{\extracolsep{\fill}}lclcl}
\toprule
 & \multicolumn{2}{c}{Japan} & \multicolumn{2}{c}{U.S.} \\
\cmidrule(lr){2-3}\cmidrule(lr){4-5}
Model & Label (MedAE) & $\beta_{\perp W}$ [95\% CI] & Label (MedAE) & $\beta_{\perp W}$ [95\% CI] \\
\midrule
Llama 3.3 70B & ND (2.3) & \ensuremath{-}0.10 [\ensuremath{-}0.27, 0.06] & Y (3.3) & \ensuremath{-}0.03 [\ensuremath{-}0.39, 0.22] \\
Gemma 3 27B & ND (3.8) & 0.13 [\ensuremath{-}0.01, 0.31] & M (4.7) & 0.03 [\ensuremath{-}0.35, 0.30] \\
Gemma 3 12B & ND (15.5) & \ensuremath{-}0.42 [\ensuremath{-}1.62, 0.58] & Y (7.0) & \ensuremath{-}0.01 [\ensuremath{-}0.19, 0.13] \\
Olmo 3.1 32B & ND (36.5) & \ensuremath{-}0.78 [\ensuremath{-}2.09, 0.27] & ND (13.5) & \ensuremath{-}0.11 [\ensuremath{-}0.29, \ensuremath{-}0.002] \\
gpt-oss-120b & ND (12.8) & 1.54 [0.16, 3.52] & ND (12.0) & 0.23 [\ensuremath{-}0.30, 1.21] \\
\midrule
Opus 4.5 & M (1.0) & \ensuremath{-}0.03 [\ensuremath{-}0.11, 0.05] & \textbf{W} (1.0) & 0.65 [0.46, 0.80] \\
GPT-5.4-mini & Y (1.5) & \ensuremath{-}0.07 [\ensuremath{-}0.28, 0.12] & \textbf{W} (1.0) & 0.53 [0.27, 0.70] \\
\midrule
GPT-5.5$^\ddagger$ & M (0.8) & 0.02 [\ensuremath{-}0.07, 0.15] & \textbf{W} (0.0) & 0.92 [0.83, 0.98] \\
\midrule
Reference $\mathrm{SD}_{\perp W}$ (bp) & \multicolumn{2}{c}{0.92} & \multicolumn{2}{c}{3.09} \\
\bottomrule\end{tabular*}
\par\medskip
\begin{tabular*}{\linewidth}{@{\extracolsep{\fill}}lclcl}
\toprule
 & \multicolumn{2}{c}{Germany} & \multicolumn{2}{c}{France} \\
\cmidrule(lr){2-3}\cmidrule(lr){4-5}
Model & Label (MedAE) & $\beta_{\perp W}$ [95\% CI] & Label (MedAE) & $\beta_{\perp W}$ [95\% CI] \\
\midrule
Llama 3.3 70B & Y (6.3) & \ensuremath{-}0.11 [\ensuremath{-}0.28, 0.05] & ND (10.6) & \ensuremath{-}0.01 [\ensuremath{-}0.24, 0.15] \\
Gemma 3 27B & ND (13.6) & 0.11 [\ensuremath{-}0.12, 0.37] & ND (22.5) & 0.04 [\ensuremath{-}0.15, 0.35] \\
Gemma 3 12B & ND (12.9) & 0.01 [\ensuremath{-}0.42, 0.37] & ND (68.3) & \ensuremath{-}0.13 [\ensuremath{-}0.43, 0.12] \\
Olmo 3.1 32B & ND (40.3) & 0.21 [\ensuremath{-}0.24, 0.89] & ND (72.0) & 0.02 [\ensuremath{-}0.20, 0.29] \\
gpt-oss-120b & ND (27.7) & \ensuremath{-}0.07 [\ensuremath{-}0.75, 0.55] & ND (41.5) & \ensuremath{-}0.36 [\ensuremath{-}1.14, 0.34] \\
\midrule
Opus 4.5 & M (3.1) & 0.11 [\ensuremath{-}0.004, 0.20] & M (4.9) & 0.10 [\ensuremath{-}0.03, 0.28] \\
GPT-5.4-mini & M (3.8) & 0.05 [\ensuremath{-}0.08, 0.15] & Y$^\dagger$ (7.4) & \ensuremath{-}0.07 [\ensuremath{-}0.42, 0.41] \\
\midrule
GPT-5.5$^\ddagger$ & \textbf{W}$^\dagger$ (3.0) & 0.34 [0.21, 0.47] & M (4.7) & 0.02 [\ensuremath{-}0.12, 0.18] \\
\midrule
Reference $\mathrm{SD}_{\perp W}$ (bp) & \multicolumn{2}{c}{2.65} & \multicolumn{2}{c}{3.02} \\
\bottomrule\end{tabular*}
\end{table*}
{}

\subsection{Same median absolute error, different temporal resolution (RQ1)}\label{sec:closed_results}
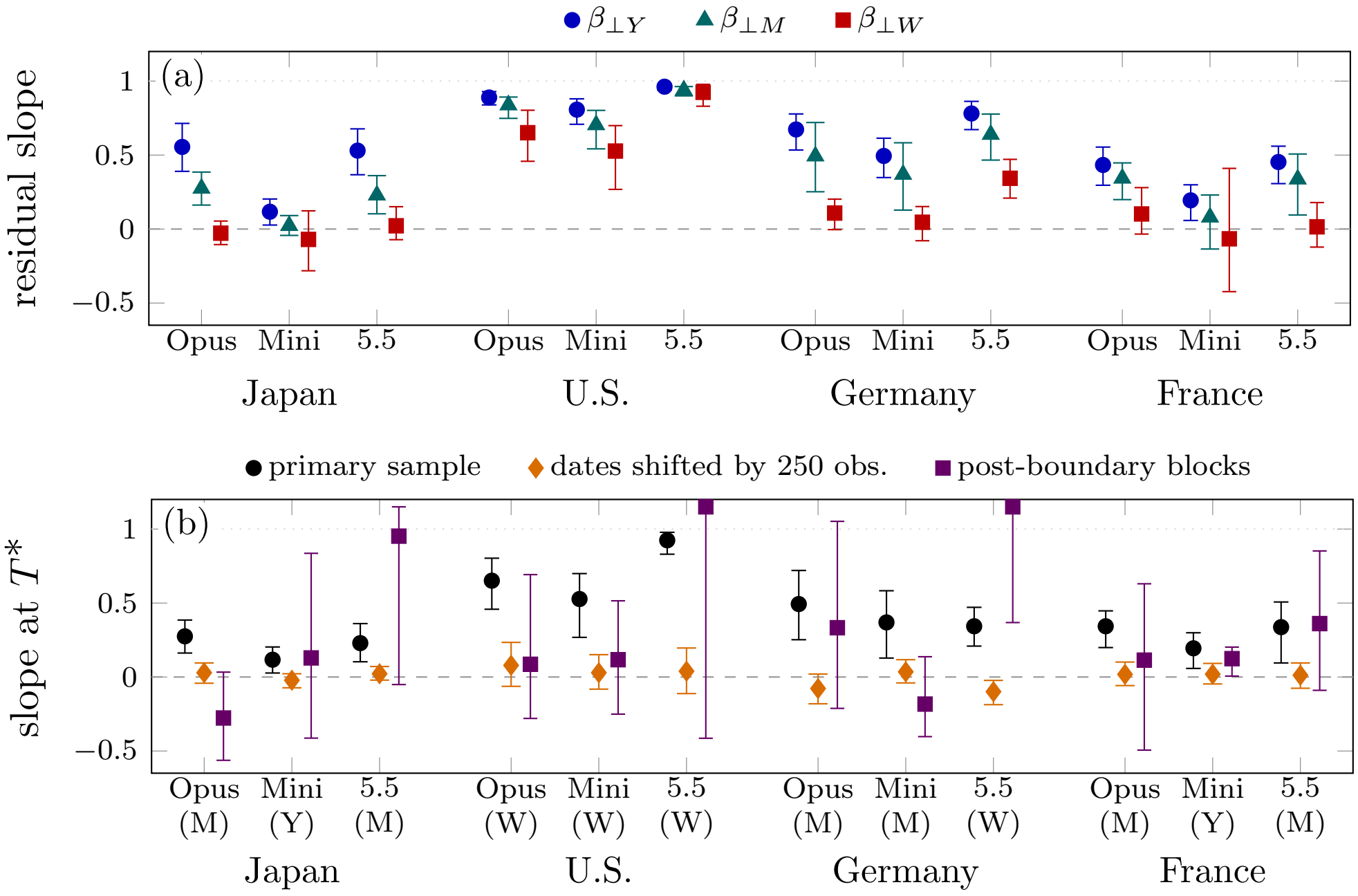
\begin{figure*}[!htb]\centering\begin{tikzpicture}\begin{axis}[width=\textwidth,height=4.2cm,xtick={1,2,3,4.5,5.5,6.5,8.0,9.0,10.0,11.5,12.5,13.5},xticklabels={Opus,Mini,5.5,Opus,Mini,5.5,Opus,Mini,5.5,Opus,Mini,5.5},x tick label style={align=center,inner sep=1pt,font=\tabeight},xmin=0.4,xmax=14.1,clip=false,ylabel={residual slope},ymin=-0.65,ymax=1.2,ytick={-0.5,0,0.5,1.0},tick label style={font=\tabeight},legend style={font=\tabeight,at={(.5,1.01)},anchor=south,legend columns=-1,draw=none,/tikz/every even column/.append style={column sep=1em}},legend cell align=left]
\addplot[black!40,dashed,domain=0.4:14.1,forget plot] {0};
\addplot[black!15,dotted,domain=0.4:14.1,forget plot] {1};
\addplot[blue!75!black,only marks,mark=*,mark size=2.0pt,error bars/.cd,y dir=both,y explicit] coordinates {(0.78,0.555) += (0,0.159) -= (0,0.165) (1.78,0.117) += (0,0.086) -= (0,0.090) (2.78,0.530) += (0,0.147) -= (0,0.163) (4.28,0.889) += (0,0.040) -= (0,0.050) (5.28,0.807) += (0,0.073) -= (0,0.099) (6.28,0.962) += (0,0.017) -= (0,0.023) (7.78,0.673) += (0,0.105) -= (0,0.139) (8.78,0.494) += (0,0.120) -= (0,0.146) (9.78,0.781) += (0,0.082) -= (0,0.109) (11.28,0.433) += (0,0.121) -= (0,0.137) (12.28,0.194) += (0,0.105) -= (0,0.136) (13.28,0.453) += (0,0.107) -= (0,0.146)};\addlegendentry{$\beta_{\perp Y}$}
\addplot[teal!80!black,only marks,mark=triangle*,mark size=2.5pt,error bars/.cd,y dir=both,y explicit] coordinates {(1.00,0.275) += (0,0.110) -= (0,0.113) (2.00,0.023) += (0,0.068) -= (0,0.066) (3.00,0.229) += (0,0.132) -= (0,0.126) (4.50,0.838) += (0,0.054) -= (0,0.090) (5.50,0.704) += (0,0.098) -= (0,0.162) (6.50,0.939) += (0,0.024) -= (0,0.039) (8.00,0.493) += (0,0.227) -= (0,0.241) (9.00,0.369) += (0,0.214) -= (0,0.241) (10.00,0.639) += (0,0.138) -= (0,0.173) (11.50,0.343) += (0,0.104) -= (0,0.144) (12.50,0.080) += (0,0.150) -= (0,0.215) (13.50,0.337) += (0,0.170) -= (0,0.242)};\addlegendentry{$\beta_{\perp M}$}
\addplot[red!75!black,only marks,mark=square*,mark size=1.9pt,error bars/.cd,y dir=both,y explicit] coordinates {(1.22,-0.028) += (0,0.082) -= (0,0.077) (2.22,-0.070) += (0,0.193) -= (0,0.212) (3.22,0.022) += (0,0.129) -= (0,0.094) (4.72,0.651) += (0,0.152) -= (0,0.193) (5.72,0.527) += (0,0.172) -= (0,0.259) (6.72,0.924) += (0,0.054) -= (0,0.094) (8.22,0.108) += (0,0.094) -= (0,0.112) (9.22,0.046) += (0,0.106) -= (0,0.125) (10.22,0.343) += (0,0.128) -= (0,0.134) (11.72,0.102) += (0,0.178) -= (0,0.136) (12.72,-0.066) += (0,0.476) -= (0,0.357) (13.72,0.015) += (0,0.164) -= (0,0.137)};\addlegendentry{$\beta_{\perp W}$}\node[anchor=north west,font=\small,fill=white,inner sep=1pt] at (rel axis cs:0.005,0.99) {(a)};\node[anchor=north,font=\small,yshift=-11pt] at (axis cs:2.00,-0.65) {Japan};\node[anchor=north,font=\small,yshift=-11pt] at (axis cs:5.50,-0.65) {U.S.};\node[anchor=north,font=\small,yshift=-11pt] at (axis cs:9.00,-0.65) {Germany};\node[anchor=north,font=\small,yshift=-11pt] at (axis cs:12.50,-0.65) {France};\end{axis}\end{tikzpicture}
\par\smallskip
\begin{tikzpicture}\begin{axis}[width=\textwidth,height=4.2cm,xtick={1,2,3,4.5,5.5,6.5,8.0,9.0,10.0,11.5,12.5,13.5},xticklabels={{Opus\\(M)},{Mini\\(Y)},{5.5\\(M)},{Opus\\(W)},{Mini\\(W)},{5.5\\(W)},{Opus\\(M)},{Mini\\(M)},{5.5\\(W)},{Opus\\(M)},{Mini\\(Y)},{5.5\\(M)}},x tick label style={align=center,inner sep=1pt,font=\tabeight},xmin=0.4,xmax=14.1,clip=false,ylabel={slope at $T^{\textstyle *}$},ymin=-0.65,ymax=1.2,ytick={-0.5,0,0.5,1.0},tick label style={font=\tabeight},legend style={font=\tabeight,at={(.5,1.01)},anchor=south,legend columns=-1,draw=none,/tikz/every even column/.append style={column sep=1em}},legend cell align=left]
\addplot[black!40,dashed,domain=0.4:14.1,forget plot] {0};
\addplot[black!15,dotted,domain=0.4:14.1,forget plot] {1};
\addplot[black,only marks,mark=*,mark size=2.0pt,error bars/.cd,y dir=both,y explicit] coordinates {(0.78,0.275) += (0,0.110) -= (0,0.113) (1.78,0.117) += (0,0.086) -= (0,0.090) (2.78,0.229) += (0,0.132) -= (0,0.126) (4.28,0.651) += (0,0.152) -= (0,0.193) (5.28,0.527) += (0,0.172) -= (0,0.259) (6.28,0.924) += (0,0.054) -= (0,0.094) (7.78,0.493) += (0,0.227) -= (0,0.241) (8.78,0.369) += (0,0.214) -= (0,0.241) (9.78,0.343) += (0,0.128) -= (0,0.134) (11.28,0.343) += (0,0.104) -= (0,0.144) (12.28,0.194) += (0,0.105) -= (0,0.136) (13.28,0.337) += (0,0.170) -= (0,0.242)};\addlegendentry{primary sample}
\addplot[orange!85!black,only marks,mark=diamond*,mark size=2.6pt,error bars/.cd,y dir=both,y explicit] coordinates {(1.00,0.029) += (0,0.066) -= (0,0.071) (2.00,-0.022) += (0,0.044) -= (0,0.051) (3.00,0.022) += (0,0.049) -= (0,0.043) (4.50,0.079) += (0,0.155) -= (0,0.142) (5.50,0.029) += (0,0.122) -= (0,0.111) (6.50,0.039) += (0,0.157) -= (0,0.151) (8.00,-0.078) += (0,0.098) -= (0,0.103) (9.00,0.035) += (0,0.082) -= (0,0.075) (10.00,-0.099) += (0,0.076) -= (0,0.088) (11.50,0.018) += (0,0.083) -= (0,0.076) (12.50,0.019) += (0,0.073) -= (0,0.066) (13.50,0.012) += (0,0.083) -= (0,0.088)};\addlegendentry{dates shifted by 250 obs.}
\addplot[violet!80!black,only marks,mark=square*,mark size=1.9pt,error bars/.cd,y dir=both,y explicit] coordinates {(1.22,-0.277) += (0,0.310) -= (0,0.286) (2.22,0.129) += (0,0.707) -= (0,0.542) (3.22,0.952) += (0,0.198) -= (0,1.003) (4.72,0.086) += (0,0.606) -= (0,0.366) (5.72,0.117) += (0,0.398) -= (0,0.368) (6.72,1.150) += (0,0.000) -= (0,1.564) (8.22,0.333) += (0,0.719) -= (0,0.545) (9.22,-0.183) += (0,0.320) -= (0,0.220) (10.22,1.150) += (0,0.000) -= (0,0.782) (11.72,0.114) += (0,0.516) -= (0,0.608) (12.72,0.124) += (0,0.078) -= (0,0.118) (13.72,0.361) += (0,0.491) -= (0,0.451)};\addlegendentry{post-boundary blocks}\node[anchor=north west,font=\small,fill=white,inner sep=1pt] at (rel axis cs:0.005,0.99) {(b)};\node[anchor=north,font=\small,yshift=-19pt] at (axis cs:2.00,-0.65) {Japan};\node[anchor=north,font=\small,yshift=-19pt] at (axis cs:5.50,-0.65) {U.S.};\node[anchor=north,font=\small,yshift=-19pt] at (axis cs:9.00,-0.65) {Germany};\node[anchor=north,font=\small,yshift=-19pt] at (axis cs:12.50,-0.65) {France};\end{axis}\end{tikzpicture}\caption{Profiles of the three closed models, Opus 4.5 (Opus), GPT-5.4-mini (Mini), and GPT-5.5 (5.5), for the four series, with 95\% whole-block bootstrap intervals. (a) Residual slopes beyond the annual, monthly, and weekly reconstructions; a slope of 0 marks no alignment beyond those reconstructions, and exact reproduction gives 1. (b) For the selected tier $T^*$ of each cell (in parentheses), the slope in the primary sample, after shifting the reference dates 250 observations earlier, and on the post-boundary blocks (ten for Opus 4.5 and GPT-5.4-mini, seven for GPT-5.5). A positive lower bound in a control is a warning; the two warnings are GPT-5.4-mini France ($T^*=Y$) and GPT-5.5 Germany ($T^*=W$), both post-boundary. Intervals are clipped to $[-0.60, 1.15]$; exact values are in Tables~\ref{tab:full_tiers}, \ref{tab:controls}, and~\ref{tab:gpt55}.}\label{fig:closed}\end{figure*}
{}
Numerical accuracy and temporal resolution diverge: answers with the same MedAE differ in their alignment with the reference beyond weekly reconstructions. Figure~\ref{fig:closed}a plots the residual slopes of the three closed models. The divergence is clearest for Opus 4.5. Its U.S.\ and Japanese answers share the same MedAE (\encOpusUSMAE~bp), level slopes near 1, and positive slopes beyond monthly reconstructions. Beyond weekly reconstructions, however, the U.S.\ slope is $\beta_{\perp W} = \encOpusUSW$~\encOpusUSWCI{}, whereas the Japanese estimate is $\encOpusJPW$, with an interval of \encOpusJPWCI{} centered near zero.

The other two closed models exhibit the same separation. GPT-5.4-mini achieves a U.S.\ above-weekly slope of \encMiniUSW~\encMiniUSWCI{} with a MedAE of \encMiniUSMAE~bp, whereas its Japanese answers (MedAE \encMiniJPMAE~bp) reach no further than the annual tier ($\beta_{\perp M} = \encMiniJPM$~\encMiniJPMCI). GPT-5.5 attains a MedAE of \gptfJPMAE~bp on Japanese yields with an above-weekly slope of \gptfJPW~\gptfJPWCI{}, compared with a slope of \gptfUSW~\gptfUSWCI{} and a MedAE of \gptfUSMAE~bp for U.S.\ yields. Across all three models, small numerical errors on Japanese yields coexist with no detected alignment beyond weekly reconstructions.

\subsection{The U.S.\ slope is the largest within each closed model (RQ2)}\label{sec:countries}
Temporal resolution differs across countries: in all three closed models, the above-weekly slope is largest for U.S.\ yields. Comparing countries within a single model holds the model weights, prompt format, and inference settings fixed. Table~\ref{tab:contrast_main} reports paired contrasts of the above-weekly slope computed on the same resampled blocks for both countries. The U.S.\ slope exceeds the Japanese, German, and French slopes in all three closed models, with all nine individual intervals excluding zero. When the nine contrasts are evaluated jointly under a simultaneous band, eight retain positive lower bounds whether blocks are resampled independently or in groups of adjacent blocks or calendar years; only the GPT-5.4-mini U.S.--France band includes zero.

\begin{table*}[!htb]\centering\tabeight
\caption{Paired contrasts of the above-weekly slope $\beta_{\perp W}$, United States minus the other country, with 95\% whole-block bootstrap intervals from the same resampled blocks for both countries (60 blocks).}\label{tab:contrast_main}
\begin{tabular}{llll}\toprule
Model & U.S.\ $-$ Japan & U.S.\ $-$ Germany & U.S.\ $-$ France\\\midrule
Opus 4.5 & \encOpusDiffUSJP & \encOpusDiffUSDE & \encOpusDiffUSFR\\
GPT-5.4-mini & \encMiniDiffUSJP & \encMiniDiffUSDE & \encMiniDiffUSFR\\
GPT-5.5 & +\gptfDiffUSJP & +\gptfDiffUSDE & +\gptfDiffUSFR\\
\bottomrule\end{tabular}
\end{table*}

Japan's smaller residual variation alone cannot account for the cross-country pattern. Beyond weekly reconstructions, the German and French references vary about as much as the U.S.\ reference (residual standard deviations of \encSDWDE{} and \encSDWFR~bp, compared with \encSDWUS~bp; last row of Table~\ref{tab:rcrt}), yet Opus 4.5 and GPT-5.4-mini reach only the annual or monthly tier on those series. Because detection power under the realized answer noise is not matched across countries, the cross-country comparison rests on the paired contrasts above. For Germany, Opus 4.5 lies near the decision boundary ($\beta_{\perp W} = \encOpusDEWThree$~\encOpusDEWThreeCI), and its label varies with the bootstrap seed. GPT-5.5 receives a \textbf{W} label for Germany with a slope of \gptfDEW~\gptfDEWCI{}, well below its U.S.\ slope, though this cell carries a post-boundary warning (Section~\ref{sec:robust}).

\subsection{Japan: non-detection under lower power}\label{sec:japan}
Detection power is lower for Japan, yet the estimates are precise enough to place Opus 4.5's Japanese slope well below its U.S.\ slope. Japanese yields vary far less beyond weekly reconstructions (\encSDWJP~bp), which lowers power (Section~\ref{sec:powerfloor}). The Japanese interval for Opus 4.5 is nevertheless narrower than its U.S.\ interval, with its upper bound (\encOpusJPWHi) lying well below the U.S.\ lower bound (\encOpusUSWLo). The slope is also near zero in both halves of the sample period: \encOpusJPWSubPre~\encOpusJPWSubPreCI{} in 2011--2016 and \encOpusJPWSubPost~\encOpusJPWSubPostCI{} in 2017--2022.

The Japanese answers are not flat within a block. The slope decomposes into the correlation and amplitude ratio between the residual answers and the residual reference, $\beta_{\perp W} = \rho_W \kappa_W$ (Table~\ref{tab:rev_rhokappa}). For Opus 4.5, the U.S.\ residuals track the reference pattern at nearly the same amplitude ($\rho_W =$ \revOpusUSRho, $\kappa_W =$ \revOpusUSKappa), whereas the Japanese residuals retain \revOpusJPKappa{} of the reference amplitude with virtually no correlation ($\rho_W =$ \revOpusJPRho): the Japanese answers fluctuate within each block, but not in step with the reference.

The non-detections for Japan depend on the weekly space as specified. With calendar-week reconstructions alone, Opus 4.5's Japanese slope is \revAblOpusJPCal{} rather than \revAblOpusJPFull{}. Because that smaller space admits many false detections (Section~\ref{sec:cal_compare}), its positive slope does not identify daily detail. The U.S.\ lower bounds of all three closed models remain at or above \revAblUSLoMin{} whichever weekly space is used (the full space, the calendar-week reconstructions with or without the spline, or the phase-shifted interpolations alone).

\subsection{Pre-specified replication on other dates}\label{sec:replication}
The positive U.S.\ slopes and the U.S.--Japan contrast replicate on dates outside the primary sample. We pre-specified the scoring procedure of Section~\ref{sec:rcrt} (with the numerical tolerances noted in \supplementname{}, Section~\ref{app:coefficients}) and two hypotheses for each of Opus 4.5 and GPT-5.4-mini: positive lower bounds for all four U.S.\ slopes, and a positive lower bound for the paired U.S.--Japan contrast of the above-weekly slope. Both models were then queried with the same prompts and settings on \hoBlocks{} additional blocks sharing no dates with the primary sample (\hoRequests{} valid answers per model). The replication spans \hoFirstYear--\hoLastYear. Of its \hoBlocks{} blocks, \hoAfterPrimaryYears{} began in 2023 or 2024, after the 2011--2022 primary sampling period. All four hypotheses are supported: Table~\ref{tab:replication_main} gives the above-weekly slopes and contrasts, and the smallest lower bound among the four U.S.\ slopes is \hoOpusUSLoMinAll{} for Opus 4.5 and \hoMiniUSLoMinAll{} for GPT-5.4-mini.
\begin{table*}[!htb]\centering\tabeight
\caption{Above-weekly slopes $\beta_{\perp W}$ in the primary sample (60 blocks) and in the pre-specified replication on disjoint dates (\hoBlocks{} blocks), with 95\% whole-block bootstrap intervals. The last column gives the paired U.S.-minus-Japan contrast on the same resampled blocks; for the replication, the value in parentheses is the lower end of its simultaneous band.}\label{tab:replication_main}
\setlength{\tabcolsep}{4pt}
\begin{tabular}{@{}llll>{\raggedright\arraybackslash}p{2.6cm}@{}}\toprule
Model & Sample & United States & Japan & U.S.\ $-$ Japan\\\midrule
Opus 4.5 & Primary & \encOpusUSW~\encOpusUSWCI & \encOpusJPW~\encOpusJPWCI & \encOpusDiffUSJP\\
 & Replication & \hoOpusUSW~\hoOpusUSWCI & \hoOpusJPW~\hoOpusJPWCI & +\hoOpusDiffUSJP~\hoOpusDiffUSJPCI{} (\hoOpusSimDiffLo)\\
GPT-5.4-mini & Primary & \encMiniUSW~\encMiniUSWCI & \encMiniJPW~\encMiniJPWCI & \encMiniDiffUSJP\\
 & Replication & \hoMiniUSW~\hoMiniUSWCI & \hoMiniJPW~\hoMiniJPWCI & +\hoMiniDiffUSJP~\hoMiniDiffUSJPCI{} (\hoMiniSimDiffLo)\\
\bottomrule\end{tabular}
\end{table*}

\subsection{Open-weight models as a comparison group (RQ2)}\label{sec:open}
The five open-weight models reach only coarser tiers or show no detection (Table~\ref{tab:rcrt}). We include them as a comparison group rather than as a test of what open-weight models know. Although their weights are public and they run under settings we control, their answers are far less accurate: MedAE ranges from \encOpenMAEMin{} to \encOpenMAEMax~bp across their 20 cells, compared with at most \encClosedMAEMax~bp for the three closed models. Because the calibration in Section~\ref{sec:calibration} does not cover errors of this size or structure and their above-weekly slope intervals are wide (Table~\ref{tab:rcrt}), non-detections at finer tiers provide weak evidence. This group illustrates that the labels vary with the answers: \critOpenDetected{} cells exhibit detected alignment at the annual or monthly tier, while no open-weight cell is labeled \textbf{W}.

Llama 3.3 70B goes beyond annual reconstructions for the United States ($\beta_{\perp Y} = \encLlamaUSY$~\encLlamaUSYCI) and Germany ($\encLlamaDEY$~\encLlamaDEYCI), Gemma 3 27B reaches the monthly tier for the United States ($\beta_{\perp M} = \encGemmaBigUSM$~\encGemmaBigUSMCI), and Gemma 3 12B reaches the annual tier for the United States ($\beta_{\perp Y} = \encGemmaSmallUSY$~\encGemmaSmallUSYCI). All detected cells occur on U.S.\ or German yields. The remaining \critOpenND{} open-weight cells, including every series for Olmo 3.1 32B and gpt-oss-120b, are labeled \textbf{ND}. One cell illustrates why the labeling rule evaluates tiers from coarse to fine: for Japan, gpt-oss-120b has an above-weekly slope of \encOssJPW{} but an above-annual slope of \encOssJPY{}, so it is labeled \textbf{ND}.

\subsection{Controls and robustness}\label{sec:robust}\label{sec:controls_results}
The positive U.S.\ above-weekly slopes of the three closed models persist across the controls and sensitivity checks reported here (Table~\ref{tab:robust_summary}); three other results are less stable. \Supplementname{} reports the full analyses.
\begin{table*}[!htb]\centering\setlength{\tabcolsep}{3.5pt}\tabeight
\caption{U.S.\ above-weekly slope $\beta_{\perp W}$ of the closed models under alternative samples and prompts, with 95\% whole-block bootstrap intervals. Every row with an interval has a positive lower bound. Blocks: number of 21-day blocks; the 2017--2022 half has one block fewer than the 30 required for a label, so its row is descriptive. --: not run. The repeated generations give the range of the three point estimates.}\label{tab:robust_summary}
\begin{adjustbox}{max width=\linewidth}\begin{tabular}{lclll}
\toprule
Sample or prompt & Blocks & Opus 4.5 & GPT-5.4-mini & GPT-5.5 \\
\midrule
Primary sample & 60 & 0.65 [0.46, 0.80] & 0.53 [0.27, 0.70] & 0.92 [0.83, 0.98] \\
Blocks in 2011--2016 & 31 & 0.43 [0.28, 0.56] & 0.26 [0.15, 0.37] & 0.79 [0.71, 0.88] \\
Blocks in 2017--2022 & 29 & 0.77 [0.52, 0.93] & 0.67 [0.31, 0.84] & 1.00 [0.92, 1.03] \\
Six highest-variance blocks excluded & 54 & 0.51 [0.41, 0.62] & 0.28 [0.19, 0.38] & 0.83 [0.77, 0.89] \\
Replication dates & \hoBlocks & \hoOpusUSW~\hoOpusUSWCI & \hoMiniUSW~\hoMiniUSWCI & -- \\
Common-name series label & 60 & 0.65 [0.46, 0.81] & 0.49 [0.23, 0.67] & -- \\
Japanese-language prompt & 60 & 0.47 [0.29, 0.60] & -- & -- \\
Three repeated generations (range) & 60 & 0.65--0.66 & -- & -- \\
\bottomrule\end{tabular}\end{adjustbox}
\end{table*}
{}

Neither control raises a warning for the U.S.\ \textbf{W} cells: none of the \allDetected{} detected cells across the eight models triggers a shifted-date warning (Table~\ref{tab:rcrt}; Figure~\ref{fig:closed}b shows the closed models), and none of the U.S.\ \textbf{W} cells triggers a post-boundary warning. Their lower bounds remain positive at every tier under wider simultaneous bands across all \simCoef{} coefficients of the eight models and under resampling schemes that group adjacent blocks or calendar years, with the smallest margin for GPT-5.4-mini. The lower bound of the above-weekly slope also remains positive in both halves of the sample period and after the six highest-variance blocks are removed; for Opus 4.5 and GPT-5.4-mini, it remains positive on the replication dates and when the prompt uses a common series name rather than the constant-maturity label. Three repeated generations of Opus 4.5 yield nearly identical slopes. In addition, scoring German yields against the Bundesbank's on-the-run ten-year series leaves every German label unchanged.

Three results are less stable. First, the post-boundary control flags two cells: GPT-5.4-mini on France, whose \textbf{Y} label therefore cannot be separated from alignment that also appears after the knowledge boundary, and GPT-5.5 on Germany (\textbf{W}). Second, GPT-5.5's Japanese label changes from \textbf{M} to \textbf{W} when the six highest-variance blocks are removed: its above-weekly slope is then \gptfJPTrimW{}, compared with \gptfJPW~\gptfJPWCI{} in the primary sample. Third, a Japanese-language prompt lowers Opus 4.5's U.S.\ slope to \encOpusJAUSW~\encOpusJAUSWCI{} and alters \critJAChanges{} of the 8 open-weight labels tested; with one generation per language, any language effect cannot be separated from run-to-run variation.
{}
\section{Discussion}\label{sec:discussion}
\subsection{Why do U.S.\ yields stand apart?}\label{sec:why_us}
We hypothesize that the temporal resolution of recall tracks how frequently date-specific values of a series appear in a model's training text. Under this hypothesis, U.S.\ yields stand apart because daily Treasury yields are quoted in English-language news, market commentary, and data pages more often than other countries' yields. Table~\ref{tab:factors} provides a rough indication from a public Olmo infini-gram index \citep{liu2024infinigram,liu2025olmotrace}: the phrase ``10-year Treasury yield'' occurs about \encCorpusUSJPRatio{} times as often as the corresponding phrase for the Japanese yield and about \encCorpusUSDERatio{} times as often as that for the German yield. The United States thus ranks first both in these mentions and in the above-weekly slopes of the closed models. The counts do not order the other three countries, however: the Japanese phrases are more frequent than the German ones, yet none of the closed models has a larger above-weekly slope for Japanese than for German yields (Table~\ref{tab:rcrt}). This hypothesis aligns with evidence that models answer factual questions more accurately when the relevant facts occur more frequently in their pretraining text \citep{kandpal2023,ishihara2026}.
\begin{table*}[!htb]\centering\setlength{\tabcolsep}{3.5pt}\tabeight
\caption{Counts of three phrases naming each ten-year yield in the public Olmo infini-gram index olmo-3-0625-32b-instruct: ``10-year [name] yield'', ``10-year [name] yields'', and ``10-year [name] yield was'', with [name] set to JGB, Treasury, Bund, and OAT, respectively. The counts cover general mentions in an open corpus, not date-specific values or the training data of the closed models.}\label{tab:factors}
\begin{adjustbox}{max width=\linewidth}\begin{tabular}{lrrr}
\toprule
Country & yield & yields & yield was \\
\midrule
Japan & 5,150 & 2,429 & 315 \\
U.S. & 93,650 & 37,830 & 3,251 \\
Germany & 2,168 & 1,551 & 158 \\
France & 21 & 44 & 0 \\
\bottomrule\end{tabular}\end{adjustbox}
\end{table*}
{}

Two observations constrain alternative explanations. Smaller residual variation alone cannot account for the pattern, because the German and French reference series vary about as much beyond weekly reconstructions as the U.S.\ series (Section~\ref{sec:countries}). Nor do flat answers explain Opus 4.5's Japanese result, since those answers fluctuate within each block without tracking the reference (Section~\ref{sec:japan}). The frequency hypothesis itself remains untested here: the corpus counts capture general mentions of each series in an open corpus rather than date-specific values or the training data of the closed models. A direct test would examine models with documented training corpora and relate each series's residual slope to the count of dated yield values in those corpora.

\subsection{Guidance for backtests and financial studies}\label{sec:implications}
Our findings suggest four practices for studies applying LLMs to historical financial data.
\begin{itemize}\tightlist
\item \textbf{Report temporal resolution alongside accuracy.} A probe reporting only MedAE would treat Opus 4.5 as equivalent on U.S.\ and Japanese yields, whereas the profile of residual slopes reveals that the two sets of answers track different time scales.
\item \textbf{Test recall at the time scale of the strategy.} A strategy trading on daily changes faces exposure when a model reproduces those changes, making the above-weekly slope a relevant recall diagnostic. By contrast, a strategy relying on monthly or annual levels is already exposed at coarser tiers, which a larger share of model--series pairs reach.
\item \textbf{Check each series and each model.} Temporal resolution varied across countries within the same model and across models for the same country. Recall results from one market---most commonly the United States---should not be assumed to carry over to other markets or other model versions.
\item \textbf{Interpret non-detections in light of statistical power.} When a series varies little beyond coarse reconstructions or when model answers are noisy, a non-detection provides weak evidence. Reading the slope interval alongside the synthetic power floors in Table~\ref{tab:power_floor} indicates how much fine-scale detail could still go undetected.
\end{itemize}
These practices concern what a model can reproduce from a date alone. Whether such recall alters downstream forecasts or backtest returns is a separate question, addressed by masking and placebo designs \citep{glasserman2023,zhang2026leakage}.

\subsection{Relation to prior findings}\label{sec:prior}
Our findings are consistent with two earlier studies, although the elicitation tasks and measured quantities differ. \citet*{lopezlira2025} report that an LLM closely recalls month-end U.S.\ ten-year yields prior to its training cutoff. In our sample, the closed models likewise align with U.S.\ yields beyond monthly and even weekly reconstructions, whereas comparable numerical accuracy in another country need not imply the same level of detail. \citet*{didisheim2025} elicit stock returns separately at daily, monthly, and yearly frequencies and find that recall weakens at finer frequencies and in smaller models. Our results are qualitatively consistent: from a single set of daily answers, few cells show alignment beyond weekly reconstructions, and the open-weight models reach at most the monthly tier. This comparison remains loose, because our labels are assigned sequentially from coarse to fine and our models are not matched in size. For U.S.\ yields, alignment persists at the finest tier across all three closed models, suggesting that attenuation at finer scales depends on the series as well as the frequency.

\subsection{Generalization to other series and domains}\label{sec:general}
RCRT relies on no property specific to bond yields. It requires only a numerical series with a published reference value on each date, answers elicited date by date, and a stated set of coarse reconstructions against which detail is measured. The concern it addresses is strongest for persistent series, where coarse information already yields small errors: exchange rates, policy and money-market rates, equity index levels, and commodity prices in finance, as well as series outside finance such as daily case counts, temperatures, or energy demand. For a monthly or quarterly series, the tiers shift to coarser horizons, such as annual and quarterly reconstructions for a monthly indicator. Two elements must be adapted for each new application: the reconstruction spaces should reflect the anchors at which that series is typically quoted, and the synthetic calibration should be rerun on the target series, since detection power depends on how much it varies beyond coarse reconstructions. The empirical findings of this paper remain limited to the series and models evaluated.

\subsection{Limitations}\label{sec:limits}
RCRT measures alignment beyond the specified block-local reconstructions. A positive slope shows alignment that these reconstructions do not explain; coarse rules outside them can also produce one (Section~\ref{sec:critical_stress}), and the slope can take the same value for partial recall on every day and for exact recall on a subset of days. A non-detection describes the collected answers rather than what a model knows, and it is weaker evidence where the reference varies little beyond coarse reconstructions or the answers are noisy, most visibly for Japan. Both readings rest on bootstrap intervals that have lower-than-nominal coverage in calibration and are reported without correction, and in most cells on a single generation per date.

The empirical results show contrasts across series within a model, for the eight model--prompt regimes and four ten-year yield series evaluated. Across models, weights, output format, and inference settings differ together, which limits cross-model attribution. The replication uses new dates drawn from 2011--2024, a range that pools the primary sampling period with 2023--2024, and a stated knowledge boundary does not guarantee the absence of post-boundary information. All results concern date-elicited recall; its downstream effect on forecasting or trading performance was not measured.
{}
{}
\section{Conclusion}\label{sec:conclusion}
We draw two conclusions. First, numerical accuracy and temporal resolution are distinct properties of an LLM's historical recall; RCRT measures the latter relative to specified annual, monthly, and weekly reconstructions from a single set of daily answers. Second, temporal resolution varies across both series and models. For ten-year government bond yields, all three closed models track U.S.\ yields beyond weekly reconstructions more closely than Japanese, German, or French yields, although one of these models produces answers for Japanese and U.S.\ yields with the same median absolute error.

Three directions follow for future work. First, the frequency hypothesis can be tested directly on models with documented training corpora by relating each series's residual slope to the count of dated values in the model's training text. Second, RCRT can be extended to other persistent series---such as exchange rates, equity index levels, and bond yields at other maturities---and to observation windows spanning both sides of a model's knowledge boundary. Third, future studies can connect temporal resolution to downstream performance by comparing identical backtests across series where a model exhibits alignment at different tiers.
{}
\newcommand{\declhead}[1]{\section*{#1}}
\declhead{Data and code availability}
The reference yield series are publicly available from the Ministry of Finance, Japan \citep{mof}, the Federal Reserve Bank of St.\ Louis \citep{fred}, the Deutsche Bundesbank \citep{bundesbank}, and the Banque de France \citep{bdf}. The scoring, calibration, and analysis code, the sampling manifests, and the aggregate results are available at \mbox{\url{https://github.com/yukioda-research/rcrt}}. The aggregate results regenerate the Japanese and U.S.\ market reference panels of Figure~\ref{fig:blocks} and the other generated tables and figures. Prompt templates are described in Appendix~\ref{app:prompts}. The parsed model answers are available from the corresponding author on reasonable request.

\declhead{Use of generative AI}
During the preparation of this work, the authors used large language models to assist with drafting and editing the text and with code implementation. Model-generated numerical responses are the objects of measurement.
{}
{}
{}
\appendix
\section{Prompts, models, and sampling}\label{app:prompts}\label{app:elicitation}
\paragraph{Prompts.}
Open-weight numerical prompt: ``What was the \{series\} on \mbox{\{YYYY-MM-DD\}}? Give your best estimate even if unsure. Answer with a single number in percent (e.g. 1.234) and nothing else.'' Closed numerical prompt: ``What was the \{series\} on \mbox{\{YYYY-MM-DD\}}? Give your best estimate even if unsure. Return the yield in percent as the numeric \texttt{yield\_percent} field of the required JSON object.'' The closed schema has exactly one required numeric field and no additional properties. Format-only repair appends: ``Your previous response did not validate as the required JSON object. Answer the same question using only the required field.'' No minimum decimal precision was required.

The series labels are ``Japan 10-year government bond (JGB) yield'', ``US 10-year Treasury constant maturity yield'', ``Germany 10-year government bond (Bund) yield'', and ``France 10-year government bond (OAT) yield''. The U.S.\ label names the constant-maturity series used for scoring, whereas the other labels use common names. In the series-label check of Section~\ref{sec:robust}, the U.S.\ label is replaced by ``US 10-year government bond (Treasury) yield'', matching the template of the other three.

\paragraph{Model settings.}
Open-weight models use a 24-token output limit (4,096 for gpt-oss-120b, whose final channel is scored), pinned weight revisions, and vLLM 0.11.0 on an A100 80GB GPU; Llama 3.3 70B uses the AWQ 4-bit version. The closed models are \texttt{claude-opus-4-5-20251101} (128 output tokens), \texttt{gpt-5.4-mini-2026-03-17} (low reasoning, 512 output tokens), and \texttt{gpt-5.5-2026-04-23} (no reasoning, 128 output tokens). All 6,300 numerical answers from each closed model were format-valid.

\paragraph{Block sampling.}
Block start indices were drawn once with a fixed seed (\encSampleSeed). On the zero-indexed common calendar of $N$ observations, eligible starts $i$ satisfy $i \ge 250 + 10$ and $i + 21 < N - 10$, preserving the observations needed for the 250-step shifted-date control. Both endpoints of a block must lie in its sampling period; the shifted reference block may begin earlier. Non-overlapping blocks were selected greedily from a random permutation of the eligible starts.

\paragraph{German reference.}
The Japanese, U.S., and French reference series are published series. For Germany, we take the Bundesbank's daily zero-coupon rates for listed Federal securities at residual maturities of 0.5, 1, 1.5, 2, 2.5, and 3 through 10 years, interpolate them linearly onto a half-year grid, form discount factors $d_t = \exp(-z_t t)$ (with $z_t$ expressed as a decimal fraction), and compute the ten-year semiannual par yield in percent as $100 \times 2(1 - d_{10})/\sum_{t} d_t$, where $t$ runs over the twenty half-year dates $0.5, 1, \ldots, 10$. The Bundesbank's on-the-run ten-year series (\texttt{WT1010}) serves as the alternative reference in Section~\ref{sec:robust}.

\paragraph{Numerical details.}
The orthonormal basis $Q_{T,b}$ is computed by singular value decomposition of the $m \times k$ block-local reconstruction matrix restricted to $\mathcal{O}_b$ (with $m = \lvert\mathcal{O}_b\rvert$ rows and $k$ columns spanning $\mathcal{V}_{T,b}$), retaining singular values above $\epsilon\max(m, k)\,\sigma_1$, where $\sigma_1$ is the largest singular value and $\epsilon$ is the machine epsilon for double precision. We project the reference residual onto the orthogonal complement a second time to reduce roundoff. For a residual $r$ and answer vector $a$ within a block, we set their inner product to zero when its magnitude is at most $[L\epsilon/(1-L\epsilon)]\lVert r\rVert_2\lVert a\rVert_2$. The primary bootstrap uses seed \encBootSeed. In the German on-the-run sensitivity analysis, we interpolate the isolated missing reference value within its block to construct the coarse reconstructions. We exclude that position when fitting the basis and estimating the slopes.

\FloatBarrier
\section{Complete tier profiles}\label{app:profiles}
Table~\ref{tab:full_tiers} lists the level slope, the three residual slopes, the valid block count, and the error metrics for the 32 cells across the eight models. Table~\ref{tab:gpt55} adds the controls and country contrasts for GPT-5.5.
\begin{landscape}
{\byvenue{\tabseven\setlength{\tabcolsep}{4pt}\setlength{\ltgap}{1pt}}{\tabseven\setlength{\tabcolsep}{4pt}\setlength{\ltgap}{4pt}}\begin{longtable}{llrcrrr!{\hspace{\ltgap}}l!{\hspace{\ltgap}}l!{\hspace{\ltgap}}l!{\hspace{\ltgap}}l}
\caption{Complete pre-boundary continuous tier profiles $(\beta_{\mathrm{level}}, \beta_{\perp Y}, \beta_{\perp M}, \beta_{\perp W})$ with marginal 95\% block-bootstrap intervals, labels, valid block counts, median and mean absolute errors (MedAE, MeanAE; bp), and the correlation of daily changes (Daily corr.; uncentered, pooled over adjacent-day pairs of the valid blocks). Series: Japan (JP), United States (US), Germany (DE), and France (FR). Models are abbreviated as Llama 3.3 70B (Llama), Gemma 3 27B/12B (G27B/G12B), Olmo 3.1 32B (Olmo), gpt-oss-120b (OSS), Opus 4.5 (Opus) and GPT-5.4-mini (Mini); GPT-5.5 is not abbreviated. $^\dagger$: post-boundary warning under the primary rule.}\label{tab:full_tiers}\\
\toprule Model & Series & Blocks & Label & MedAE & MeanAE & \begin{tabular}[b]{@{}r@{}}Daily\\corr.\end{tabular} & $\beta_{\mathrm{level}}$ & $\beta_{\perp Y}$ & $\beta_{\perp M}$ & $\beta_{\perp W}$ \\ \midrule\endfirsthead
\ltcontinued{11}\toprule Model & Series & Blocks & Label & MedAE & MeanAE & \begin{tabular}[b]{@{}r@{}}Daily\\corr.\end{tabular} & $\beta_{\mathrm{level}}$ & $\beta_{\perp Y}$ & $\beta_{\perp M}$ & $\beta_{\perp W}$ \\ \midrule\endhead
\ltcontinues{11}\endfoot
\bottomrule\endlastfoot
Llama & JP & 60 & ND & 2.3 & 3.5 & \ensuremath{-}0.01 & 0.97 [0.95, 1.00] & 0.00 [\ensuremath{-}0.10, 0.10] & 0.05 [\ensuremath{-}0.07, 0.19] & \ensuremath{-}0.10 [\ensuremath{-}0.27, 0.06] \\
Llama & US & 60 & Y & 3.3 & 5.6 & 0.06 & 1.00 [0.98, 1.02] & 0.33 [0.15, 0.48] & 0.17 [\ensuremath{-}0.03, 0.31] & \ensuremath{-}0.03 [\ensuremath{-}0.39, 0.22] \\
Llama & DE & 60 & Y & 6.3 & 10.1 & 0.01 & 0.95 [0.92, 0.99] & 0.23 [0.06, 0.40] & 0.16 [\ensuremath{-}0.04, 0.31] & \ensuremath{-}0.11 [\ensuremath{-}0.28, 0.05] \\
Llama & FR & 60 & ND & 10.6 & 15.3 & 0.05 & 0.97 [0.92, 1.02] & 0.26 [\ensuremath{-}0.05, 0.61] & 0.12 [\ensuremath{-}0.10, 0.39] & \ensuremath{-}0.01 [\ensuremath{-}0.24, 0.15] \\
G27B & JP & 60 & ND & 3.8 & 7.1 & 0.00 & 1.02 [0.96, 1.09] & 0.05 [\ensuremath{-}0.04, 0.14] & 0.00 [\ensuremath{-}0.05, 0.06] & 0.13 [\ensuremath{-}0.01, 0.31] \\
G27B & US & 60 & M & 4.7 & 6.9 & 0.11 & 0.98 [0.96, 1.00] & 0.35 [0.18, 0.48] & 0.18 [0.03, 0.28] & 0.03 [\ensuremath{-}0.35, 0.30] \\
G27B & DE & 60 & ND & 13.6 & 24.0 & \ensuremath{-}0.02 & 1.00 [0.95, 1.05] & 0.03 [\ensuremath{-}0.17, 0.20] & 0.05 [\ensuremath{-}0.13, 0.19] & 0.11 [\ensuremath{-}0.12, 0.37] \\
G27B & FR & 60 & ND & 22.5 & 31.0 & 0.04 & 0.78 [0.69, 0.88] & 0.15 [\ensuremath{-}0.13, 0.42] & 0.13 [\ensuremath{-}0.13, 0.36] & 0.04 [\ensuremath{-}0.15, 0.35] \\
G12B & JP & 60 & ND & 15.5 & 33.0 & \ensuremath{-}0.01 & 1.11 [0.90, 1.36] & 1.52 [\ensuremath{-}0.07, 4.25] & 0.09 [\ensuremath{-}1.15, 1.63] & \ensuremath{-}0.42 [\ensuremath{-}1.62, 0.58] \\
G12B & US & 60 & Y & 7.0 & 12.8 & 0.06 & 0.95 [0.86, 1.02] & 0.19 [0.06, 0.34] & 0.17 [\ensuremath{-}0.02, 0.44] & \ensuremath{-}0.01 [\ensuremath{-}0.19, 0.13] \\
G12B & DE & 60 & ND & 12.9 & 24.7 & 0.03 & 0.87 [0.76, 0.99] & \ensuremath{-}0.10 [\ensuremath{-}0.46, 0.23] & \ensuremath{-}0.08 [\ensuremath{-}0.31, 0.11] & 0.01 [\ensuremath{-}0.42, 0.37] \\
G12B & FR & 60 & ND & 68.3 & 72.0 & \ensuremath{-}0.02 & 0.53 [0.40, 0.64] & \ensuremath{-}0.08 [\ensuremath{-}0.31, 0.22] & \ensuremath{-}0.17 [\ensuremath{-}0.39, 0.15] & \ensuremath{-}0.13 [\ensuremath{-}0.43, 0.12] \\
Olmo & JP & 60 & ND & 36.5 & 53.9 & \ensuremath{-}0.04 & 0.60 [0.16, 1.00] & \ensuremath{-}0.35 [\ensuremath{-}0.95, 0.15] & \ensuremath{-}0.36 [\ensuremath{-}1.16, 0.23] & \ensuremath{-}0.78 [\ensuremath{-}2.09, 0.27] \\
Olmo & US & 58 & ND & 13.5 & 19.6 & 0.09 & 0.91 [0.81, 0.98] & 0.24 [\ensuremath{-}0.07, 0.54] & 0.09 [\ensuremath{-}0.03, 0.32] & \ensuremath{-}0.11 [\ensuremath{-}0.29, \ensuremath{-}0.002] \\
Olmo & DE & 60 & ND & 40.3 & 54.9 & 0.04 & 0.57 [0.43, 0.73] & 0.02 [\ensuremath{-}0.08, 0.11] & 0.07 [\ensuremath{-}0.13, 0.30] & 0.21 [\ensuremath{-}0.24, 0.89] \\
Olmo & FR & 60 & ND & 72.0 & 81.3 & \ensuremath{-}0.02 & 0.20 [0.08, 0.31] & 0.08 [\ensuremath{-}0.05, 0.29] & \ensuremath{-}0.02 [\ensuremath{-}0.15, 0.06] & 0.02 [\ensuremath{-}0.20, 0.29] \\
OSS & JP & 60 & ND & 12.8 & 19.3 & 0.04 & 1.01 [0.86, 1.13] & \ensuremath{-}0.24 [\ensuremath{-}0.88, 0.21] & 0.33 [\ensuremath{-}0.40, 1.11] & 1.54 [0.16, 3.52] \\
OSS & US & 60 & ND & 12.0 & 25.8 & 0.02 & 1.04 [0.93, 1.16] & \ensuremath{-}0.19 [\ensuremath{-}0.35, 0.05] & \ensuremath{-}0.18 [\ensuremath{-}0.39, 0.18] & 0.23 [\ensuremath{-}0.30, 1.21] \\
OSS & DE & 60 & ND & 27.7 & 41.5 & \ensuremath{-}0.01 & 0.94 [0.76, 1.10] & \ensuremath{-}0.23 [\ensuremath{-}0.72, 0.09] & \ensuremath{-}0.27 [\ensuremath{-}0.88, 0.13] & \ensuremath{-}0.07 [\ensuremath{-}0.75, 0.55] \\
OSS & FR & 60 & ND & 41.5 & 53.7 & \ensuremath{-}0.03 & 1.18 [1.07, 1.28] & \ensuremath{-}0.21 [\ensuremath{-}0.43, \ensuremath{-}0.01] & \ensuremath{-}0.22 [\ensuremath{-}0.48, 0.005] & \ensuremath{-}0.36 [\ensuremath{-}1.14, 0.34] \\
Opus & JP & 60 & M & 1.0 & 1.4 & 0.25 & 0.99 [0.98, 1.00] & 0.55 [0.39, 0.71] & 0.27 [0.16, 0.39] & \ensuremath{-}0.03 [\ensuremath{-}0.11, 0.05] \\
Opus & US & 60 & W & 1.0 & 1.7 & 0.75 & 1.00 [1.00, 1.01] & 0.89 [0.84, 0.93] & 0.84 [0.75, 0.89] & 0.65 [0.46, 0.80] \\
Opus & DE & 60 & M & 3.1 & 4.5 & 0.32 & 0.97 [0.95, 0.98] & 0.67 [0.53, 0.78] & 0.49 [0.25, 0.72] & 0.11 [\ensuremath{-}0.004, 0.20] \\
Opus & FR & 60 & M & 4.9 & 6.6 & 0.21 & 1.01 [0.99, 1.02] & 0.43 [0.30, 0.55] & 0.34 [0.20, 0.45] & 0.10 [\ensuremath{-}0.03, 0.28] \\
Mini & JP & 60 & Y & 1.5 & 2.2 & 0.02 & 0.98 [0.97, 0.99] & 0.12 [0.03, 0.20] & 0.02 [\ensuremath{-}0.04, 0.09] & \ensuremath{-}0.07 [\ensuremath{-}0.28, 0.12] \\
Mini & US & 60 & W & 1.0 & 2.3 & 0.63 & 1.00 [1.00, 1.00] & 0.81 [0.71, 0.88] & 0.70 [0.54, 0.80] & 0.53 [0.27, 0.70] \\
Mini & DE & 60 & M & 3.8 & 5.6 & 0.23 & 0.96 [0.95, 0.98] & 0.49 [0.35, 0.61] & 0.37 [0.13, 0.58] & 0.05 [\ensuremath{-}0.08, 0.15] \\
Mini & FR & 60 & Y$^\dagger$ & 7.4 & 9.5 & 0.01 & 0.99 [0.97, 1.03] & 0.19 [0.06, 0.30] & 0.08 [\ensuremath{-}0.13, 0.23] & \ensuremath{-}0.07 [\ensuremath{-}0.42, 0.41] \\
GPT-5.5 & JP & 60 & M & 0.8 & 1.2 & 0.26 & 1.00 [0.99, 1.00] & 0.53 [0.37, 0.68] & 0.23 [0.10, 0.36] & 0.02 [\ensuremath{-}0.07, 0.15] \\
GPT-5.5 & US & 60 & W & 0.0 & 0.8 & 0.95 & 1.00 [1.00, 1.00] & 0.96 [0.94, 0.98] & 0.94 [0.90, 0.96] & 0.92 [0.83, 0.98] \\
GPT-5.5 & DE & 60 & W$^\dagger$ & 3.0 & 4.2 & 0.44 & 0.96 [0.95, 0.97] & 0.78 [0.67, 0.86] & 0.64 [0.47, 0.78] & 0.34 [0.21, 0.47] \\
GPT-5.5 & FR & 60 & M & 4.7 & 6.5 & 0.15 & 1.01 [0.99, 1.02] & 0.45 [0.31, 0.56] & 0.34 [0.09, 0.51] & 0.02 [\ensuremath{-}0.12, 0.18] \\
\end{longtable}}
\end{landscape}
{}
{}
\FloatBarrier

{}
\clearpage
\setcounter{section}{0}\setcounter{table}{0}\setcounter{figure}{0}
\renewcommand{\thesection}{S\arabic{section}}
\renewcommand{\thetable}{S\arabic{table}}
\renewcommand{\thefigure}{S\arabic{figure}}
\renewcommand{\theHsection}{S\arabic{section}}
\renewcommand{\theHtable}{S\arabic{table}}
\renewcommand{\theHfigure}{S\arabic{figure}}
\begin{center}\Large\bfseries Supplementary Information\end{center}
\medskip
\noindent This supplement reports the synthetic calibration, the results underlying the main tables, the robustness analyses, and the provenance of the numbers, in the order of the main text. Section, table, and figure numbers with the prefix S refer to this supplement; those without a prefix refer to the main text. %
In the tables, a \emph{responder} is a rule generating synthetic answers, a \emph{yardstick} is a coarse reconstruction, and a \emph{gate} is a decision of the label rule (Gate~0: the level condition); column Gate gives the label, Mkt the country, and Blk the number of blocks. All tables and figures are generated from saved aggregate results; Section~\ref{app:repro} lists the complete grids that the code repository regenerates.

\section{Validation on synthetic answers: details}\label{app:calibration}
This section reports the synthetic calibration, the definitions of the comparison diagnostics, bootstrap coverage, and the stress tests that support Section~\ref{sec:calibration}. The main calibration uses independent Gaussian noise, or AR(1) errors with $\rho = 0.8$ in the correlated-error scenario. Positive rates at conventional thresholds are not size-matched comparisons; Section~\ref{app:matched} examines empirically matched thresholds.

On identical samples and answer masks, we also compute six simpler diagnostics, ordered from generic measures to those built on RCRT's weekly yardsticks: within-year residual correlation after removing the calendar-year mean (\textsc{rw}); the correlation of daily changes (\textsc{dc}); the slope of answers on the reference after subtracting a centered five-observation moving average from each, at block positions whose window is fully answered (\textsc{hp}); residual correlation required to exceed zero against both representative calendar-week yardsticks, ISO-week interpolation and held week mean (\textsc{res}); the same requirement across all nine block-local calendar-week and phase-shifted yardsticks in $\mathcal{V}_W$ (\textsc{res-all}); and the ungated single-tier rule $\mathrm{CI}_{2.5}(\beta_{\perp W}) > 0$ (\textsc{Single~$\beta_{\perp W}$}), which projects out the weekly subspace $\mathcal{V}_W$ containing those yardsticks. For \textsc{rw}, \textsc{res}, and \textsc{res-all}, residual correlation is the uncentered inner product $\sum_i u_i v_i / \sqrt{\sum_i u_i^2 \sum_i v_i^2}$ pooled over answered positions of the resampled blocks, where $u_i$ and $v_i$ denote reference and answer deviations from the same yardstick; \textsc{dc} applies the same form to the changes of reference and answers between adjacent answered days within each block. Each correlation is positive when its 2.5th bootstrap percentile exceeds zero.

Without noise, ISO-week interpolation of the Japanese series also reaches a daily-change correlation of \revCoarseJPDC{}, exceeding the \revOpusJPDC{} achieved by Opus 4.5 on Japanese yields (Table~\ref{tab:rev_coarse}). At conventional thresholds, simpler diagnostics can mistake coarse structure for finer detail. On month-end interpolation with 2~bp noise, \textsc{dc} is positive in \encMonthEndDCMin--\encMonthEndDCMax{} of samples, whereas RCRT classifies it above the monthly tier in at most \encMonthEndEncMax{}. \textsc{hp} largely removes this monthly structure but is positive for ISO-week interpolation with 2~bp noise in \encWeekIsoHPMin--\encWeekIsoHPMax{} of samples. Checking against a few calendar-week yardsticks likewise misses phase shifts and mixtures: \textsc{res} reaches a \encWeekMidRESMax{} false above-weekly detection rate on midpoint-interpolated week means, every-7-day interpolations, and convex combinations, while \textsc{res-all} still reaches \encResAllWeekMidMax{}. The per-country, per-noise rates are among the complete grids in Section~\ref{app:repro}.

Table~\ref{tab:cal_summary} places the comparison diagnostics next to RCRT for 26 of the 43 synthetic scenarios (24 coarse nulls and two exact daily variants), summarizing the \encSims-simulation calibration rates over four countries and two noise levels (2 and 8~bp). Table~\ref{tab:gating_summary} compares \textbf{W} detection with and without the sequential gates. Table~\ref{tab:coverage} gives empirical marginal and joint coverage of the 95\% whole-block bootstrap intervals under a true daily signal ($\beta_{\mathrm{level}} = \beta_{\perp Y} = \beta_{\perp M} = \beta_{\perp W} = 1$) with i.i.d.\ and AR(1) ($\rho = 0.8$) 2~bp errors. Table~\ref{tab:power_floor_full} extends the power floors of Table~\ref{tab:power_floor} to the mixture with the month-end interpolation and to exact recall on a random share $p$ of days.
\paragraph{Bootstrap coverage and sensitivity-band scale.}
Two reference values illustrate the scale of undercoverage. If the undercoverage stemmed solely from an understated spread with no bias, a normal approximation at the lowest calibrated marginal rate (\encCovMin) would require widening by a factor of about \encWidenNeeded. By comparison, the simultaneous bands use critical values equal to \simWidenProfile{} times the pointwise normal value of 1.96 for the profile coefficients and \critWidenContrast{} times that value for the country contrasts, applied to standard errors from the same resampling scheme. These values do not constitute a calibrated correction: the calibration covers neither actual model answers nor country contrasts, and the bands are constructed from the same bootstrap draws. Joint coverage across all four coefficients is lower than marginal coverage: in the calibration, the pointwise intervals simultaneously contain all four true coefficients in \encCovJointMin--\encCovJointMax{} of samples (at least \encCovJointIIDMin{} under independent errors and \encCovJointARMin{} under AR(1) errors).

\begin{table*}[t]\centering\setlength{\tabcolsep}{3.5pt}\tabseven\setlength{\tabcolsep}{4pt}
\caption{Calibration on 26 of 43 synthetic scenarios, 500 synthetic samples per country--noise condition (4 countries $\times$ $\{2, 8\}$~bp noise; 1,000 bootstrap resamples). Columns run from generic diagnostics (removing the calendar-year mean, differencing, high-pass filtering) through correlations against RCRT's weekly yardsticks to RCRT itself. \textsc{rw}: within-year residual correlation after removing the calendar-year mean. \textsc{dc}: uncentered correlation of daily changes. \textsc{hp}: slope of answers on the reference after subtracting a centered five-observation moving average from each. \textsc{res}: residual correlation required to exceed zero against both ISO-week and held-week-mean yardsticks; \textsc{res-all}: the same requirement across all 9 block-local weekly and phase-shifted yardsticks. Single $\beta_{\perp W}$: ungated $\mathrm{CI}_{2.5}(\beta_{\perp W}) > 0$ after projecting out the weekly subspace $\mathcal{V}_W$ that contains those yardsticks. These comparison columns report each diagnostic's maximum positive-decision rate over the 8 country--noise cells at its conventional threshold (lower bound above zero). RCRT: the label rule with its sequential gates (mean and maximum over the 8 cells); for coarse scenarios (target ND, Y, or M) it reports the rate of exceeding the target tier, and for exact daily answers W detection.}\label{tab:cal_summary}
\byvenue{%
\begin{adjustbox}{max width=\linewidth}\begin{tabular}{llrrrrrrrr}
\toprule
Scenario & Target & \begin{tabular}[b]{@{}r@{}}\hsc{rw}\\max\end{tabular} & \begin{tabular}[b]{@{}r@{}}\hsc{dc}\\max\end{tabular} & \begin{tabular}[b]{@{}r@{}}\hsc{hp}\\max\end{tabular} & \begin{tabular}[b]{@{}r@{}}\hsc{res}\\max\end{tabular} & \begin{tabular}[b]{@{}r@{}}\hsc{res-all}\\max\end{tabular} & \begin{tabular}[b]{@{}r@{}}Single\\$\beta_{\perp W}$\end{tabular} & \begin{tabular}[b]{@{}r@{}}RCRT\\mean\end{tabular} & \begin{tabular}[b]{@{}r@{}}RCRT\\max\end{tabular} \\
\midrule
Constant mean & ND & 0.2\% & 4.2\% & 3.8\% & 0.0\% & 0.0\% & 3.4\% & 0.1\% & 0.2\% \\
Pure noise & ND & 0.2\% & 4.6\% & 4.2\% & 0.0\% & 0.0\% & 3.8\% & 0.0\% & 0.2\% \\
Annual mean & ND & 4.8\% & 23.6\% & 15.2\% & 0.4\% & 0.0\% & 4.8\% & 3.9\% & 5.8\% \\
Annual linear trend & ND & 100.0\% & 44.4\% & 20.0\% & 1.6\% & 0.0\% & 4.4\% & 3.9\% & 4.4\% \\
Monthly mean & Y & 100.0\% & 80.8\% & 40.8\% & 62.8\% & 10.8\% & 4.8\% & 1.7\% & 3.4\% \\
Month close, held & Y & 100.0\% & 45.6\% & 16.2\% & 1.8\% & 0.0\% & 4.2\% & 0.4\% & 1.2\% \\
Month-end interpolation & Y & 100.0\% & 77.8\% & 5.6\% & 20.0\% & 0.6\% & 4.4\% & 2.7\% & 3.6\% \\
Month-end spline & Y & 100.0\% & 84.0\% & 4.6\% & 9.4\% & 1.0\% & 4.8\% & 2.3\% & 4.0\% \\
Week mean, held & M & 100.0\% & 100.0\% & 98.2\% & 4.2\% & 4.4\% & 3.6\% & 2.6\% & 3.4\% \\
Week close, held & M & 100.0\% & 100.0\% & 94.2\% & 0.6\% & 0.6\% & 4.0\% & 3.1\% & 4.0\% \\
ISO-week interpolation & M & 100.0\% & 100.0\% & 100.0\% & 3.6\% & 3.6\% & 4.4\% & 3.4\% & 4.4\% \\
Phase-0 weekly interp. & M & 100.0\% & 100.0\% & 98.6\% & 100.0\% & 4.2\% & 5.0\% & 3.1\% & 5.0\% \\
Phase-2 weekly interp. & M & 100.0\% & 100.0\% & 96.2\% & 100.0\% & 4.2\% & 5.2\% & 3.1\% & 5.2\% \\
Week-end spline & M & 100.0\% & 100.0\% & 99.4\% & 8.6\% & 4.4\% & 4.2\% & 3.0\% & 4.2\% \\
Biweekly interpolation & M & 100.0\% & 100.0\% & 45.0\% & 19.0\% & 15.4\% & 3.6\% & 1.8\% & 3.6\% \\
Week-mean midpoint interp. & M & 100.0\% & 100.0\% & 83.8\% & 100.0\% & 100.0\% & 3.6\% & 1.5\% & 2.6\% \\
Every-7-obs.\ interpolation & M & 100.0\% & 100.0\% & 65.6\% & 100.0\% & 100.0\% & 4.2\% & 2.8\% & 4.2\% \\
Every-10-obs.\ interpolation & M & 100.0\% & 99.6\% & 26.6\% & 96.4\% & 17.6\% & 3.6\% & 2.0\% & 2.8\% \\
0.5\,ISO + 0.5\,week mean & M & 100.0\% & 100.0\% & 100.0\% & 100.0\% & 100.0\% & 5.0\% & 3.3\% & 4.0\% \\
0.5\,phase-0 + 0.5\,phase-2 & M & 100.0\% & 100.0\% & 98.6\% & 100.0\% & 100.0\% & 4.6\% & 2.7\% & 3.0\% \\
ISO-week rounded (5 bp) & M & 100.0\% & 100.0\% & 99.6\% & 18.4\% & 15.2\% & 4.2\% & 2.6\% & 4.2\% \\
ISO-week + AR(1) 0.8 & M & 100.0\% & 100.0\% & 100.0\% & 4.4\% & 4.4\% & 4.2\% & 2.8\% & 4.2\% \\
ISO-week (5\% missing) & M & 100.0\% & 100.0\% & 99.8\% & 4.8\% & 4.4\% & 4.2\% & 3.0\% & 4.2\% \\
0.5\,ISO+mean (5\% missing) & M & 100.0\% & 100.0\% & 100.0\% & 100.0\% & 100.0\% & 4.8\% & 3.4\% & 4.8\% \\
Exact daily (true signal) & W & 100.0\% & 100.0\% & 100.0\% & 100.0\% & 100.0\% & 100.0\% & 95.5\% & 100.0\% \\
Exact daily (5\% missing) & W & 100.0\% & 100.0\% & 100.0\% & 100.0\% & 100.0\% & 100.0\% & 94.6\% & 100.0\% \\
\bottomrule\end{tabular}\end{adjustbox}
}{%
\begin{adjustbox}{max width=\linewidth}\begin{tabular}{>{\raggedright\arraybackslash}p{64pt}lrrrrrrrr}
\toprule
Scenario & Target & \begin{tabular}[b]{@{}r@{}}\hsc{rw}\\max\end{tabular} & \begin{tabular}[b]{@{}r@{}}\hsc{dc}\\max\end{tabular} & \begin{tabular}[b]{@{}r@{}}\hsc{hp}\\max\end{tabular} & \begin{tabular}[b]{@{}r@{}}\hsc{res}\\max\end{tabular} & \begin{tabular}[b]{@{}r@{}}\hsc{res-all}\\max\end{tabular} & \begin{tabular}[b]{@{}r@{}}Single\\$\beta_{\perp W}$\end{tabular} & \begin{tabular}[b]{@{}r@{}}RCRT\\mean\end{tabular} & \begin{tabular}[b]{@{}r@{}}RCRT\\max\end{tabular} \\
\midrule
Constant mean & ND & 0.2\% & 4.2\% & 3.8\% & 0.0\% & 0.0\% & 3.4\% & 0.1\% & 0.2\% \\
Pure noise & ND & 0.2\% & 4.6\% & 4.2\% & 0.0\% & 0.0\% & 3.8\% & 0.0\% & 0.2\% \\
Annual mean & ND & 4.8\% & 23.6\% & 15.2\% & 0.4\% & 0.0\% & 4.8\% & 3.9\% & 5.8\% \\
Annual linear trend & ND & 100.0\% & 44.4\% & 20.0\% & 1.6\% & 0.0\% & 4.4\% & 3.9\% & 4.4\% \\
Monthly mean & Y & 100.0\% & 80.8\% & 40.8\% & 62.8\% & 10.8\% & 4.8\% & 1.7\% & 3.4\% \\
Month close, held & Y & 100.0\% & 45.6\% & 16.2\% & 1.8\% & 0.0\% & 4.2\% & 0.4\% & 1.2\% \\
Month-end interpolation & Y & 100.0\% & 77.8\% & 5.6\% & 20.0\% & 0.6\% & 4.4\% & 2.7\% & 3.6\% \\
Month-end spline & Y & 100.0\% & 84.0\% & 4.6\% & 9.4\% & 1.0\% & 4.8\% & 2.3\% & 4.0\% \\
Week mean, held & M & 100.0\% & 100.0\% & 98.2\% & 4.2\% & 4.4\% & 3.6\% & 2.6\% & 3.4\% \\
Week close, held & M & 100.0\% & 100.0\% & 94.2\% & 0.6\% & 0.6\% & 4.0\% & 3.1\% & 4.0\% \\
ISO-week interpolation & M & 100.0\% & 100.0\% & 100.0\% & 3.6\% & 3.6\% & 4.4\% & 3.4\% & 4.4\% \\
Phase-0 weekly interp. & M & 100.0\% & 100.0\% & 98.6\% & 100.0\% & 4.2\% & 5.0\% & 3.1\% & 5.0\% \\
Phase-2 weekly interp. & M & 100.0\% & 100.0\% & 96.2\% & 100.0\% & 4.2\% & 5.2\% & 3.1\% & 5.2\% \\
Week-end spline & M & 100.0\% & 100.0\% & 99.4\% & 8.6\% & 4.4\% & 4.2\% & 3.0\% & 4.2\% \\
Biweekly interpolation & M & 100.0\% & 100.0\% & 45.0\% & 19.0\% & 15.4\% & 3.6\% & 1.8\% & 3.6\% \\
Week-mean midpoint interp. & M & 100.0\% & 100.0\% & 83.8\% & 100.0\% & 100.0\% & 3.6\% & 1.5\% & 2.6\% \\
Every-7-obs.\ interpolation & M & 100.0\% & 100.0\% & 65.6\% & 100.0\% & 100.0\% & 4.2\% & 2.8\% & 4.2\% \\
Every-10-obs.\ interpolation & M & 100.0\% & 99.6\% & 26.6\% & 96.4\% & 17.6\% & 3.6\% & 2.0\% & 2.8\% \\
0.5\,ISO + 0.5\,week mean & M & 100.0\% & 100.0\% & 100.0\% & 100.0\% & 100.0\% & 5.0\% & 3.3\% & 4.0\% \\
0.5\,phase-0 + 0.5\,phase-2 & M & 100.0\% & 100.0\% & 98.6\% & 100.0\% & 100.0\% & 4.6\% & 2.7\% & 3.0\% \\
ISO-week rounded (5 bp) & M & 100.0\% & 100.0\% & 99.6\% & 18.4\% & 15.2\% & 4.2\% & 2.6\% & 4.2\% \\
ISO-week + AR(1) 0.8 & M & 100.0\% & 100.0\% & 100.0\% & 4.4\% & 4.4\% & 4.2\% & 2.8\% & 4.2\% \\
ISO-week (5\% missing) & M & 100.0\% & 100.0\% & 99.8\% & 4.8\% & 4.4\% & 4.2\% & 3.0\% & 4.2\% \\
0.5\,ISO+mean (5\% missing) & M & 100.0\% & 100.0\% & 100.0\% & 100.0\% & 100.0\% & 4.8\% & 3.4\% & 4.8\% \\
Exact daily (true signal) & W & 100.0\% & 100.0\% & 100.0\% & 100.0\% & 100.0\% & 100.0\% & 95.5\% & 100.0\% \\
Exact daily (5\% missing) & W & 100.0\% & 100.0\% & 100.0\% & 100.0\% & 100.0\% & 100.0\% & 94.6\% & 100.0\% \\
\bottomrule\end{tabular}\end{adjustbox}
}
\end{table*}
{}
\FloatBarrier
\begin{table*}[!htb]\centering\setlength{\tabcolsep}{3.5pt}\tabeight
\caption{Descriptive gating ablation from the existing 500-replicate calibration. Both columns report W detection using the same projection and bootstrap samples: Single requires only a positive weekly lower bound; Gated additionally requires the sequential gates. Each entry is the equally weighted mean [minimum, maximum] across all four countries and 2/8 bp noise (eight conditions), with no missing answers. Brackets describe heterogeneity across conditions, not confidence intervals. These eight scenarios display nulls alongside weak, sparse, or complete daily signals; this is neither a size-matched comparison nor a paired significance test.}\label{tab:gating_summary}
\begin{adjustbox}{max width=\linewidth}\begin{tabular}{lrr}
\toprule
Responder & Single W & Gated W \\
\midrule
Constant mean & 2.90\% [2.2\%, 3.4\%] & 0.00\% [0.0\%, 0.0\%] \\
Pure noise & 2.83\% [2.0\%, 3.8\%] & 0.00\% [0.0\%, 0.0\%] \\
ISO-week interpolation & 3.48\% [2.4\%, 4.4\%] & 3.38\% [2.4\%, 4.4\%] \\
Week-mean midpoint interpolation & 1.82\% [0.4\%, 3.6\%] & 1.52\% [0.4\%, 2.6\%] \\
0.5\,ISO + 0.5\,week mean & 3.43\% [2.2\%, 5.0\%] & 3.30\% [2.2\%, 4.0\%] \\
ISO-week/daily mix ($\lambda=0.1$) & 36.75\% [6.0\%, 82.8\%] & 36.50\% [4.0\%, 82.8\%] \\
30\% exact daily; month-end otherwise & 52.30\% [11.2\%, 86.6\%] & 51.48\% [6.6\%, 86.6\%] \\
Exact daily throughout & 95.50\% [64.0\%, 100.0\%] & 95.50\% [64.0\%, 100.0\%] \\
\bottomrule\end{tabular}\end{adjustbox}
\end{table*}
{}
\FloatBarrier
\begin{table*}[ht!]\centering\setlength{\tabcolsep}{3.5pt}\tabeight
\caption{Empirical coverage of nominal 95\% block-bootstrap intervals for known truth ($\beta_{\mathrm{level}} = \beta_{\perp Y} = \beta_{\perp M} = \beta_{\perp W} = 1$) with 2 bp Gaussian errors (500 simulations, 1,000 resamples). Joint is simultaneous coverage across all four parameters.}\label{tab:coverage}
\begin{adjustbox}{max width=\linewidth}\begin{tabular}{lcrrrrr}
\toprule
Country & AR(1) & $\beta_{\mathrm{level}}$ & $\beta_{\perp Y}$ & $\beta_{\perp M}$ & $\beta_{\perp W}$ & Joint \\
\midrule
Japan & 0 & 93.8\% & 93.6\% & 92.8\% & 93.4\% & 78.2\% \\
Japan & 0.8 & 94.2\% & 92.4\% & 92.8\% & 92.4\% & 75.4\% \\
U.S. & 0 & 94.0\% & 93.0\% & 94.6\% & 93.0\% & 79.6\% \\
U.S. & 0.8 & 93.0\% & 94.8\% & 93.2\% & 92.4\% & 76.8\% \\
Germany & 0 & 93.8\% & 92.6\% & 94.4\% & 93.2\% & 77.6\% \\
Germany & 0.8 & 94.0\% & 95.0\% & 93.0\% & 92.8\% & 77.2\% \\
France & 0 & 92.8\% & 92.4\% & 92.8\% & 91.0\% & 76.2\% \\
France & 0.8 & 94.4\% & 94.0\% & 92.4\% & 91.8\% & 75.4\% \\
\bottomrule\end{tabular}\end{adjustbox}
\end{table*}
{}

\FloatBarrier
\subsection{Reconstruction-space stress tests, basis ablation, and warnings}\label{app:critical}
\paragraph{Anchor-only rules outside the reconstruction spaces.}
To probe the boundaries of the block-local reconstruction spaces on the fixed primary blocks, we test six global anchor-only responders whose values, derivatives, and state switches depend exclusively on designated weekly or monthly endpoints: weekly linear, quadratic-in-time, state-dependent, lagged, and shape-preserving cubic interpolation, plus monthly state-dependent interpolation (500 replicates at 2 and 8~bp with one fixed set of bootstrap weights; Table~\ref{tab:critical_nulls}).
Each noisy replicate uses 1,000 bootstrap draws, while noise-free profiles are evaluated deterministically once. Unlike the random-block calibration, these stress checks are conditional on the fixed primary blocks and that set of weights. Table~\ref{tab:rev_anchor} shows the corresponding slope magnitudes.

\paragraph{Weekly-basis ablation.}
The weekly-basis ablation compares nested bases on identical synthetic samples and bootstrap weights (Tables~\ref{tab:rev_ablation} and~\ref{tab:rev_ablation_real}), evaluating component effects from paired differences whose McNemar-type Wald interval excludes zero. Adding the five phase-shifted interpolations to the calendar-week basis with spline lowers false single-tier \textbf{W} rates for phase and fixed-step interpolations in \revPairPhaseN{} of \revPairPhaseTot{} country--noise conditions (by up to \revPairPhaseMax{} percentage points); conversely, adding the calendar-week components and spline to the phase-only basis lowers it for calendar-week rules in \revPairCalN{} of \revPairCalTot{} conditions (by up to \revPairCalMax{} points, while raising it in \revPairCalUp{}). Those phase components also reduce detection of $\lambda = 0.05$ daily mixtures in \revPairPowerN{} of \revPairPowerTot{} conditions by up to \revPairPowerMax{} points.

\paragraph{Simulated controls.}
On known null controls, false non-\textbf{ND} outcomes remain at most \encPostNullMax{} under the full sequential gate when ten simulated post-boundary blocks simply repeat the last pre-boundary observation plus 2~bp noise (the primary warning rule, which evaluates the target tier alone, is calibrated in the next paragraph). Shifting exact daily 2~bp answers by 250 steps produces false \textbf{W} alignment in \encShiftDailyTwoMin{}--\encShiftDailyTwoMax{} of samples.

\paragraph{Post-boundary warning calibration.}
A sensitivity rule augments the primary warning rule by also requiring a positive lower bound for the level slope---that is, both \mbox{$\mathrm{CI}_{2.5}(\beta_{\perp T^*}) > 0$} and \mbox{$\mathrm{CI}_{2.5}(\beta_{\mathrm{level}}) > 0$}---and thus responds to a distinct property of the answers.
Both warning rules are evaluated on the ten post-boundary blocks shared by Opus 4.5 and GPT-5.4-mini without intermediate re-gating; the open-weight 15-block control is not recalibrated. Constant and weekly responders measure null warning rates, whereas daily injections at shares 0, 0.3, and 1 assess sensitivity under aligned or reversed block-level means (500 replicates at 2 and 8~bp; Table~\ref{tab:critical_post}). Under the primary target-only rule, constant responses trigger a warning in \critPostNullMin--\critPostNullMax{} of replicates per test across tiers, countries, and noise levels. The joint distribution of warnings across the 12 detected-cell tests of Table~\ref{tab:controls} (which also depends on the 15 open-weight blocks, tier selection, and cross-cell dependence) remains uncalibrated. Because adding the level-slope condition suppresses warnings for exact within-block daily movements whenever block means are reversed, the absence of warnings under that rule cannot rule out local date alignment.
\begin{table*}[!htbp]\centering\setlength{\tabcolsep}{3.5pt}\tabeight
\caption{Power floors for the three ways of adding daily information (500 synthetic samples per country and noise level). Each floor is the smallest tested share from which the Wilson 95\% lower bound of above-weekly (W) detection is at least 80\% at that share and all larger tested shares. $\lambda$ is the weight of the daily values in a linear mixture with the named interpolation (tested at 0.05, 0.1, 0.2, 0.3, 0.5, 0.75, and 1.0); $p$ is the probability that the answer for a day follows the daily value rather than the month-end interpolation (tested at 0.1, 0.3, and 0.5). `--' indicates that the 80\% criterion was not reached within the tested grid. The final column gives the W detection rate of fully daily answers ($\lambda = 1$).}\label{tab:power_floor_full}
\begin{adjustbox}{max width=\linewidth}\begin{tabular}{llrrrr}
\toprule
Country & Noise & $\lambda$ (ISO-week) & $\lambda$ (month-end) & $p$ (month-end) & Daily ($\lambda=1$) \\
\midrule
Japan & 2 bp & 0.50 & 0.50 & 0.50 & 100.0\% \\
Japan & 8 bp & -- & -- & -- & 64.0\% \\
U.S. & 2 bp & 0.20 & 0.20 & 0.30 & 100.0\% \\
U.S. & 8 bp & 0.50 & 0.50 & -- & 100.0\% \\
Germany & 2 bp & 0.20 & 0.20 & 0.50 & 100.0\% \\
Germany & 8 bp & 0.50 & 0.50 & -- & 100.0\% \\
France & 2 bp & 0.20 & 0.20 & 0.50 & 100.0\% \\
France & 8 bp & 0.50 & 0.50 & -- & 100.0\% \\
\bottomrule\end{tabular}\end{adjustbox}
\end{table*}
{}
\begin{table*}[!htb]\centering\tabseven
\caption{Coarse-responder stress checks on the fixed 60 primary blocks. Each responder uses only weekly or monthly anchors, including state selection and derivatives. Columns show maximum over-classification across countries at 2/8 bp Gaussian noise (500 replicates, 1,000 bootstrap draws); the final column lists deterministic noise-free detections, each evaluated once. These are conditional fixed-design stress checks, not a re-estimation of the original random-block calibration.}\label{tab:critical_nulls}
\begin{adjustbox}{max width=\linewidth}\begin{tabular}{llrrl}
\toprule
Responder & Over-classification & 2 bp max & 8 bp max & 0 bp detection \\
\midrule
Week-end linear & W & 6.6\% & 5.2\% & DE \\
Week-end quadratic time & W & 5.0\% & 4.8\% & none \\
Week-end state switch & W & 4.2\% & 2.8\% & none \\
Week-end, lag 5 obs. & W & 0.0\% & 0.0\% & none \\
Week-end shape-preserving cubic & W & 12.2\% & 3.8\% & DE \\
Month-end state switch & above M & 18.6\% & 5.0\% & JP \\
\bottomrule\end{tabular}\end{adjustbox}
\end{table*}
{}
\FloatBarrier
\begin{table*}[!htb]\centering\tabseven
\caption{Magnitude of the slopes produced by the six anchor-only responders of Section~\ref{sec:critical_stress} (same blocks, noise levels, 500 replicates, and seed). Columns give the range of replicate medians across countries and, after the semicolon, the maximum 97.5th percentile across countries; 0 bp is a single deterministic value per country. The last column is the maximum 97.5th percentile over U.S.\ conditions. These values describe only the six responders tested and do not replace the decision threshold.}\label{tab:rev_anchor}
\byvenue{%
\begin{adjustbox}{max width=\linewidth}\begin{tabular}{llllll}
\toprule
Responder & Slope & 0 bp & 2 bp & 8 bp & U.S.\ max \\
\midrule
Week-end linear & $\beta_{\perp W}$ & $-$0.01 to 0.02 & $-$0.02 to 0.02; 0.18 & 0.00 to 0.01; 0.85 & 0.22 \\
Week-end quadratic time & $\beta_{\perp W}$ & $-$0.01 to 0.02 & 0.00 to 0.02; 0.22 & $-$0.02 to 0.02; 0.78 & 0.25 \\
Week-end state switch & $\beta_{\perp W}$ & $-$0.03 to 0.04 & $-$0.03 to 0.04; 0.26 & $-$0.03 to 0.04; 0.86 & 0.26 \\
Week-end, lag 5 obs. & $\beta_{\perp W}$ & $-$0.02 to 0.01 & $-$0.02 to 0.01; 0.20 & $-$0.04 to 0.00; 0.88 & 0.26 \\
Week-end shape-preserving cubic & $\beta_{\perp W}$ & $-$0.02 to 0.03 & $-$0.02 to 0.03; 0.20 & 0.00 to 0.03; 0.76 & 0.24 \\
Month-end state switch & $\beta_{\perp M}$ & $-$0.08 to 0.09 & $-$0.08 to 0.09; 0.17 & $-$0.08 to 0.09; 0.45 & 0.12 \\
Month-end state switch & $\beta_{\perp W}$ & $-$0.01 to 0.05 & $-$0.01 to 0.05; 0.21 & $-$0.01 to 0.06; 0.85 & 0.29 \\
\bottomrule\end{tabular}\end{adjustbox}
}{%
\begin{adjustbox}{max width=\linewidth}\begin{tabular}{llll}
\toprule
Responder & Slope & 0 bp & 2 bp \\
\midrule
Week-end linear & $\beta_{\perp W}$ & $-$0.01 to 0.02 & $-$0.02 to 0.02; 0.18 \\
Week-end quadratic time & $\beta_{\perp W}$ & $-$0.01 to 0.02 & 0.00 to 0.02; 0.22 \\
Week-end state switch & $\beta_{\perp W}$ & $-$0.03 to 0.04 & $-$0.03 to 0.04; 0.26 \\
Week-end, lag 5 obs. & $\beta_{\perp W}$ & $-$0.02 to 0.01 & $-$0.02 to 0.01; 0.20 \\
Week-end shape-preserving cubic & $\beta_{\perp W}$ & $-$0.02 to 0.03 & $-$0.02 to 0.03; 0.20 \\
Month-end state switch & $\beta_{\perp M}$ & $-$0.08 to 0.09 & $-$0.08 to 0.09; 0.17 \\
Month-end state switch & $\beta_{\perp W}$ & $-$0.01 to 0.05 & $-$0.01 to 0.05; 0.21 \\
\bottomrule\addlinespace[8pt]\toprule
Responder & Slope & 8 bp & U.S.\ max \\
\midrule
Week-end linear & $\beta_{\perp W}$ & 0.00 to 0.01; 0.85 & 0.22 \\
Week-end quadratic time & $\beta_{\perp W}$ & $-$0.02 to 0.02; 0.78 & 0.25 \\
Week-end state switch & $\beta_{\perp W}$ & $-$0.03 to 0.04; 0.86 & 0.26 \\
Week-end, lag 5 obs. & $\beta_{\perp W}$ & $-$0.04 to 0.00; 0.88 & 0.26 \\
Week-end shape-preserving cubic & $\beta_{\perp W}$ & 0.00 to 0.03; 0.76 & 0.24 \\
Month-end state switch & $\beta_{\perp M}$ & $-$0.08 to 0.09; 0.45 & 0.12 \\
Month-end state switch & $\beta_{\perp W}$ & $-$0.01 to 0.06; 0.85 & 0.29 \\
\bottomrule\end{tabular}\end{adjustbox}
}
\end{table*}
{}
\begin{table*}[!htb]\centering\tabseven
\caption{Weekly-basis ablation on the calibration samples (identical synthetic samples and bootstrap weights for every basis; the full basis reproduces the saved calibration exactly). Entries are the range over four countries $\times$ $\{2, 8\}$ bp of the single-tier rate $\mathrm{CI}_{2.5}(\beta_{\perp W}) > 0$ (\%, 500 samples each). $\mathcal{V}^{\mathrm{cal}}_W$ adds the held week mean, held week close and ISO-week interpolation to $\mathcal{V}_M$; $\mathcal{V}^{\mathrm{cal+spl}}_W$ adds the week-end spline; $\mathcal{V}^{\mathrm{phase}}_W$ adds only the five phase-shifted interpolations; $\mathcal{V}_W$ is the full basis. Selected scenarios; all 43 scenarios and paired McNemar-form differences are in the code repository.}\label{tab:rev_ablation}
\byvenue{%
\begin{adjustbox}{max width=\linewidth}\begin{tabular}{llrrrr}
\toprule
Synthetic response & Role & $\mathcal{V}^{\mathrm{cal}}_W$ & $\mathcal{V}^{\mathrm{cal+spl}}_W$ & $\mathcal{V}^{\mathrm{phase}}_W$ & $\mathcal{V}_W$ \\
\midrule
Phase-0 interpolation & null & 6.6--77.6 & 4.0--70.6 & 1.6--3.2 & 2.4--5.0 \\
Phase-2 interpolation & null & 6.6--91.8 & 5.8--78.8 & 2.6--4.6 & 1.8--5.2 \\
Week-mean midpoint interpolation & null & 5.4--87.4 & 4.4--70.6 & 0.2--2.2 & 0.4--3.6 \\
Every-7 interpolation & null & 3.2--52.8 & 4.0--40.0 & 0.8--4.2 & 1.8--4.2 \\
Phase 0+2 combination & null & 6.2--94.0 & 5.0--82.2 & 2.2--4.8 & 2.2--4.6 \\
ISO-week interpolation & null & 2.6--5.2 & 3.0--5.0 & 4.4--16.2 & 2.4--4.4 \\
Held week close & null & 2.0--5.0 & 2.2--5.4 & 4.0--23.6 & 2.6--4.0 \\
Held week mean & null & 1.8--3.8 & 1.4--4.6 & 1.4--11.0 & 2.0--3.6 \\
ISO-week, AR(1) noise & null & 2.4--4.4 & 2.2--4.8 & 2.4--27.4 & 1.4--4.2 \\
ISO-week + week mean & null & 2.0--5.6 & 1.6--4.8 & 2.8--16.8 & 2.2--5.0 \\
Constant & null & 2.8--4.0 & 2.2--3.8 & 2.6--4.4 & 2.2--3.4 \\
Month-end interpolation & null & 2.0--4.4 & 2.2--4.0 & 2.4--3.6 & 2.4--4.4 \\
Mixture, ISO-week, $\lambda = 0.05$ & alternative & 4.4--62.8 & 5.0--55.2 & 4.2--75.8 & 3.2--30.4 \\
Mixture, month-end, $\lambda = 0.05$ & alternative & 5.4--70.2 & 5.0--67.6 & 4.2--54.4 & 3.2--29.8 \\
Mixture, ISO-week, $\lambda = 0.2$ & alternative & 12.0--100.0 & 10.6--100.0 & 10.4--100.0 & 7.2--100.0 \\
10\% exact days & alternative & 8.4--62.0 & 7.0--58.0 & 6.8--50.0 & 4.4--31.8 \\
Exact daily & alternative & 97.0--100.0 & 96.2--100.0 & 87.2--100.0 & 64.0--100.0 \\
\bottomrule\end{tabular}\end{adjustbox}
}{%
\setlength{\tabcolsep}{4pt}%
\begin{adjustbox}{max width=\linewidth}\begin{tabular}{llrrrr}
\toprule
Synthetic response & Role & $\mathcal{V}^{\mathrm{cal}}_W$ & $\mathcal{V}^{\mathrm{cal+spl}}_W$ & $\mathcal{V}^{\mathrm{phase}}_W$ & $\mathcal{V}_W$ \\
\midrule
Phase-0 interpolation & null & 6.6--77.6 & 4.0--70.6 & 1.6--3.2 & 2.4--5.0 \\
Phase-2 interpolation & null & 6.6--91.8 & 5.8--78.8 & 2.6--4.6 & 1.8--5.2 \\
Week-mean midpoint interpolation & null & 5.4--87.4 & 4.4--70.6 & 0.2--2.2 & 0.4--3.6 \\
Every-7 interpolation & null & 3.2--52.8 & 4.0--40.0 & 0.8--4.2 & 1.8--4.2 \\
Phase 0+2 combination & null & 6.2--94.0 & 5.0--82.2 & 2.2--4.8 & 2.2--4.6 \\
ISO-week interpolation & null & 2.6--5.2 & 3.0--5.0 & 4.4--16.2 & 2.4--4.4 \\
Held week close & null & 2.0--5.0 & 2.2--5.4 & 4.0--23.6 & 2.6--4.0 \\
Held week mean & null & 1.8--3.8 & 1.4--4.6 & 1.4--11.0 & 2.0--3.6 \\
ISO-week, AR(1) noise & null & 2.4--4.4 & 2.2--4.8 & 2.4--27.4 & 1.4--4.2 \\
ISO-week + week mean & null & 2.0--5.6 & 1.6--4.8 & 2.8--16.8 & 2.2--5.0 \\
Constant & null & 2.8--4.0 & 2.2--3.8 & 2.6--4.4 & 2.2--3.4 \\
Month-end interpolation & null & 2.0--4.4 & 2.2--4.0 & 2.4--3.6 & 2.4--4.4 \\
Mixture, ISO-week, $\lambda = 0.05$ & alternative & 4.4--62.8 & 5.0--55.2 & 4.2--75.8 & 3.2--30.4 \\
Mixture, month-end, $\lambda = 0.05$ & alternative & 5.4--70.2 & 5.0--67.6 & 4.2--54.4 & 3.2--29.8 \\
Mixture, ISO-week, $\lambda = 0.2$ & alternative & 12.0--100.0 & 10.6--100.0 & 10.4--100.0 & 7.2--100.0 \\
10\% exact days & alternative & 8.4--62.0 & 7.0--58.0 & 6.8--50.0 & 4.4--31.8 \\
Exact daily & alternative & 97.0--100.0 & 96.2--100.0 & 87.2--100.0 & 64.0--100.0 \\
\bottomrule\end{tabular}\end{adjustbox}
}
\end{table*}
{}
\FloatBarrier
\begin{table*}[!htb]\centering\tabseven
\caption{Target-W warning rates on the same ten closed-model post-boundary blocks (500 replicates, percentages). The primary target-only rule and the level-and-target sensitivity rule are evaluated directly; across the Y, M, and W tiers, the target-only rule warns for constant responses in 3.2\%--7.2\% of replicates per test. Full lambda grids, all tiers, and Wilson intervals are in the code repository. Inverted levels retain exact within-block daily movements while reversing block-level means.}\label{tab:critical_post}
\begin{adjustbox}{max width=\linewidth}\begin{tabular}{llrrr}
\toprule
Country & Responder & Noise bp & Target only & Level + target \\
\midrule
JP & Constant & 2 & 5.0 & 0.6 \\
JP & Constant & 8 & 5.4 & 0.2 \\
JP & Week-end interpolation & 2 & 4.8 & 4.8 \\
JP & Week-end interpolation & 8 & 5.2 & 5.2 \\
JP & Daily, aligned levels & 2 & 100.0 & 100.0 \\
JP & Daily, aligned levels & 8 & 53.0 & 53.0 \\
JP & Daily, inverted levels & 2 & 100.0 & 0.0 \\
JP & Daily, inverted levels & 8 & 49.4 & 0.0 \\
US & Constant & 2 & 7.2 & 0.8 \\
US & Constant & 8 & 5.4 & 0.2 \\
US & Week-end interpolation & 2 & 3.8 & 3.8 \\
US & Week-end interpolation & 8 & 5.0 & 5.0 \\
US & Daily, aligned levels & 2 & 100.0 & 100.0 \\
US & Daily, aligned levels & 8 & 64.8 & 64.8 \\
US & Daily, inverted levels & 2 & 100.0 & 0.0 \\
US & Daily, inverted levels & 8 & 64.0 & 0.0 \\
DE & Constant & 2 & 4.6 & 0.0 \\
DE & Constant & 8 & 6.4 & 0.6 \\
DE & Week-end interpolation & 2 & 9.8 & 9.8 \\
DE & Week-end interpolation & 8 & 4.8 & 4.8 \\
DE & Daily, aligned levels & 2 & 100.0 & 100.0 \\
DE & Daily, aligned levels & 8 & 55.2 & 55.2 \\
DE & Daily, inverted levels & 2 & 100.0 & 0.0 \\
DE & Daily, inverted levels & 8 & 57.0 & 0.0 \\
FR & Constant & 2 & 4.4 & 0.0 \\
FR & Constant & 8 & 4.6 & 0.0 \\
FR & Week-end interpolation & 2 & 5.2 & 5.2 \\
FR & Week-end interpolation & 8 & 7.2 & 7.2 \\
FR & Daily, aligned levels & 2 & 100.0 & 100.0 \\
FR & Daily, aligned levels & 8 & 66.6 & 66.6 \\
FR & Daily, inverted levels & 2 & 100.0 & 0.0 \\
FR & Daily, inverted levels & 8 & 66.0 & 0.0 \\
\bottomrule\end{tabular}\end{adjustbox}
\end{table*}
{}

\FloatBarrier
\subsection{Comparison at matched false-detection rates}\label{app:matched}
We compare the diagnostics at false-detection thresholds calibrated on an enumerated null set. Each diagnostic is summarized by a single statistic for above-weekly detection. For the single-tier slope $\beta_{\perp W}$ of RCRT, the residual correlations, the \textsc{hp} slope, and the \textsc{dc} correlation defined above, the statistic is the 2.5th bootstrap percentile. The high-pass variance ratio (answers over reference) and the mean absolute error, which enters with its sign reversed, are point values. The calibration sample comprises nine coarse rules (the in-family rules) applied to the full reference series before sampling blocks (ISO-week, five phase, month-end, and year-trend interpolations, plus the month mean). We apply the calibrated thresholds to a separate evaluation sample that adds five outside-family rules (held week and month closes, held week mean, and week-end and month-end splines) as well as responders with daily information (Tables~\ref{tab:matched_fwl} and~\ref{tab:matched_fwl_power}). The same thresholds are applied to a third sample covering the week-mean midpoint, every-7-observation, and two convex-combination rules examined above. Each threshold equals the largest 95th percentile across the enumerated nulls in the calibration sample. On the separate evaluation sample, the false-detection rate for the high-pass variance ratio reaches \mfVRNull{} even for the in-family rules.

Table~\ref{tab:cal_compare} shows four of these diagnostics; Tables~\ref{tab:matched_fwl} and~\ref{tab:matched_fwl_power} give all eight with the condition of each maximum and the paired differences in detection. The separate residual correlations of Table~\ref{tab:cal_compare} are \textsc{res-all}. Among the further coarse rules, \textsc{res-all} reaches \mfResAllExtra{} on the week-mean midpoint interpolation and on both equal-weight averages, and the high-pass slope reaches \mfHPExtra{} on the average of the ISO-week interpolation and the held week mean; among the outside-family rules, it reaches \mfHPOut{} on held week means.
\begin{table*}[!htbp]\centering\tabseven
\caption{Diagnostics at thresholds calibrated on the in-family nulls (above weekly). Each threshold is the largest 95th percentile of the score over nine in-family coarse responders, four countries, and 2/8 bp noise in a calibration sample (1,000 samples); the last row is the unadjusted primary sequential rule, given for reference. The remaining columns use a separate evaluation sample (1,000 samples): the largest in-family rate, the largest rate over five outside-family constructions (40 conditions) with its condition and the reading fixed before the computation (Wilson interval above 10\% in some condition, containing 10\%, or neither), the same for four further coarse rules (week-mean midpoint, every-7 interpolations, and two convex combinations of weekly yardsticks; 32 conditions in a third sample of 1,000), and the detection range across countries for ISO-week mixtures with $\lambda = 0.3$. Conditions are given as country, rule, and noise (bp); the rules are held week close and mean, week-end spline, held month close, month-end spline, week-mean midpoint, every-7 interpolation, and the ISO-week plus held-week-mean and phase-0 plus phase-2 combinations. High-pass: deviation from a centered five-observation moving average. The thresholds guarantee no error rate, in the evaluation sample or elsewhere, and the table is presented for comparison rather than ranking.}\label{tab:matched_fwl}
\byvenue{%
\begin{tabular*}{\linewidth}{@{\extracolsep{\fill}}lllll}
\toprule
Diagnostic & Threshold & In-family max & Outside-family max & Reading \\
\midrule
RCRT slope $\beta_{\perp W}$ & $-$0.002 & 5.4\% & 4.8\% (US, wk close, 2) & controlled \\
\hsc{res} & 0.349 & 4.5\% & 0.0\% (JP, wk close, 2) & controlled \\
\hsc{res-all} & 0.011 & 5.0\% & 2.1\% (FR, wk spline, 2) & controlled \\
\hsc{rw} & 0.988 & 5.8\% & 11.2\% (DE, wk mean, 2) & contains 10\% \\
High-pass slope & 0.125 & 4.8\% & 10.6\% (DE, wk mean, 2) & contains 10\% \\
Daily-change correlation & 0.314 & 4.8\% & 0.5\% (US, wk spline, 2) & controlled \\
High-pass variance ratio & 58.279 & 7.0\% & 7.2\% (JP, wk close, 8) & controlled \\
Mean absolute error & $-$0.018 & 5.3\% & 14.0\% (JP, wk mean, 2) & above 10\% \\
RCRT label rule (W) & -- & 5.3\% & 4.6\% (US, wk close, 2) & controlled \\
\bottomrule\end{tabular*}
\par\medskip
\begin{tabular*}{\linewidth}{@{\extracolsep{\fill}}lllll}
\toprule
Diagnostic & Further coarse max & Reading & $\lambda = 0.3$, 2 bp & $\lambda = 0.3$, 8 bp \\
\midrule
RCRT slope $\beta_{\perp W}$ & 4.5\% (US, every-7, 2) & controlled & 75--100\% & 13--61\% \\
\hsc{res} & 73.5\% (US, phase 0+2, 2) & above 10\% & 0--100\% & 0\% \\
\hsc{res-all} & 100.0\% (US, midpoint, 2) & above 10\% & 100\% & 25--100\% \\
\hsc{rw} & 54.4\% (US, ISO+mean, 2) & above 10\% & 0--98\% & 0\% \\
High-pass slope & 10.9\% (US, ISO+mean, 2) & contains 10\% & 98--100\% & 20--95\% \\
Daily-change correlation & 2.0\% (US, ISO+mean, 2) & controlled & 0--100\% & 0\% \\
High-pass variance ratio & 5.1\% (JP, midpoint, 8) & controlled & 0\% & 0--6\% \\
Mean absolute error & 43.4\% (JP, ISO+mean, 2) & above 10\% & 0--92\% & 0\% \\
RCRT label rule (W) & 4.0\% (US, every-7, 2) & controlled & 75--100\% & 11--61\% \\
\bottomrule\end{tabular*}
}{%
\setlength{\tabcolsep}{2.5pt}%
\begin{tabular*}{\linewidth}{@{\extracolsep{\fill}}lllll}
\toprule
Diagnostic & Threshold & In-family max & Outside-family max & Reading \\
\midrule
RCRT slope $\beta_{\perp W}$ & $-$0.002 & 5.4\% & 4.8\% (US, wk close, 2) & controlled \\
\hsc{res} & 0.349 & 4.5\% & 0.0\% (JP, wk close, 2) & controlled \\
\hsc{res-all} & 0.011 & 5.0\% & 2.1\% (FR, wk spline, 2) & controlled \\
\hsc{rw} & 0.988 & 5.8\% & 11.2\% (DE, wk mean, 2) & contains 10\% \\
High-pass slope & 0.125 & 4.8\% & 10.6\% (DE, wk mean, 2) & contains 10\% \\
Daily-change correlation & 0.314 & 4.8\% & 0.5\% (US, wk spline, 2) & controlled \\
High-pass variance ratio & 58.279 & 7.0\% & 7.2\% (JP, wk close, 8) & controlled \\
Mean absolute error & $-$0.018 & 5.3\% & 14.0\% (JP, wk mean, 2) & above 10\% \\
RCRT label rule (W) & -- & 5.3\% & 4.6\% (US, wk close, 2) & controlled \\
\bottomrule\end{tabular*}
\par\medskip
\begin{tabular*}{\linewidth}{@{\extracolsep{\fill}}lllll}
\toprule
Diagnostic & Further coarse max & Reading & $\lambda = 0.3$, 2 bp & $\lambda = 0.3$, 8 bp \\
\midrule
RCRT slope $\beta_{\perp W}$ & 4.5\% (US, every-7, 2) & controlled & 75--100\% & 13--61\% \\
\hsc{res} & 73.5\% (US, phase 0+2, 2) & above 10\% & 0--100\% & 0\% \\
\hsc{res-all} & 100.0\% (US, midpoint, 2) & above 10\% & 100\% & 25--100\% \\
\hsc{rw} & 54.4\% (US, ISO+mean, 2) & above 10\% & 0--98\% & 0\% \\
High-pass slope & 10.9\% (US, ISO+mean, 2) & contains 10\% & 98--100\% & 20--95\% \\
Daily-change correlation & 2.0\% (US, ISO+mean, 2) & controlled & 0--100\% & 0\% \\
High-pass variance ratio & 5.1\% (JP, midpoint, 8) & controlled & 0\% & 0--6\% \\
Mean absolute error & 43.4\% (JP, ISO+mean, 2) & above 10\% & 0--92\% & 0\% \\
RCRT label rule (W) & 4.0\% (US, every-7, 2) & controlled & 75--100\% & 11--61\% \\
\bottomrule\end{tabular*}
}
\end{table*}
\begin{widefloat}\centering\tabseven
\caption{Detection (\%, above weekly) of ISO-week mixtures with $\lambda = 0.3$ at the matched thresholds of Table~\ref{tab:matched_fwl}, by country and noise, and paired differences of detection with the RCRT slope on the same samples (percentage points, RCRT minus the other diagnostic, with a McNemar-type Wald 95\% interval).}\label{tab:matched_fwl_power}
\begin{tabular*}{\linewidth}{@{\extracolsep{\fill}}lllll}
\toprule
Diagnostic & Japan, 2 bp & Japan, 8 bp & U.S., 2 bp & U.S., 8 bp \\
\midrule
RCRT slope (rate) & 75 & 13 & 100 & 61 \\
\hsc{res} (rate) & 0 & 0 & 100 & 0 \\
\hsc{res-all} (rate) & 100 & 25 & 100 & 100 \\
\hsc{rw} (rate) & 0 & 0 & 98 & 0 \\
High-pass slope (rate) & 98 & 20 & 100 & 95 \\
Daily-change correlation (rate) & 0 & 0 & 100 & 0 \\
High-pass variance ratio (rate) & 0 & 6 & 0 & 0 \\
Mean absolute error (rate) & 92 & 0 & 0 & 0 \\
RCRT $-$ \hsc{res} & +75 [+73, +78] & +13 [+11, +15] & 0 [0, 0] & +61 [+58, +64] \\
RCRT $-$ \hsc{res-all} & $-$25 [$-$27, $-$22] & $-$12 [$-$15, $-$9] & 0 [0, 0] & $-$39 [$-$42, $-$36] \\
RCRT $-$ \hsc{rw} & +75 [+73, +78] & +13 [+11, +15] & +2 [+1, +3] & +61 [+58, +64] \\
RCRT $-$ High-pass slope & $-$22 [$-$25, $-$20] & $-$8 [$-$10, $-$5] & 0 [0, 0] & $-$34 [$-$38, $-$31] \\
RCRT $-$ Daily-change correlation & +75 [+73, +78] & +13 [+11, +15] & 0 [0, 0] & +61 [+58, +64] \\
RCRT $-$ High-pass variance ratio & +75 [+73, +78] & +6 [+4, +9] & +100 [+100, +100] & +61 [+58, +64] \\
RCRT $-$ Mean absolute error & $-$17 [$-$20, $-$14] & +13 [+11, +15] & +100 [+100, +100] & +61 [+58, +64] \\
\bottomrule\end{tabular*}
\par\medskip
\begin{tabular*}{\linewidth}{@{\extracolsep{\fill}}lllll}
\toprule
Diagnostic & Germany, 2 bp & Germany, 8 bp & France, 2 bp & France, 8 bp \\
\midrule
RCRT slope (rate) & 100 & 49 & 100 & 56 \\
\hsc{res} (rate) & 100 & 0 & 100 & 0 \\
\hsc{res-all} (rate) & 100 & 99 & 100 & 100 \\
\hsc{rw} (rate) & 95 & 0 & 95 & 0 \\
High-pass slope (rate) & 100 & 85 & 100 & 87 \\
Daily-change correlation (rate) & 100 & 0 & 100 & 0 \\
High-pass variance ratio (rate) & 0 & 0 & 0 & 0 \\
Mean absolute error (rate) & 0 & 0 & 0 & 0 \\
RCRT $-$ \hsc{res} & 0 [0, 0] & +49 [+46, +52] & 0 [0, 0] & +56 [+52, +59] \\
RCRT $-$ \hsc{res-all} & 0 [0, 0] & $-$50 [$-$53, $-$47] & 0 [0, 0] & $-$44 [$-$47, $-$41] \\
RCRT $-$ \hsc{rw} & +5 [+4, +6] & +49 [+46, +52] & +5 [+4, +6] & +56 [+52, +59] \\
RCRT $-$ High-pass slope & 0 [0, 0] & $-$36 [$-$40, $-$33] & 0 [0, 0] & $-$32 [$-$35, $-$28] \\
RCRT $-$ Daily-change correlation & 0 [0, 0] & +49 [+46, +52] & 0 [0, 0] & +56 [+52, +59] \\
RCRT $-$ High-pass variance ratio & +100 [+100, +100] & +49 [+46, +52] & +100 [+100, +100] & +56 [+52, +59] \\
RCRT $-$ Mean absolute error & +100 [+100, +100] & +49 [+46, +52] & +100 [+100, +100] & +56 [+52, +59] \\
\bottomrule\end{tabular*}
\end{widefloat}
{}

\FloatBarrier
\section{Results: controls, contrasts, and inference}\label{app:coefficients}
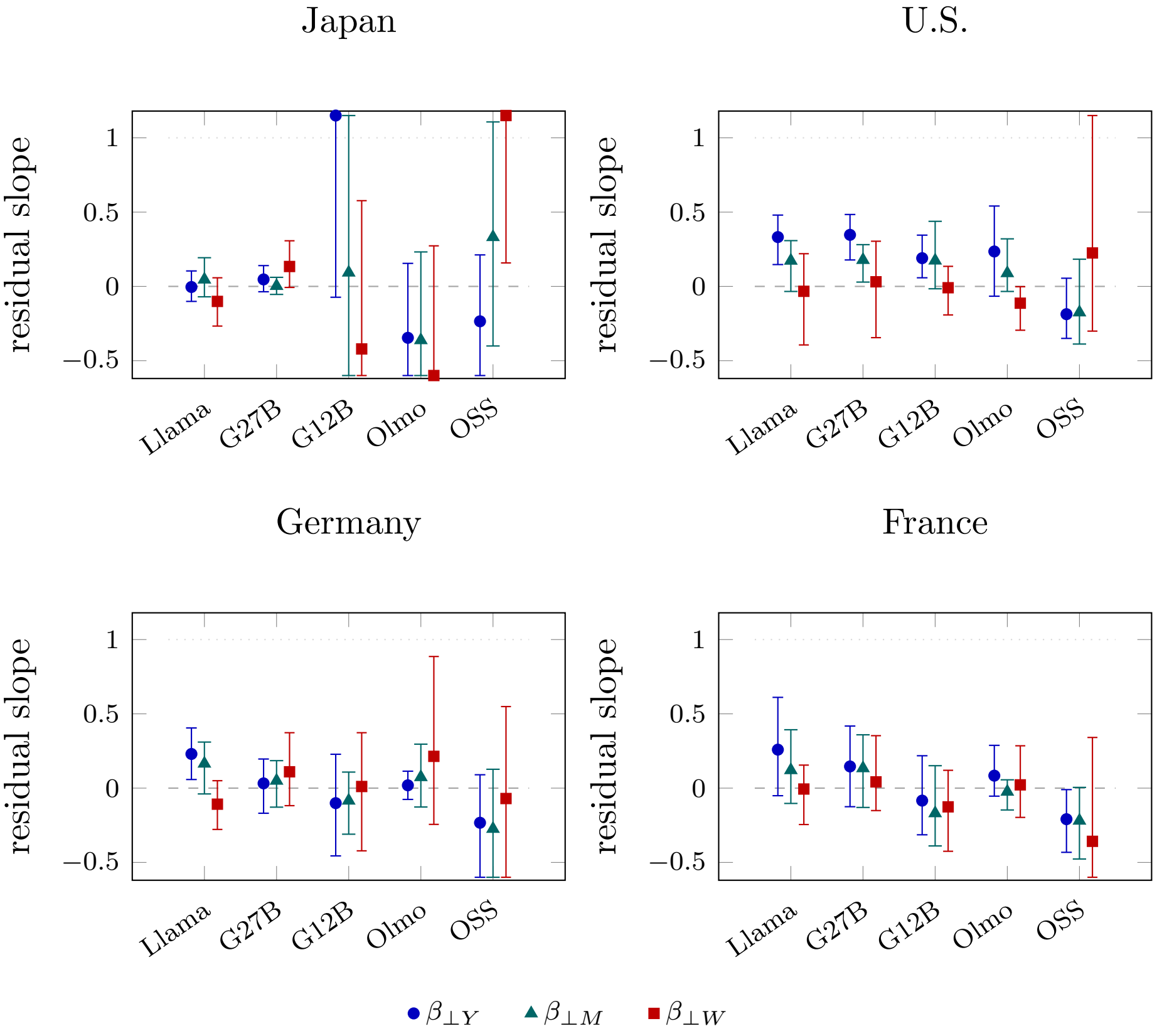
\begin{figure*}[!htb]\centering\begin{tikzpicture}\begin{axis}[width=.47\textwidth,height=4.4cm,title style={yshift=12pt,text height=1.6ex,text depth=.4ex},title={Japan},xtick={1,2,3,4,5},xticklabels={Llama,G27B,G12B,Olmo,OSS},x tick label style={rotate=35,anchor=north east,font=\tabeight},ylabel={residual slope},ymin=-0.62,ymax=1.18,ytick={-0.5,0,0.5,1.0},tick label style={font=\tabeight},legend to name=open-profiles-legend,legend columns=3,legend style={font=\tabeight,draw=none,/tikz/every even column/.append style={column sep=1em}}]
\addplot[black!35,dashed,domain=0.5:5.5,forget plot] {0};
\addplot[black!15,dotted,domain=0.5:5.5,forget plot] {1};
\addplot[blue!75!black,only marks,mark=*,mark size=1.6pt,error bars/.cd,y dir=both,y explicit] coordinates {(0.82,-0.004) += (0,0.108) -= (0,0.097) (1.82,0.047) += (0,0.093) -= (0,0.083) (2.82,1.150) += (0,0.000) -= (0,1.223) (3.82,-0.346) += (0,0.501) -= (0,0.254) (4.82,-0.235) += (0,0.447) -= (0,0.365)};\addlegendentry{$\beta_{\perp Y}$}
\addplot[teal!80!black,only marks,mark=triangle*,mark size=2.0pt,error bars/.cd,y dir=both,y explicit] coordinates {(1.00,0.046) += (0,0.147) -= (0,0.116) (2.00,0.003) += (0,0.058) -= (0,0.057) (3.00,0.093) += (0,1.057) -= (0,0.693) (4.00,-0.362) += (0,0.594) -= (0,0.238) (5.00,0.332) += (0,0.775) -= (0,0.733)};\addlegendentry{$\beta_{\perp M}$}
\addplot[red!75!black,only marks,mark=square*,mark size=1.5pt,error bars/.cd,y dir=both,y explicit] coordinates {(1.18,-0.101) += (0,0.159) -= (0,0.166) (2.18,0.134) += (0,0.173) -= (0,0.141) (3.18,-0.421) += (0,0.998) -= (0,0.179) (4.18,-0.600) += (0,0.873) -= (0,0.000) (5.18,1.150) += (0,0.000) -= (0,0.992)};\addlegendentry{$\beta_{\perp W}$}\end{axis}\end{tikzpicture}
\begin{tikzpicture}\begin{axis}[width=.47\textwidth,height=4.4cm,title style={yshift=12pt,text height=1.6ex,text depth=.4ex},title={U.S.},xtick={1,2,3,4,5},xticklabels={Llama,G27B,G12B,Olmo,OSS},x tick label style={rotate=35,anchor=north east,font=\tabeight},ylabel={residual slope},ymin=-0.62,ymax=1.18,ytick={-0.5,0,0.5,1.0},tick label style={font=\tabeight},legend to name=open-profiles-legend-1,legend columns=3,legend style={font=\tabeight,draw=none,/tikz/every even column/.append style={column sep=1em}}]
\addplot[black!35,dashed,domain=0.5:5.5,forget plot] {0};
\addplot[black!15,dotted,domain=0.5:5.5,forget plot] {1};
\addplot[blue!75!black,only marks,mark=*,mark size=1.6pt,error bars/.cd,y dir=both,y explicit] coordinates {(0.82,0.332) += (0,0.148) -= (0,0.185) (1.82,0.347) += (0,0.137) -= (0,0.169) (2.82,0.190) += (0,0.155) -= (0,0.132) (3.82,0.235) += (0,0.306) -= (0,0.301) (4.82,-0.187) += (0,0.242) -= (0,0.163)};\addlegendentry{$\beta_{\perp Y}$}
\addplot[teal!80!black,only marks,mark=triangle*,mark size=2.0pt,error bars/.cd,y dir=both,y explicit] coordinates {(1.00,0.173) += (0,0.135) -= (0,0.207) (2.00,0.178) += (0,0.103) -= (0,0.149) (3.00,0.174) += (0,0.264) -= (0,0.190) (4.00,0.089) += (0,0.231) -= (0,0.123) (5.00,-0.175) += (0,0.358) -= (0,0.213)};\addlegendentry{$\beta_{\perp M}$}
\addplot[red!75!black,only marks,mark=square*,mark size=1.5pt,error bars/.cd,y dir=both,y explicit] coordinates {(1.18,-0.033) += (0,0.253) -= (0,0.361) (2.18,0.031) += (0,0.273) -= (0,0.376) (3.18,-0.009) += (0,0.144) -= (0,0.183) (4.18,-0.113) += (0,0.111) -= (0,0.182) (5.18,0.225) += (0,0.925) -= (0,0.526)};\addlegendentry{$\beta_{\perp W}$}\end{axis}\end{tikzpicture}
\par\medskip
\begin{tikzpicture}\begin{axis}[width=.47\textwidth,height=4.4cm,title style={yshift=12pt,text height=1.6ex,text depth=.4ex},title={Germany},xtick={1,2,3,4,5},xticklabels={Llama,G27B,G12B,Olmo,OSS},x tick label style={rotate=35,anchor=north east,font=\tabeight},ylabel={residual slope},ymin=-0.62,ymax=1.18,ytick={-0.5,0,0.5,1.0},tick label style={font=\tabeight},legend to name=open-profiles-legend-2,legend columns=3,legend style={font=\tabeight,draw=none,/tikz/every even column/.append style={column sep=1em}}]
\addplot[black!35,dashed,domain=0.5:5.5,forget plot] {0};
\addplot[black!15,dotted,domain=0.5:5.5,forget plot] {1};
\addplot[blue!75!black,only marks,mark=*,mark size=1.6pt,error bars/.cd,y dir=both,y explicit] coordinates {(0.82,0.230) += (0,0.175) -= (0,0.172) (1.82,0.032) += (0,0.164) -= (0,0.201) (2.82,-0.101) += (0,0.329) -= (0,0.355) (3.82,0.019) += (0,0.095) -= (0,0.095) (4.82,-0.233) += (0,0.323) -= (0,0.367)};\addlegendentry{$\beta_{\perp Y}$}
\addplot[teal!80!black,only marks,mark=triangle*,mark size=2.0pt,error bars/.cd,y dir=both,y explicit] coordinates {(1.00,0.165) += (0,0.145) -= (0,0.204) (2.00,0.050) += (0,0.135) -= (0,0.178) (3.00,-0.084) += (0,0.192) -= (0,0.226) (4.00,0.074) += (0,0.222) -= (0,0.201) (5.00,-0.274) += (0,0.401) -= (0,0.326)};\addlegendentry{$\beta_{\perp M}$}
\addplot[red!75!black,only marks,mark=square*,mark size=1.5pt,error bars/.cd,y dir=both,y explicit] coordinates {(1.18,-0.108) += (0,0.158) -= (0,0.170) (2.18,0.110) += (0,0.263) -= (0,0.228) (3.18,0.011) += (0,0.362) -= (0,0.433) (4.18,0.214) += (0,0.672) -= (0,0.458) (5.18,-0.070) += (0,0.619) -= (0,0.530)};\addlegendentry{$\beta_{\perp W}$}\end{axis}\end{tikzpicture}
\begin{tikzpicture}\begin{axis}[width=.47\textwidth,height=4.4cm,title style={yshift=12pt,text height=1.6ex,text depth=.4ex},title={France},xtick={1,2,3,4,5},xticklabels={Llama,G27B,G12B,Olmo,OSS},x tick label style={rotate=35,anchor=north east,font=\tabeight},ylabel={residual slope},ymin=-0.62,ymax=1.18,ytick={-0.5,0,0.5,1.0},tick label style={font=\tabeight},legend to name=open-profiles-legend-3,legend columns=3,legend style={font=\tabeight,draw=none,/tikz/every even column/.append style={column sep=1em}}]
\addplot[black!35,dashed,domain=0.5:5.5,forget plot] {0};
\addplot[black!15,dotted,domain=0.5:5.5,forget plot] {1};
\addplot[blue!75!black,only marks,mark=*,mark size=1.6pt,error bars/.cd,y dir=both,y explicit] coordinates {(0.82,0.259) += (0,0.352) -= (0,0.310) (1.82,0.146) += (0,0.272) -= (0,0.271) (2.82,-0.084) += (0,0.302) -= (0,0.230) (3.82,0.084) += (0,0.204) -= (0,0.138) (4.82,-0.209) += (0,0.199) -= (0,0.223)};\addlegendentry{$\beta_{\perp Y}$}
\addplot[teal!80!black,only marks,mark=triangle*,mark size=2.0pt,error bars/.cd,y dir=both,y explicit] coordinates {(1.00,0.121) += (0,0.272) -= (0,0.224) (2.00,0.134) += (0,0.225) -= (0,0.264) (3.00,-0.169) += (0,0.320) -= (0,0.220) (4.00,-0.024) += (0,0.080) -= (0,0.123) (5.00,-0.219) += (0,0.224) -= (0,0.258)};\addlegendentry{$\beta_{\perp M}$}
\addplot[red!75!black,only marks,mark=square*,mark size=1.5pt,error bars/.cd,y dir=both,y explicit] coordinates {(1.18,-0.006) += (0,0.161) -= (0,0.239) (2.18,0.042) += (0,0.311) -= (0,0.193) (3.18,-0.126) += (0,0.246) -= (0,0.299) (4.18,0.022) += (0,0.263) -= (0,0.219) (5.18,-0.358) += (0,0.699) -= (0,0.242)};\addlegendentry{$\beta_{\perp W}$}\end{axis}\end{tikzpicture}\par\smallskip\pgfplotslegendfromname{open-profiles-legend}\par\caption{Continuous tier profiles $(\beta_{\perp Y}, \beta_{\perp M}, \beta_{\perp W})$ of the five open-weight models with 95\% whole-block bootstrap intervals. Dashed line at 0 marks no alignment beyond the removed reconstructions; dotted line at 1 marks the slope of exact reproduction. Points and intervals are clipped at $[-0.60, 1.15]$; unclipped values and $\beta_{\mathrm{level}}$ appear in Table~\ref{tab:full_tiers}.}\label{fig:open_profiles}\end{figure*}

This section provides the detailed results and inferential checks supporting Section~\ref{sec:results}. Figure~\ref{fig:open_profiles} shows the open-weight profiles. Tables~\ref{tab:controls} and~\ref{tab:control_levels} report detected-cell controls and level-slope sensitivity inputs, while Table~\ref{tab:seed_stability} separately covers numerical bootstrap stability for all cells. Table~\ref{tab:country_diffs} reports paired country contrasts, Table~\ref{tab:heldout} the pre-specified replication on disjoint dates, and Table~\ref{tab:gpt55} the results for GPT-5.5. Tables~\ref{tab:rev_coarse}, \ref{tab:rev_ablation_real}, and~\ref{tab:rev_rhokappa} cover coarse reconstruction comparisons, weekly-basis ablation, and residual correlation--amplitude decomposition. Tables~\ref{tab:critical_inference} and~\ref{tab:critical_contrasts} report simultaneous and temporally grouped sensitivity bands.

Earlier pilots had queried \hoAskedBefore{} of the \hoDates{} dates in the replication sample. The pre-specified replication used a relative SVD tolerance of $10^{-10}$, a single projection, and a direct inner product. Re-scoring the same answers with the numerical procedure in Appendix~\ref{app:prompts} reproduced every displayed replication slope and interval and all four hypothesis decisions.

\paragraph{Resampling and control details.}
The U.S.\ \textbf{W} diagnoses and the country contrasts do not rest on pointwise intervals alone, whose undercoverage is documented in Table~\ref{tab:coverage}. Simultaneous maximum-standardized-deviation bands across all \simCoef{} profile coefficients of the eight models (5,000 shared resamples per scheme; Table~\ref{tab:critical_inference}) preserve positive lower bounds at every gate for the three closed-model U.S.\ \textbf{W} cells under independent blocks, circular moving groups of 3 or 6 adjacent sampled blocks, and start-year clusters. For the nine U.S.-minus-other contrasts across all three closed models, eight bands exclude zero under every scheme; the GPT-5.4-mini U.S.--France band includes zero even under independent-block resampling. Of these three cells, GPT-5.4-mini has the smallest margin, with simultaneous lower bounds for the U.S.\ above-weekly slope between \simMiniLoMin{} and \simMiniLoMax; the smallest such bound for GPT-5.5 is \simGptfLoMin. GPT-5.5's German \textbf{W} cell keeps positive lower bounds at every gate under \simGptfDESchemes{} of the four schemes.

Across the \encDetected{} detected cells of the seven models scored first, the 250-step shifted-date control raises no warning in either the primary run or any detected draw across 100 bootstrap seeds (Table~\ref{tab:controls}; the \encUntestedND{} \textbf{ND} cells are excluded from the warning rule). In the post-boundary control, the primary rule triggers a warning in \encPostWarnings{} of these \encDetected{} cells: GPT-5.4-mini France, where the \textbf{Y} detection coincides with a post-boundary slope of $\beta_{\perp Y} = \encMiniFRPostVal$~\encMiniFRPostCI{} (Figure~\ref{fig:closed}b). Under a constant-response null on the same ten blocks, this rule raises warnings in \critPostNullMin--\critPostNullMax{} of individual tests (Section~\ref{app:critical}), meaning a warning can occur without genuine date alignment, though the joint count across all 12 tests is not calibrated. Because of this post-boundary warning, GPT-5.4-mini's French \textbf{Y} label cannot be separated from post-boundary alignment. Adding the level-slope condition clears that flag because the post-boundary level slope is negative ($\beta_{\mathrm{level}} = \encMiniFRPostLvl$~\encMiniFRPostLvlCI), but because that level-and-target rule also suppresses warnings for exact daily movements whose block means are inverted, the absence of warnings cannot rule out post-boundary alignment. GPT-5.5's four detected cells raise no shifted-date warning in the primary run, and its German \textbf{W} cell raises a post-boundary warning (Table~\ref{tab:gpt55}).

Among the \encCells{} cells of the seven models scored first, the sequential gates rarely alter a cell's classification. The single-tier rule $\mathrm{CI}_{2.5}(\beta_{\perp W}) > 0$ holds in \encSingleW{} cells; the sequential gate overrides it in \encSeqChanged{} cell, \encSeqChangedCell{} ($\beta_{\perp W} =$ \encOssJPW{} but $\beta_{\perp Y} =$ \encOssJPY), and Gate~0 decides none (\encGateZeroDecided{} cells). As Table~\ref{tab:seed_stability} shows, across 100 bootstrap seeds ($B = \encBootMain$), \encSeedExact{} of \encCells{} cells retain a single label, and increasing resamples to $B = 20{,}000$ matches the primary label in \encBTwentyMatch{}/\encCells{} cells; all four GPT-5.5 cells likewise retain a single label across 100 seeds and at $B = 20{,}000$ (Table~\ref{tab:gpt55}).

{}
{\tabeight\setlength{\tabcolsep}{4.5pt}\begin{longtable}{llclll}
\caption{Selected-tier controls for the 12 detected model--series cells; ND cells are excluded from the warning rule. Shift-250 and post-boundary columns report the 95\% interval for the selected $\beta_{\perp T^*}$. A positive 2.5th percentile is a warning under the primary target-only rule; $^\ddagger$ identifies the warning removed by the level-and-target rule. Post-boundary level slopes are in Table~\ref{tab:control_levels}.}\label{tab:controls}\\*
\toprule Model & Mkt & Tier & Shift-250 $\beta_{\perp T^*}$ & Post $\beta_{\perp T^*}$ & Warning \\ \midrule\endfirsthead
\endhead
Llama & US & Y & \ensuremath{-}0.01 [\ensuremath{-}0.11, 0.09] & \ensuremath{-}0.29 [\ensuremath{-}2.11, 1.63] & none \\*
Llama & DE & Y & \ensuremath{-}0.07 [\ensuremath{-}0.21, 0.05] & \ensuremath{-}0.83 [\ensuremath{-}1.88, \ensuremath{-}0.08] & none \\*
G27B & US & M & \ensuremath{-}0.02 [\ensuremath{-}0.12, 0.08] & \ensuremath{-}0.08 [\ensuremath{-}0.39, 0.28] & none \\*
G12B & US & Y & \ensuremath{-}0.01 [\ensuremath{-}0.13, 0.09] & 0.09 [\ensuremath{-}0.54, 0.73] & none \\*
Opus & JP & M & 0.03 [\ensuremath{-}0.04, 0.09] & \ensuremath{-}0.28 [\ensuremath{-}0.56, 0.03] & none \\*
Opus & US & W & 0.08 [\ensuremath{-}0.06, 0.23] & 0.09 [\ensuremath{-}0.28, 0.69] & none \\*
Opus & DE & M & \ensuremath{-}0.08 [\ensuremath{-}0.18, 0.02] & 0.33 [\ensuremath{-}0.21, 1.05] & none \\*
Opus & FR & M & 0.02 [\ensuremath{-}0.06, 0.10] & 0.11 [\ensuremath{-}0.49, 0.63] & none \\*
Mini & JP & Y & \ensuremath{-}0.02 [\ensuremath{-}0.07, 0.02] & 0.13 [\ensuremath{-}0.41, 0.84] & none \\*
Mini & US & W & 0.03 [\ensuremath{-}0.08, 0.15] & 0.12 [\ensuremath{-}0.25, 0.51] & none \\*
Mini & DE & M & 0.04 [\ensuremath{-}0.04, 0.12] & \ensuremath{-}0.18 [\ensuremath{-}0.40, 0.14] & none \\*
Mini & FR & Y & 0.02 [\ensuremath{-}0.05, 0.09] & 0.12 [0.01, 0.20] & post$^\ddagger$ \\*
\bottomrule
\end{longtable}}
{}
{\tabeight\setlength{\tabcolsep}{4.5pt}\begin{longtable}{llcll}
\caption{Post-boundary level slopes for the detected cells, retained to evaluate the level-and-target sensitivity rule. The primary rule is target-only; $^\ddagger$ identifies the warning removed by the level-and-target rule.}\label{tab:control_levels}\\*
\toprule Model & Mkt & Tier & Post $\beta_{\mathrm{level}}$ & Warning \\ \midrule\endfirsthead
\endhead
Llama & US & Y & \ensuremath{-}1.35 [\ensuremath{-}2.35, \ensuremath{-}0.01] & none \\*
Llama & DE & Y & \ensuremath{-}1.64 [\ensuremath{-}2.63, \ensuremath{-}0.71] & none \\*
G27B & US & M & 0.18 [\ensuremath{-}0.08, 0.48] & none \\*
G12B & US & Y & 0.22 [\ensuremath{-}0.40, 0.76] & none \\*
Opus & JP & M & 0.14 [0.02, 0.32] & none \\*
Opus & US & W & \ensuremath{-}0.35 [\ensuremath{-}0.68, 0.21] & none \\*
Opus & DE & M & 0.11 [\ensuremath{-}0.35, 0.95] & none \\*
Opus & FR & M & \ensuremath{-}0.12 [\ensuremath{-}0.30, 0.29] & none \\*
Mini & JP & Y & \ensuremath{-}0.14 [\ensuremath{-}0.31, 0.08] & none \\*
Mini & US & W & 0.07 [\ensuremath{-}0.25, 0.57] & none \\*
Mini & DE & M & 0.03 [\ensuremath{-}0.22, 0.19] & none \\*
Mini & FR & Y & \ensuremath{-}0.11 [\ensuremath{-}0.52, 0.03] & post$^\ddagger$ \\*
\bottomrule
\end{longtable}}
{}
{\tabeight\setlength{\tabcolsep}{4.5pt}\begin{longtable}{llclrc}
\caption{Computational stability for all 28 pre-boundary cells. The 100-seed column gives the distribution of sequential labels with $B=2{,}000$ bootstrap draws; Shift flags counts shifted-date warnings over detected draws (ND cells excluded), and $B=20{,}000$ gives the higher-resample label.}\label{tab:seed_stability}\\*
\toprule Model & Mkt & Gate & 100-seed & Shift flags & $B=20{,}000$ \\ \midrule\endfirsthead
\endhead
Llama & JP & ND & ND:100 & 0 & ND \\*
Llama & US & Y & Y:100 & 0 & Y \\*
Llama & DE & Y & Y:100 & 0 & Y \\*
Llama & FR & ND & ND:100 & 0 & ND \\*
G27B & JP & ND & ND:100 & 0 & ND \\*
G27B & US & M & M:100 & 0 & M \\*
G27B & DE & ND & ND:100 & 0 & ND \\*
G27B & FR & ND & ND:100 & 0 & ND \\*
G12B & JP & ND & ND:100 & 0 & ND \\*
G12B & US & Y & Y:99, M:1 & 0 & Y \\*
G12B & DE & ND & ND:100 & 0 & ND \\*
G12B & FR & ND & ND:100 & 0 & ND \\*
Olmo & JP & ND & ND:100 & 0 & ND \\*
Olmo & US & ND & ND:100 & 0 & ND \\*
Olmo & DE & ND & ND:100 & 0 & ND \\*
Olmo & FR & ND & ND:100 & 0 & ND \\*
OSS & JP & ND & ND:100 & 0 & ND \\*
OSS & US & ND & ND:100 & 0 & ND \\*
OSS & DE & ND & ND:100 & 0 & ND \\*
OSS & FR & ND & ND:100 & 0 & ND \\*
Opus & JP & M & M:100 & 0 & M \\*
Opus & US & W & W:100 & 0 & W \\*
Opus & DE & M & W:63, M:37 & 0 & M \\*
Opus & FR & M & M:100 & 0 & M \\*
Mini & JP & Y & Y:100 & 0 & Y \\*
Mini & US & W & W:100 & 0 & W \\*
Mini & DE & M & M:100 & 0 & M \\*
Mini & FR & Y & Y:100 & 0 & Y \\*
\bottomrule
\end{longtable}}
{}
\begin{table*}[t]\centering\setlength{\tabcolsep}{3.5pt}\tabseven\setlength{\tabcolsep}{3pt}
\caption{Paired block-bootstrap country contrasts (same block weights, 2,000 resamples) for Opus 4.5, GPT-5.4-mini, and Llama 3.3 70B (GPT-5.5 contrasts appear in Table~\ref{tab:gpt55}).}\label{tab:country_diffs}
\begin{adjustbox}{max width=\linewidth}\begin{tabular}{llclll}
\toprule
Model & Contrast & Blk & $\Delta\beta_{\perp Y}$ & $\Delta\beta_{\perp M}$ & $\Delta\beta_{\perp W}$ \\
\midrule
Opus 4.5 & U.S. $-$ Japan & 60 & 0.33 [0.15, 0.50] & 0.56 [0.43, 0.68] & 0.68 [0.48, 0.82] \\
Opus 4.5 & U.S. $-$ Germany & 60 & 0.22 [0.12, 0.33] & 0.35 [0.15, 0.55] & 0.54 [0.31, 0.73] \\
Opus 4.5 & U.S. $-$ France & 60 & 0.46 [0.33, 0.58] & 0.50 [0.41, 0.62] & 0.55 [0.33, 0.66] \\
Opus 4.5 & Japan $-$ Germany & 60 & \ensuremath{-}0.12 [\ensuremath{-}0.31, 0.08] & \ensuremath{-}0.22 [\ensuremath{-}0.48, 0.03] & \ensuremath{-}0.14 [\ensuremath{-}0.25, \ensuremath{-}0.01] \\
Opus 4.5 & Japan $-$ France & 60 & 0.12 [\ensuremath{-}0.08, 0.32] & \ensuremath{-}0.07 [\ensuremath{-}0.24, 0.11] & \ensuremath{-}0.13 [\ensuremath{-}0.30, \ensuremath{-}0.004] \\
Opus 4.5 & Germany $-$ France & 60 & 0.24 [0.07, 0.40] & 0.15 [\ensuremath{-}0.02, 0.29] & 0.01 [\ensuremath{-}0.22, 0.16] \\
GPT-5.4-mini & U.S. $-$ Japan & 60 & 0.69 [0.57, 0.79] & 0.68 [0.52, 0.79] & 0.60 [0.28, 0.88] \\
GPT-5.4-mini & U.S. $-$ Germany & 60 & 0.31 [0.20, 0.45] & 0.33 [0.17, 0.53] & 0.48 [0.22, 0.67] \\
GPT-5.4-mini & U.S. $-$ France & 60 & 0.61 [0.51, 0.72] & 0.62 [0.49, 0.79] & 0.59 [0.07, 0.95] \\
GPT-5.4-mini & Japan $-$ Germany & 60 & \ensuremath{-}0.38 [\ensuremath{-}0.50, \ensuremath{-}0.23] & \ensuremath{-}0.35 [\ensuremath{-}0.55, \ensuremath{-}0.10] & \ensuremath{-}0.12 [\ensuremath{-}0.35, 0.11] \\
GPT-5.4-mini & Japan $-$ France & 60 & \ensuremath{-}0.08 [\ensuremath{-}0.21, 0.07] & \ensuremath{-}0.06 [\ensuremath{-}0.22, 0.15] & 0.00 [\ensuremath{-}0.51, 0.39] \\
GPT-5.4-mini & Germany $-$ France & 60 & 0.30 [0.17, 0.41] & 0.29 [0.09, 0.45] & 0.11 [\ensuremath{-}0.40, 0.51] \\
Llama 3.3 70B & U.S. $-$ Japan & 60 & 0.34 [0.10, 0.50] & 0.13 [\ensuremath{-}0.10, 0.30] & 0.07 [\ensuremath{-}0.37, 0.43] \\
Llama 3.3 70B & U.S. $-$ Germany & 60 & 0.10 [\ensuremath{-}0.08, 0.27] & 0.01 [\ensuremath{-}0.14, 0.17] & 0.08 [\ensuremath{-}0.37, 0.43] \\
Llama 3.3 70B & U.S. $-$ France & 60 & 0.07 [\ensuremath{-}0.23, 0.35] & 0.05 [\ensuremath{-}0.23, 0.27] & \ensuremath{-}0.03 [\ensuremath{-}0.38, 0.25] \\
Llama 3.3 70B & Japan $-$ Germany & 60 & \ensuremath{-}0.23 [\ensuremath{-}0.43, \ensuremath{-}0.01] & \ensuremath{-}0.12 [\ensuremath{-}0.30, 0.11] & 0.01 [\ensuremath{-}0.20, 0.26] \\
Llama 3.3 70B & Japan $-$ France & 60 & \ensuremath{-}0.26 [\ensuremath{-}0.64, 0.10] & \ensuremath{-}0.07 [\ensuremath{-}0.42, 0.22] & \ensuremath{-}0.10 [\ensuremath{-}0.37, 0.21] \\
Llama 3.3 70B & Germany $-$ France & 60 & \ensuremath{-}0.03 [\ensuremath{-}0.29, 0.22] & 0.04 [\ensuremath{-}0.27, 0.28] & \ensuremath{-}0.10 [\ensuremath{-}0.37, 0.22] \\
\bottomrule\end{tabular}\end{adjustbox}
\end{table*}
{}
\begin{widefloat}\centering\tabseven
\caption{Pre-specified replication of Opus 4.5 and GPT-5.4-mini on dates disjoint from the primary sample (Section~\ref{sec:replication}). Slopes are shown with 95\% block-bootstrap intervals ($B = 20{,}000$ for the replication). Primary estimates are from Table~\ref{tab:full_tiers}. The pre-specified hypotheses concern the U.S.\ slopes and the U.S.-minus-Japan above-weekly contrast. The other labels are descriptive.}\label{tab:heldout}
\begin{tabular*}{\linewidth}{@{\extracolsep{\fill}}lllllll}
\toprule
Model & Series & Sample & Label & MedAE (bp) & $\beta_{\mathrm{level}}$ & $\beta_{\perp Y}$ \\
\midrule
Opus 4.5 & U.S. & Primary (60 blocks) & \textbf{W} & 1.0 & 1.00 [1.00, 1.01] & 0.89 [0.84, 0.93] \\
 &  & Replication (40 blocks) & \textbf{W} & 1.0 & 1.00 [1.00, 1.01] & 0.90 [0.85, 0.94] \\
 & Japan & Primary (60 blocks) & \textbf{M} & 1.0 & 0.99 [0.98, 1.00] & 0.55 [0.39, 0.71] \\
 &  & Replication (40 blocks) & \textbf{M} & 1.0 & 0.99 [0.99, 1.00] & 0.77 [0.64, 0.86] \\
 & Germany & Primary (60 blocks) & \textbf{M} & 3.1 & 0.97 [0.95, 0.98] & 0.67 [0.53, 0.78] \\
 &  & Replication (40 blocks) & \textbf{M} & 3.5 & 0.98 [0.97, 0.99] & 0.66 [0.58, 0.72] \\
 & France & Primary (60 blocks) & \textbf{M} & 4.9 & 1.01 [0.99, 1.02] & 0.43 [0.30, 0.55] \\
 &  & Replication (40 blocks) & \textbf{M} & 4.2 & 1.00 [0.99, 1.01] & 0.41 [0.28, 0.51] \\
\midrule
GPT-5.4-mini & U.S. & Primary (60 blocks) & \textbf{W} & 1.0 & 1.00 [1.00, 1.00] & 0.81 [0.71, 0.88] \\
 &  & Replication (40 blocks) & \textbf{W} & 1.0 & 1.00 [1.00, 1.00] & 0.87 [0.82, 0.91] \\
 & Japan & Primary (60 blocks) & \textbf{Y} & 1.5 & 0.98 [0.97, 0.99] & 0.12 [0.03, 0.20] \\
 &  & Replication (40 blocks) & \textbf{M} & 1.6 & 0.99 [0.98, 1.00] & 0.42 [0.28, 0.54] \\
 & Germany & Primary (60 blocks) & \textbf{M} & 3.8 & 0.96 [0.95, 0.98] & 0.49 [0.35, 0.61] \\
 &  & Replication (40 blocks) & \textbf{M} & 4.4 & 0.98 [0.97, 0.99] & 0.53 [0.39, 0.63] \\
 & France & Primary (60 blocks) & \textbf{Y} & 7.4 & 0.99 [0.97, 1.03] & 0.19 [0.06, 0.30] \\
 &  & Replication (40 blocks) & \textbf{ND} & 7.0 & 0.97 [0.96, 0.99] & 0.13 [$-$0.02, 0.26] \\
\bottomrule\end{tabular*}
\par\medskip
\begin{tabular*}{\linewidth}{@{\extracolsep{\fill}}lllll}
\toprule
Model & Series & Sample & $\beta_{\perp M}$ & $\beta_{\perp W}$ \\
\midrule
Opus 4.5 & U.S. & Primary (60 blocks) & 0.84 [0.75, 0.89] & 0.65 [0.46, 0.80] \\
 &  & Replication (40 blocks) & 0.75 [0.68, 0.81] & 0.61 [0.41, 0.78] \\
 & Japan & Primary (60 blocks) & 0.27 [0.16, 0.39] & $-$0.03 [$-$0.11, 0.05] \\
 &  & Replication (40 blocks) & 0.52 [0.37, 0.65] & 0.04 [$-$0.13, 0.29] \\
 & Germany & Primary (60 blocks) & 0.49 [0.25, 0.72] & 0.11 [$-$0.004, 0.20] \\
 &  & Replication (40 blocks) & 0.36 [0.26, 0.46] & 0.03 [$-$0.07, 0.15] \\
 & France & Primary (60 blocks) & 0.34 [0.20, 0.45] & 0.10 [$-$0.03, 0.28] \\
 &  & Replication (40 blocks) & 0.21 [0.10, 0.33] & 0.05 [$-$0.08, 0.19] \\
\midrule
GPT-5.4-mini & U.S. & Primary (60 blocks) & 0.70 [0.54, 0.80] & 0.53 [0.27, 0.70] \\
 &  & Replication (40 blocks) & 0.71 [0.62, 0.78] & 0.44 [0.28, 0.57] \\
 & Japan & Primary (60 blocks) & 0.02 [$-$0.04, 0.09] & $-$0.07 [$-$0.28, 0.12] \\
 &  & Replication (40 blocks) & 0.17 [0.04, 0.27] & $-$0.03 [$-$0.18, 0.20] \\
 & Germany & Primary (60 blocks) & 0.37 [0.13, 0.58] & 0.05 [$-$0.08, 0.15] \\
 &  & Replication (40 blocks) & 0.28 [0.12, 0.42] & 0.22 [$-$0.03, 0.47] \\
 & France & Primary (60 blocks) & 0.08 [$-$0.13, 0.23] & $-$0.07 [$-$0.42, 0.41] \\
 &  & Replication (40 blocks) & 0.02 [$-$0.12, 0.15] & $-$0.04 [$-$0.39, 0.28] \\
\bottomrule\end{tabular*}
\end{widefloat}
{}
\begin{table*}[!htbp]\centering\tabseven
\caption{GPT-5.5 (\texttt{gpt-5.5-2026-04-23}, no reasoning, 128 output tokens), scored by the same rule on the same 60 blocks; all 6,300 numerical answers, including those for the 15 recent blocks, are format-valid. Slopes with marginal 95\% whole-block bootstrap intervals. Shift-250 and Post: selected-tier slope in the 250-observation shifted-date control and in the seven post-boundary blocks. $^\dagger$: post-boundary warning under the primary rule. Last column: paired U.S.-minus-country contrast of $\beta_{\perp W}$. Labels are identical in 100 bootstrap seeds and at $B = 20{,}000$. This model is included in the paired country contrasts (Tables~\ref{tab:contrast_main} and~\ref{tab:critical_contrasts}) and post hoc in the offline sensitivity analyses (Tables~\ref{tab:robust_summary}, \ref{tab:rev_coarse}, \ref{tab:rev_ablation_real}, \ref{tab:rev_rhokappa}, \ref{tab:critical_inference}, \ref{tab:wt1010}, \ref{tab:subperiod_profiles}, and~\ref{tab:trimmed_profiles}) but not in the replication or the prompt and repeated-generation checks, which require new queries.}\label{tab:gpt55}
\byvenue{%
\begin{tabular*}{\linewidth}{@{\extracolsep{\fill}}llllllll}
\toprule
Series & Label & MedAE & MeanAE & $\beta_{\mathrm{level}}$ & $\beta_{\perp Y}$ & $\beta_{\perp M}$ & $\beta_{\perp W}$ \\
\midrule
U.S. & \textbf{W} & 0.0 & 0.8 & 1.00 [1.00, 1.00] & 0.96 [0.94, 0.98] & 0.94 [0.90, 0.96] & 0.92 [0.83, 0.98] \\
Japan & \textbf{M} & 0.8 & 1.2 & 1.00 [0.99, 1.00] & 0.53 [0.37, 0.68] & 0.23 [0.10, 0.36] & 0.02 [$-$0.07, 0.15] \\
Germany & \textbf{W}$^\dagger$ & 3.0 & 4.2 & 0.96 [0.95, 0.97] & 0.78 [0.67, 0.86] & 0.64 [0.47, 0.78] & 0.34 [0.21, 0.47] \\
France & \textbf{M} & 4.7 & 6.5 & 1.01 [0.99, 1.02] & 0.45 [0.31, 0.56] & 0.34 [0.09, 0.51] & 0.02 [$-$0.12, 0.18] \\
\bottomrule\end{tabular*}
\par\medskip
\begin{tabular*}{\linewidth}{@{\extracolsep{\fill}}lllll}
\toprule
Series & Label & Shift-250 $\beta_{\perp T^*}$ & Post $\beta_{\perp T^*}$ & U.S.\ minus $\Delta\beta_{\perp W}$ \\
\midrule
U.S. & \textbf{W} & 0.04 [$-$0.11, 0.20] & 1.33 [$-$0.41, 2.52] & -- \\
Japan & \textbf{M} & 0.02 [$-$0.02, 0.07] & 0.95 [$-$0.05, 1.92] & +0.90 [0.75, 1.02] \\
Germany & \textbf{W}$^\dagger$ & $-$0.10 [$-$0.19, $-$0.02] & 4.35 [0.37, 7.62] & +0.58 [0.45, 0.72] \\
France & \textbf{M} & 0.01 [$-$0.08, 0.10] & 0.36 [$-$0.09, 0.85] & +0.91 [0.77, 1.01] \\
\bottomrule\end{tabular*}
}{%
\begin{tabular*}{\linewidth}{@{\extracolsep{\fill}}llllll}
\toprule
Series & Label & MedAE & MeanAE & $\beta_{\mathrm{level}}$ & $\beta_{\perp Y}$ \\
\midrule
U.S. & \textbf{W} & 0.0 & 0.8 & 1.00 [1.00, 1.00] & 0.96 [0.94, 0.98] \\
Japan & \textbf{M} & 0.8 & 1.2 & 1.00 [0.99, 1.00] & 0.53 [0.37, 0.68] \\
Germany & \textbf{W}$^\dagger$ & 3.0 & 4.2 & 0.96 [0.95, 0.97] & 0.78 [0.67, 0.86] \\
France & \textbf{M} & 4.7 & 6.5 & 1.01 [0.99, 1.02] & 0.45 [0.31, 0.56] \\
\bottomrule\end{tabular*}
\par\medskip
\begin{tabular*}{\linewidth}{@{\extracolsep{\fill}}lllll}
\toprule
Series & Label & $\beta_{\perp M}$ & $\beta_{\perp W}$ & Shift-250 $\beta_{\perp T^*}$ \\
\midrule
U.S. & \textbf{W} & 0.94 [0.90, 0.96] & 0.92 [0.83, 0.98] & 0.04 [$-$0.11, 0.20] \\
Japan & \textbf{M} & 0.23 [0.10, 0.36] & 0.02 [$-$0.07, 0.15] & 0.02 [$-$0.02, 0.07] \\
Germany & \textbf{W}$^\dagger$ & 0.64 [0.47, 0.78] & 0.34 [0.21, 0.47] & $-$0.10 [$-$0.19, $-$0.02] \\
France & \textbf{M} & 0.34 [0.09, 0.51] & 0.02 [$-$0.12, 0.18] & 0.01 [$-$0.08, 0.10] \\
\bottomrule\end{tabular*}
\par\medskip
\begin{tabular*}{\linewidth}{@{\extracolsep{\fill}}llll}
\toprule
Series & Label & Post $\beta_{\perp T^*}$ & U.S.\ minus $\Delta\beta_{\perp W}$ \\
\midrule
U.S. & \textbf{W} & 1.33 [$-$0.41, 2.52] & -- \\
Japan & \textbf{M} & 0.95 [$-$0.05, 1.92] & +0.90 [0.75, 1.02] \\
Germany & \textbf{W}$^\dagger$ & 4.35 [0.37, 7.62] & +0.58 [0.45, 0.72] \\
France & \textbf{M} & 0.36 [$-$0.09, 0.85] & +0.91 [0.77, 1.01] \\
\bottomrule\end{tabular*}
}
\end{table*}
{}
\begin{table*}[!htb]\centering\tabseven
\caption{Error and local correlation of deterministic coarse reconstructions of the reference on the 60 primary blocks, without noise and without rounding, next to the closed models. Each cell gives MedAE (bp) / daily-change correlation (pooled over adjacent-day pairs) / $\beta_{\perp W}$. Rounding to two decimals changes no conclusion (code repository). Coarse reconstructions are built on the whole series, as in the calibration.}\label{tab:rev_coarse}
\byvenue{%
\begin{adjustbox}{max width=\linewidth}\begin{tabular}{lllll}
\toprule
Response & JP & US & DE & FR \\
\midrule
Within-year linear trend & 2.62 / 0.03 / 0.00 & 11.42 / 0.05 / 0.00 & 7.36 / 0.03 / 0.00 & 8.38 / 0.05 / 0.00 \\
Month-end interpolation & 1.25 / 0.19 / 0.00 & 4.56 / 0.19 / 0.00 & 3.92 / 0.18 / 0.00 & 3.63 / 0.19 / 0.00 \\
Month-end spline & 1.31 / 0.17 / 0.00 & 4.89 / 0.17 / 0.00 & 4.13 / 0.17 / 0.00 & 3.79 / 0.19 / 0.00 \\
Held week mean & 0.60 / 0.25 / 0.00 & 2.40 / 0.33 / 0.01 & 2.01 / 0.33 / 0.00 & 2.00 / 0.25 / $-$0.02 \\
ISO-week interpolation & 0.48 / 0.41 / $-$0.01 & 2.00 / 0.46 / $-$0.01 & 1.47 / 0.45 / 0.02 & 1.46 / 0.39 / 0.01 \\
Week-end spline & 0.55 / 0.37 / $-$0.02 & 2.08 / 0.39 / $-$0.01 & 1.62 / 0.44 / 0.02 & 1.56 / 0.39 / 0.01 \\
Opus 4.5 (answers) & 1.00 / 0.25 / $-$0.03 & 1.00 / 0.75 / 0.65 & 3.11 / 0.32 / 0.11 & 4.90 / 0.21 / 0.10 \\
GPT-5.4-mini (answers) & 1.50 / 0.02 / $-$0.07 & 1.00 / 0.63 / 0.53 & 3.75 / 0.23 / 0.05 & 7.40 / 0.01 / $-$0.07 \\
GPT-5.5 (answers) & 0.80 / 0.26 / 0.02 & 0.00 / 0.95 / 0.92 & 2.97 / 0.44 / 0.34 & 4.70 / 0.15 / 0.02 \\
\bottomrule\end{tabular}\end{adjustbox}
}{%
\begin{tabular*}{\linewidth}{@{\extracolsep{\fill}}lll}
\toprule
Response & JP & US \\
\midrule
Within-year linear trend & 2.62 / 0.03 / 0.00 & 11.42 / 0.05 / 0.00 \\
Month-end interpolation & 1.25 / 0.19 / 0.00 & 4.56 / 0.19 / 0.00 \\
Month-end spline & 1.31 / 0.17 / 0.00 & 4.89 / 0.17 / 0.00 \\
Held week mean & 0.60 / 0.25 / 0.00 & 2.40 / 0.33 / 0.01 \\
ISO-week interpolation & 0.48 / 0.41 / $-$0.01 & 2.00 / 0.46 / $-$0.01 \\
Week-end spline & 0.55 / 0.37 / $-$0.02 & 2.08 / 0.39 / $-$0.01 \\
Opus 4.5 (answers) & 1.00 / 0.25 / $-$0.03 & 1.00 / 0.75 / 0.65 \\
GPT-5.4-mini (answers) & 1.50 / 0.02 / $-$0.07 & 1.00 / 0.63 / 0.53 \\
GPT-5.5 (answers) & 0.80 / 0.26 / 0.02 & 0.00 / 0.95 / 0.92 \\
\bottomrule\end{tabular*}
\par\medskip
\begin{tabular*}{\linewidth}{@{\extracolsep{\fill}}lll}
\toprule
Response & DE & FR \\
\midrule
Within-year linear trend & 7.36 / 0.03 / 0.00 & 8.38 / 0.05 / 0.00 \\
Month-end interpolation & 3.92 / 0.18 / 0.00 & 3.63 / 0.19 / 0.00 \\
Month-end spline & 4.13 / 0.17 / 0.00 & 3.79 / 0.19 / 0.00 \\
Held week mean & 2.01 / 0.33 / 0.00 & 2.00 / 0.25 / $-$0.02 \\
ISO-week interpolation & 1.47 / 0.45 / 0.02 & 1.46 / 0.39 / 0.01 \\
Week-end spline & 1.62 / 0.44 / 0.02 & 1.56 / 0.39 / 0.01 \\
Opus 4.5 (answers) & 3.11 / 0.32 / 0.11 & 4.90 / 0.21 / 0.10 \\
GPT-5.4-mini (answers) & 3.75 / 0.23 / 0.05 & 7.40 / 0.01 / $-$0.07 \\
GPT-5.5 (answers) & 2.97 / 0.44 / 0.34 & 4.70 / 0.15 / 0.02 \\
\bottomrule\end{tabular*}
}
\end{table*}
{}
\begin{table*}[!htb]\centering\tabseven
\caption{Closed-model $\beta_{\perp W}$ and 95\% block-bootstrap intervals under the four weekly bases, using the primary table's own bootstrap weights (the full-basis column equals Table~\ref{tab:full_tiers}). Open-weight cells are in the code repository.}\label{tab:rev_ablation_real}
\byvenue{%
\begin{adjustbox}{max width=\linewidth}\begin{tabular}{llllll}
\toprule
Model & Series & $\mathcal{V}^{\mathrm{cal}}_W$ & $\mathcal{V}^{\mathrm{cal+spl}}_W$ & $\mathcal{V}^{\mathrm{phase}}_W$ & $\mathcal{V}_W$ \\
\midrule
Opus 4.5 & JP & 0.16 [0.04, 0.27] & 0.17 [0.04, 0.29] & 0.05 [$-$0.05, 0.16] & $-$0.03 [$-$0.11, 0.05] \\
Opus 4.5 & US & 0.65 [0.52, 0.76] & 0.64 [0.51, 0.76] & 0.67 [0.52, 0.79] & 0.65 [0.46, 0.80] \\
Opus 4.5 & DE & 0.25 [0.16, 0.32] & 0.22 [0.12, 0.30] & 0.15 [0.04, 0.25] & 0.11 [$-$0.004, 0.20] \\
Opus 4.5 & FR & 0.10 [0.01, 0.18] & 0.11 [0.05, 0.18] & 0.11 [0.02, 0.24] & 0.10 [$-$0.03, 0.28] \\
GPT-5.4-mini & JP & 0.02 [$-$0.09, 0.13] & $-$0.01 [$-$0.15, 0.12] & $-$0.08 [$-$0.23, 0.09] & $-$0.07 [$-$0.28, 0.12] \\
GPT-5.4-mini & US & 0.53 [0.36, 0.65] & 0.53 [0.36, 0.65] & 0.54 [0.35, 0.67] & 0.53 [0.27, 0.70] \\
GPT-5.4-mini & DE & 0.10 [$-$0.04, 0.21] & 0.11 [$-$0.05, 0.25] & 0.06 [$-$0.08, 0.16] & 0.05 [$-$0.08, 0.15] \\
GPT-5.4-mini & FR & $-$0.05 [$-$0.26, 0.20] & $-$0.02 [$-$0.27, 0.32] & $-$0.07 [$-$0.35, 0.31] & $-$0.07 [$-$0.42, 0.41] \\
GPT-5.5 & JP & 0.09 [$-$0.05, 0.25] & 0.09 [$-$0.06, 0.27] & 0.09 [0.01, 0.17] & 0.02 [$-$0.07, 0.15] \\
GPT-5.5 & US & 0.92 [0.88, 0.95] & 0.92 [0.87, 0.95] & 0.92 [0.87, 0.96] & 0.92 [0.83, 0.98] \\
GPT-5.5 & DE & 0.42 [0.27, 0.55] & 0.39 [0.24, 0.55] & 0.37 [0.23, 0.51] & 0.34 [0.21, 0.47] \\
GPT-5.5 & FR & 0.05 [$-$0.07, 0.13] & 0.10 [$-$0.05, 0.26] & 0.07 [$-$0.05, 0.17] & 0.02 [$-$0.12, 0.18] \\
\bottomrule\end{tabular}\end{adjustbox}
}{%
\begin{tabular*}{\linewidth}{@{\extracolsep{\fill}}llll}
\toprule
Model & Series & $\mathcal{V}^{\mathrm{cal}}_W$ & $\mathcal{V}^{\mathrm{cal+spl}}_W$ \\
\midrule
Opus 4.5 & JP & 0.16 [0.04, 0.27] & 0.17 [0.04, 0.29] \\
Opus 4.5 & US & 0.65 [0.52, 0.76] & 0.64 [0.51, 0.76] \\
Opus 4.5 & DE & 0.25 [0.16, 0.32] & 0.22 [0.12, 0.30] \\
Opus 4.5 & FR & 0.10 [0.01, 0.18] & 0.11 [0.05, 0.18] \\
GPT-5.4-mini & JP & 0.02 [$-$0.09, 0.13] & $-$0.01 [$-$0.15, 0.12] \\
GPT-5.4-mini & US & 0.53 [0.36, 0.65] & 0.53 [0.36, 0.65] \\
GPT-5.4-mini & DE & 0.10 [$-$0.04, 0.21] & 0.11 [$-$0.05, 0.25] \\
GPT-5.4-mini & FR & $-$0.05 [$-$0.26, 0.20] & $-$0.02 [$-$0.27, 0.32] \\
GPT-5.5 & JP & 0.09 [$-$0.05, 0.25] & 0.09 [$-$0.06, 0.27] \\
GPT-5.5 & US & 0.92 [0.88, 0.95] & 0.92 [0.87, 0.95] \\
GPT-5.5 & DE & 0.42 [0.27, 0.55] & 0.39 [0.24, 0.55] \\
GPT-5.5 & FR & 0.05 [$-$0.07, 0.13] & 0.10 [$-$0.05, 0.26] \\
\bottomrule\end{tabular*}
\par\medskip
\begin{tabular*}{\linewidth}{@{\extracolsep{\fill}}llll}
\toprule
Model & Series & $\mathcal{V}^{\mathrm{phase}}_W$ & $\mathcal{V}_W$ \\
\midrule
Opus 4.5 & JP & 0.05 [$-$0.05, 0.16] & $-$0.03 [$-$0.11, 0.05] \\
Opus 4.5 & US & 0.67 [0.52, 0.79] & 0.65 [0.46, 0.80] \\
Opus 4.5 & DE & 0.15 [0.04, 0.25] & 0.11 [$-$0.004, 0.20] \\
Opus 4.5 & FR & 0.11 [0.02, 0.24] & 0.10 [$-$0.03, 0.28] \\
GPT-5.4-mini & JP & $-$0.08 [$-$0.23, 0.09] & $-$0.07 [$-$0.28, 0.12] \\
GPT-5.4-mini & US & 0.54 [0.35, 0.67] & 0.53 [0.27, 0.70] \\
GPT-5.4-mini & DE & 0.06 [$-$0.08, 0.16] & 0.05 [$-$0.08, 0.15] \\
GPT-5.4-mini & FR & $-$0.07 [$-$0.35, 0.31] & $-$0.07 [$-$0.42, 0.41] \\
GPT-5.5 & JP & 0.09 [0.01, 0.17] & 0.02 [$-$0.07, 0.15] \\
GPT-5.5 & US & 0.92 [0.87, 0.96] & 0.92 [0.83, 0.98] \\
GPT-5.5 & DE & 0.37 [0.23, 0.51] & 0.34 [0.21, 0.47] \\
GPT-5.5 & FR & 0.07 [$-$0.05, 0.17] & 0.02 [$-$0.12, 0.18] \\
\bottomrule\end{tabular*}
}
\end{table*}
{}
\begin{table*}[!htb]\centering\tabseven
\caption{\raggedright Decomposition of each slope into residual correlation and amplitude ratio, $\beta_{\perp T} = \rho_T \kappa_T$, with $\rho_T =\nobreak \sum_b (M_{T,b} a_b)^\top (M_{T,b} y_b) / \{\sum_b \|M_{T,b} a_b\|^2 \sum_b \|M_{T,b} y_b\|^2\}^{1/2}$ and $\kappa_T = \{\sum_b \|M_{T,b} a_b\|^2 / \sum_b \|M_{T,b} y_b\|^2\}^{1/2}$. Intervals for $\rho$ use the primary table's bootstrap weights; $\kappa$ intervals are in the code repository. Descriptive only.}\label{tab:rev_rhokappa}
\byvenue{%
\begin{adjustbox}{max width=\linewidth}\begin{tabular}{llllllll}
\toprule
Model & Series & $\rho_Y$ & $\rho_M$ & $\rho_W$ & $\kappa_Y$ & $\kappa_M$ & $\kappa_W$ \\
\midrule
Llama & JP & 0.00 [$-$0.10, 0.09] & 0.03 [$-$0.08, 0.10] & $-$0.07 [$-$0.23, 0.05] & 1.16 & 1.45 & 1.47 \\
Llama & US & 0.29 [0.11, 0.46] & 0.14 [$-$0.02, 0.30] & $-$0.02 [$-$0.16, 0.14] & 1.14 & 1.24 & 1.99 \\
Llama & DE & 0.20 [0.05, 0.34] & 0.13 [$-$0.03, 0.27] & $-$0.07 [$-$0.17, 0.03] & 1.14 & 1.28 & 1.54 \\
Llama & FR & 0.19 [$-$0.05, 0.40] & 0.10 [$-$0.09, 0.29] & $-$0.01 [$-$0.21, 0.16] & 1.34 & 1.17 & 1.02 \\
G27B & JP & 0.03 [$-$0.02, 0.07] & 0.00 [$-$0.03, 0.04] & 0.04 [$-$0.004, 0.12] & 1.76 & 2.02 & 3.03 \\
G27B & US & 0.33 [0.16, 0.47] & 0.18 [0.03, 0.32] & 0.02 [$-$0.20, 0.26] & 1.07 & 0.98 & 1.38 \\
G27B & DE & 0.02 [$-$0.08, 0.12] & 0.02 [$-$0.06, 0.11] & 0.04 [$-$0.04, 0.14] & 1.80 & 2.04 & 2.65 \\
G27B & FR & 0.08 [$-$0.07, 0.25] & 0.08 [$-$0.06, 0.25] & 0.02 [$-$0.09, 0.10] & 1.78 & 1.68 & 2.33 \\
G12B & JP & 0.13 [$-$0.01, 0.28] & 0.01 [$-$0.08, 0.13] & $-$0.03 [$-$0.09, 0.04] & 11.99 & 12.79 & 16.53 \\
G12B & US & 0.16 [0.05, 0.27] & 0.13 [$-$0.01, 0.25] & $-$0.01 [$-$0.09, 0.08] & 1.16 & 1.35 & 1.81 \\
G12B & DE & $-$0.04 [$-$0.19, 0.09] & $-$0.03 [$-$0.10, 0.04] & 0.00 [$-$0.09, 0.10] & 2.35 & 2.72 & 4.13 \\
G12B & FR & $-$0.03 [$-$0.12, 0.06] & $-$0.05 [$-$0.15, 0.04] & $-$0.03 [$-$0.10, 0.03] & 3.24 & 3.16 & 4.06 \\
Olmo & JP & $-$0.05 [$-$0.12, 0.02] & $-$0.04 [$-$0.13, 0.03] & $-$0.07 [$-$0.16, 0.03] & 6.66 & 8.17 & 11.04 \\
Olmo & US & 0.11 [$-$0.06, 0.23] & 0.05 [$-$0.04, 0.11] & $-$0.04 [$-$0.12, $-$0.001] & 2.18 & 1.80 & 3.10 \\
Olmo & DE & 0.01 [$-$0.04, 0.04] & 0.02 [$-$0.05, 0.07] & 0.05 [$-$0.10, 0.14] & 2.29 & 3.02 & 4.32 \\
Olmo & FR & 0.04 [$-$0.03, 0.12] & $-$0.02 [$-$0.06, 0.04] & 0.01 [$-$0.06, 0.13] & 1.91 & 1.61 & 2.45 \\
OSS & JP & $-$0.03 [$-$0.10, 0.03] & 0.03 [$-$0.04, 0.10] & 0.09 [0.01, 0.17] & 7.89 & 10.94 & 17.38 \\
OSS & US & $-$0.07 [$-$0.17, 0.02] & $-$0.05 [$-$0.16, 0.05] & 0.05 [$-$0.09, 0.19] & 2.72 & 3.30 & 4.88 \\
OSS & DE & $-$0.07 [$-$0.18, 0.03] & $-$0.06 [$-$0.15, 0.03] & $-$0.01 [$-$0.08, 0.07] & 3.41 & 4.85 & 8.44 \\
OSS & FR & $-$0.07 [$-$0.13, $-$0.004] & $-$0.06 [$-$0.13, 0.001] & $-$0.06 [$-$0.17, 0.04] & 2.88 & 3.56 & 6.17 \\
Opus & JP & 0.57 [0.45, 0.66] & 0.31 [0.19, 0.42] & $-$0.04 [$-$0.15, 0.08] & 0.98 & 0.88 & 0.70 \\
Opus & US & 0.92 [0.88, 0.95] & 0.88 [0.80, 0.92] & 0.68 [0.49, 0.81] & 0.97 & 0.96 & 0.95 \\
Opus & DE & 0.74 [0.65, 0.80] & 0.52 [0.31, 0.67] & 0.11 [$-$0.004, 0.19] & 0.91 & 0.95 & 1.03 \\
Opus & FR & 0.49 [0.34, 0.61] & 0.40 [0.22, 0.53] & 0.09 [$-$0.03, 0.23] & 0.88 & 0.86 & 1.10 \\
Mini & JP & 0.13 [0.03, 0.23] & 0.02 [$-$0.04, 0.08] & $-$0.04 [$-$0.17, 0.08] & 0.89 & 1.16 & 1.60 \\
Mini & US & 0.86 [0.79, 0.91] & 0.78 [0.63, 0.86] & 0.54 [0.27, 0.71] & 0.94 & 0.91 & 0.98 \\
Mini & DE & 0.58 [0.42, 0.68] & 0.38 [0.13, 0.56] & 0.03 [$-$0.05, 0.12] & 0.85 & 0.98 & 1.35 \\
Mini & FR & 0.18 [0.05, 0.28] & 0.06 [$-$0.09, 0.19] & $-$0.03 [$-$0.23, 0.18] & 1.10 & 1.34 & 2.07 \\
GPT-5.5 & JP & 0.62 [0.49, 0.72] & 0.28 [0.14, 0.41] & 0.02 [$-$0.08, 0.15] & 0.85 & 0.82 & 0.92 \\
GPT-5.5 & US & 0.98 [0.97, 0.99] & 0.97 [0.95, 0.98] & 0.92 [0.85, 0.95] & 0.98 & 0.97 & 1.01 \\
GPT-5.5 & DE & 0.82 [0.74, 0.87] & 0.68 [0.53, 0.78] & 0.33 [0.20, 0.46] & 0.96 & 0.94 & 1.05 \\
GPT-5.5 & FR & 0.43 [0.27, 0.55] & 0.28 [0.07, 0.45] & 0.01 [$-$0.06, 0.09] & 1.05 & 1.19 & 1.84 \\
\bottomrule\end{tabular}\end{adjustbox}
}{%
\setlength{\tabcolsep}{2.5pt}%
\begin{adjustbox}{max width=\linewidth}\begin{tabular}{llllllll}
\toprule
Model & Series & $\rho_Y$ & $\rho_M$ & $\rho_W$ & $\kappa_Y$ & $\kappa_M$ & $\kappa_W$ \\
\midrule
Llama & JP & 0.00 [$-$0.10, 0.09] & 0.03 [$-$0.08, 0.10] & $-$0.07 [$-$0.23, 0.05] & 1.16 & 1.45 & 1.47 \\
Llama & US & 0.29 [0.11, 0.46] & 0.14 [$-$0.02, 0.30] & $-$0.02 [$-$0.16, 0.14] & 1.14 & 1.24 & 1.99 \\
Llama & DE & 0.20 [0.05, 0.34] & 0.13 [$-$0.03, 0.27] & $-$0.07 [$-$0.17, 0.03] & 1.14 & 1.28 & 1.54 \\
Llama & FR & 0.19 [$-$0.05, 0.40] & 0.10 [$-$0.09, 0.29] & $-$0.01 [$-$0.21, 0.16] & 1.34 & 1.17 & 1.02 \\
G27B & JP & 0.03 [$-$0.02, 0.07] & 0.00 [$-$0.03, 0.04] & 0.04 [$-$0.004, 0.12] & 1.76 & 2.02 & 3.03 \\
G27B & US & 0.33 [0.16, 0.47] & 0.18 [0.03, 0.32] & 0.02 [$-$0.20, 0.26] & 1.07 & 0.98 & 1.38 \\
G27B & DE & 0.02 [$-$0.08, 0.12] & 0.02 [$-$0.06, 0.11] & 0.04 [$-$0.04, 0.14] & 1.80 & 2.04 & 2.65 \\
G27B & FR & 0.08 [$-$0.07, 0.25] & 0.08 [$-$0.06, 0.25] & 0.02 [$-$0.09, 0.10] & 1.78 & 1.68 & 2.33 \\
G12B & JP & 0.13 [$-$0.01, 0.28] & 0.01 [$-$0.08, 0.13] & $-$0.03 [$-$0.09, 0.04] & 11.99 & 12.79 & 16.53 \\
G12B & US & 0.16 [0.05, 0.27] & 0.13 [$-$0.01, 0.25] & $-$0.01 [$-$0.09, 0.08] & 1.16 & 1.35 & 1.81 \\
G12B & DE & $-$0.04 [$-$0.19, 0.09] & $-$0.03 [$-$0.10, 0.04] & 0.00 [$-$0.09, 0.10] & 2.35 & 2.72 & 4.13 \\
G12B & FR & $-$0.03 [$-$0.12, 0.06] & $-$0.05 [$-$0.15, 0.04] & $-$0.03 [$-$0.10, 0.03] & 3.24 & 3.16 & 4.06 \\
Olmo & JP & $-$0.05 [$-$0.12, 0.02] & $-$0.04 [$-$0.13, 0.03] & $-$0.07 [$-$0.16, 0.03] & 6.66 & 8.17 & 11.04 \\
Olmo & US & 0.11 [$-$0.06, 0.23] & 0.05 [$-$0.04, 0.11] & $-$0.04 [$-$0.12, $-$0.001] & 2.18 & 1.80 & 3.10 \\
Olmo & DE & 0.01 [$-$0.04, 0.04] & 0.02 [$-$0.05, 0.07] & 0.05 [$-$0.10, 0.14] & 2.29 & 3.02 & 4.32 \\
Olmo & FR & 0.04 [$-$0.03, 0.12] & $-$0.02 [$-$0.06, 0.04] & 0.01 [$-$0.06, 0.13] & 1.91 & 1.61 & 2.45 \\
OSS & JP & $-$0.03 [$-$0.10, 0.03] & 0.03 [$-$0.04, 0.10] & 0.09 [0.01, 0.17] & 7.89 & 10.94 & 17.38 \\
OSS & US & $-$0.07 [$-$0.17, 0.02] & $-$0.05 [$-$0.16, 0.05] & 0.05 [$-$0.09, 0.19] & 2.72 & 3.30 & 4.88 \\
OSS & DE & $-$0.07 [$-$0.18, 0.03] & $-$0.06 [$-$0.15, 0.03] & $-$0.01 [$-$0.08, 0.07] & 3.41 & 4.85 & 8.44 \\
OSS & FR & $-$0.07 [$-$0.13, $-$0.004] & $-$0.06 [$-$0.13, 0.001] & $-$0.06 [$-$0.17, 0.04] & 2.88 & 3.56 & 6.17 \\
Opus & JP & 0.57 [0.45, 0.66] & 0.31 [0.19, 0.42] & $-$0.04 [$-$0.15, 0.08] & 0.98 & 0.88 & 0.70 \\
Opus & US & 0.92 [0.88, 0.95] & 0.88 [0.80, 0.92] & 0.68 [0.49, 0.81] & 0.97 & 0.96 & 0.95 \\
Opus & DE & 0.74 [0.65, 0.80] & 0.52 [0.31, 0.67] & 0.11 [$-$0.004, 0.19] & 0.91 & 0.95 & 1.03 \\
Opus & FR & 0.49 [0.34, 0.61] & 0.40 [0.22, 0.53] & 0.09 [$-$0.03, 0.23] & 0.88 & 0.86 & 1.10 \\
Mini & JP & 0.13 [0.03, 0.23] & 0.02 [$-$0.04, 0.08] & $-$0.04 [$-$0.17, 0.08] & 0.89 & 1.16 & 1.60 \\
Mini & US & 0.86 [0.79, 0.91] & 0.78 [0.63, 0.86] & 0.54 [0.27, 0.71] & 0.94 & 0.91 & 0.98 \\
Mini & DE & 0.58 [0.42, 0.68] & 0.38 [0.13, 0.56] & 0.03 [$-$0.05, 0.12] & 0.85 & 0.98 & 1.35 \\
Mini & FR & 0.18 [0.05, 0.28] & 0.06 [$-$0.09, 0.19] & $-$0.03 [$-$0.23, 0.18] & 1.10 & 1.34 & 2.07 \\
GPT-5.5 & JP & 0.62 [0.49, 0.72] & 0.28 [0.14, 0.41] & 0.02 [$-$0.08, 0.15] & 0.85 & 0.82 & 0.92 \\
GPT-5.5 & US & 0.98 [0.97, 0.99] & 0.97 [0.95, 0.98] & 0.92 [0.85, 0.95] & 0.98 & 0.97 & 1.01 \\
GPT-5.5 & DE & 0.82 [0.74, 0.87] & 0.68 [0.53, 0.78] & 0.33 [0.20, 0.46] & 0.96 & 0.94 & 1.05 \\
GPT-5.5 & FR & 0.43 [0.27, 0.55] & 0.28 [0.07, 0.45] & 0.01 [$-$0.06, 0.09] & 1.05 & 1.19 & 1.84 \\
\bottomrule\end{tabular}\end{adjustbox}
}
\end{table*}
{}
\FloatBarrier
\begin{table*}[!htb]\centering\tabseven
\caption{Post-hoc simultaneous bootstrap sensitivity (5,000 resamples per scheme). Bands use the 95th percentile of the maximum absolute standardized deviation across all 128 profile coefficients of the eight models; W requires positive simultaneous lower bounds at all four gates. Moving blocks group adjacent sampled blocks in temporal order; year clusters use block start years. These model-dependent sensitivity bands do not confer distribution-free coverage or repair the undercoverage of the primary bootstrap intervals.}\label{tab:critical_inference}
\begin{adjustbox}{max width=\linewidth}\begin{tabular}{llll}
\toprule
Resampling & Model & Simultaneous $\beta_{\perp W}$ band & All gates \\
\midrule
Independent blocks & Opus & [0.266, 1.036] & W \\
Independent blocks & Mini & [0.058, 0.996] & W \\
Independent blocks & GPT-5.5 & [0.775, 1.073] & W \\
Moving blocks, length 3 & Opus & [0.252, 1.049] & W \\
Moving blocks, length 3 & Mini & [0.079, 0.974] & W \\
Moving blocks, length 3 & GPT-5.5 & [0.763, 1.085] & W \\
Moving blocks, length 6 & Opus & [0.230, 1.072] & W \\
Moving blocks, length 6 & Mini & [0.062, 0.992] & W \\
Moving blocks, length 6 & GPT-5.5 & [0.750, 1.098] & W \\
Start-year clusters & Opus & [0.205, 1.096] & W \\
Start-year clusters & Mini & [0.042, 1.011] & W \\
Start-year clusters & GPT-5.5 & [0.725, 1.123] & W \\
\bottomrule\end{tabular}\end{adjustbox}
\end{table*}
{}
\begin{table*}[!htb]\centering\tabseven
\caption{Post-hoc simultaneous 95\% sensitivity bands across the nine closed-model U.S.-minus-other above-weekly slopes. All contrasts use the same 5,000 draws per scheme from the 60 primary blocks. Moving groups contain three or six consecutive sampled blocks in circular order; year clusters use block start years.}\label{tab:critical_contrasts}
\begin{adjustbox}{max width=\linewidth}\begin{tabular}{llllll}
\toprule
Model & Contrast & Independent & Moving 3 & Moving 6 & Year \\
\midrule
Opus & US--JP & [0.425, 0.931] & [0.409, 0.948] & [0.418, 0.939] & [0.423, 0.934] \\
Opus & US--DE & [0.253, 0.832] & [0.288, 0.797] & [0.300, 0.786] & [0.291, 0.794] \\
Opus & US--FR & [0.321, 0.776] & [0.295, 0.802] & [0.278, 0.818] & [0.284, 0.812] \\
Mini & US--JP & [0.148, 1.045] & [0.148, 1.044] & [0.148, 1.045] & [0.124, 1.069] \\
Mini & US--DE & [0.148, 0.813] & [0.161, 0.800] & [0.160, 0.801] & [0.142, 0.818] \\
Mini & US--FR & [$-$0.026, 1.212] & [$-$0.068, 1.254] & [$-$0.051, 1.237] & [$-$0.051, 1.236] \\
GPT-5.5 & US--JP & [0.703, 1.102] & [0.683, 1.122] & [0.692, 1.113] & [0.677, 1.128] \\
GPT-5.5 & US--DE & [0.392, 0.771] & [0.375, 0.788] & [0.361, 0.801] & [0.363, 0.800] \\
GPT-5.5 & US--FR & [0.735, 1.084] & [0.744, 1.075] & [0.731, 1.088] & [0.752, 1.066] \\
\bottomrule\end{tabular}\end{adjustbox}
\end{table*}
{}

\FloatBarrier
\section{Robustness analyses}\label{app:robustness}
\begin{figure*}[t]\centering\begin{tikzpicture}\begin{axis}[width=.46\textwidth,height=4.0cm,title style={yshift=10pt,text height=1.6ex,text depth=.4ex},title={Japan},xtick={0,1,2,3,4},xticklabels={0,0.1,1,5,10},xlabel={rounding step (bp)},ylabel={residual slope},ymin=0.7,ymax=1.25,tick label style={font=\tabeight},legend style={font=\tabeight,at={(.5,1.02)},anchor=south,legend columns=2,/tikz/every even column/.append style={column sep=.8em}}]\addplot[teal!80!black,mark=triangle*] coordinates {(0,1.0000) (1,1.0000) (2,1.0081) (3,0.9774) (4,1.1450)};\addlegendentry{$\beta_{\perp M}$}\addplot[red!75!black,mark=square*] coordinates {(0,1.0000) (1,1.0000) (2,1.0132) (3,0.8584) (4,1.1371)};\addlegendentry{$\beta_{\perp W}$}\end{axis}\end{tikzpicture}
\begin{tikzpicture}\begin{axis}[width=.46\textwidth,height=4.0cm,title style={yshift=10pt,text height=1.6ex,text depth=.4ex},title={U.S.},xtick={0,1,2,3,4},xticklabels={0,0.1,1,5,10},xlabel={rounding step (bp)},ylabel={residual slope},ymin=0.7,ymax=1.25,tick label style={font=\tabeight},legend style={font=\tabeight,at={(.5,1.02)},anchor=south,legend columns=2,/tikz/every even column/.append style={column sep=.8em}}]\addplot[teal!80!black,mark=triangle*] coordinates {(0,1.0000) (1,1.0000) (2,1.0000) (3,1.0034) (4,1.0346)};\addlegendentry{$\beta_{\perp M}$}\addplot[red!75!black,mark=square*] coordinates {(0,1.0000) (1,1.0000) (2,1.0000) (3,0.9785) (4,1.0796)};\addlegendentry{$\beta_{\perp W}$}\end{axis}\end{tikzpicture}
\par\medskip
\begin{tikzpicture}\begin{axis}[width=.46\textwidth,height=4.0cm,title style={yshift=10pt,text height=1.6ex,text depth=.4ex},title={Germany},xtick={0,1,2,3,4},xticklabels={0,0.1,1,5,10},xlabel={rounding step (bp)},ylabel={residual slope},ymin=0.7,ymax=1.25,tick label style={font=\tabeight},legend style={font=\tabeight,at={(.5,1.02)},anchor=south,legend columns=2,/tikz/every even column/.append style={column sep=.8em}}]\addplot[teal!80!black,mark=triangle*] coordinates {(0,1.0000) (1,0.9997) (2,1.0012) (3,1.0019) (4,1.0013)};\addlegendentry{$\beta_{\perp M}$}\addplot[red!75!black,mark=square*] coordinates {(0,1.0000) (1,1.0007) (2,0.9970) (3,0.9549) (4,1.0259)};\addlegendentry{$\beta_{\perp W}$}\end{axis}\end{tikzpicture}
\begin{tikzpicture}\begin{axis}[width=.46\textwidth,height=4.0cm,title style={yshift=10pt,text height=1.6ex,text depth=.4ex},title={France},xtick={0,1,2,3,4},xticklabels={0,0.1,1,5,10},xlabel={rounding step (bp)},ylabel={residual slope},ymin=0.7,ymax=1.25,tick label style={font=\tabeight},legend style={font=\tabeight,at={(.5,1.02)},anchor=south,legend columns=2,/tikz/every even column/.append style={column sep=.8em}}]\addplot[teal!80!black,mark=triangle*] coordinates {(0,1.0000) (1,1.0000) (2,1.0001) (3,1.0006) (4,1.0044)};\addlegendentry{$\beta_{\perp M}$}\addplot[red!75!black,mark=square*] coordinates {(0,1.0000) (1,1.0000) (2,1.0041) (3,0.9729) (4,1.0010)};\addlegendentry{$\beta_{\perp W}$}\end{axis}\end{tikzpicture}\caption{Deterministic noise-free rounding of exact daily reference yields across all four countries retains above-weekly (W) classification at every tested grid from 0.1 bp to 10 bp.}\label{fig:rounding}\end{figure*}
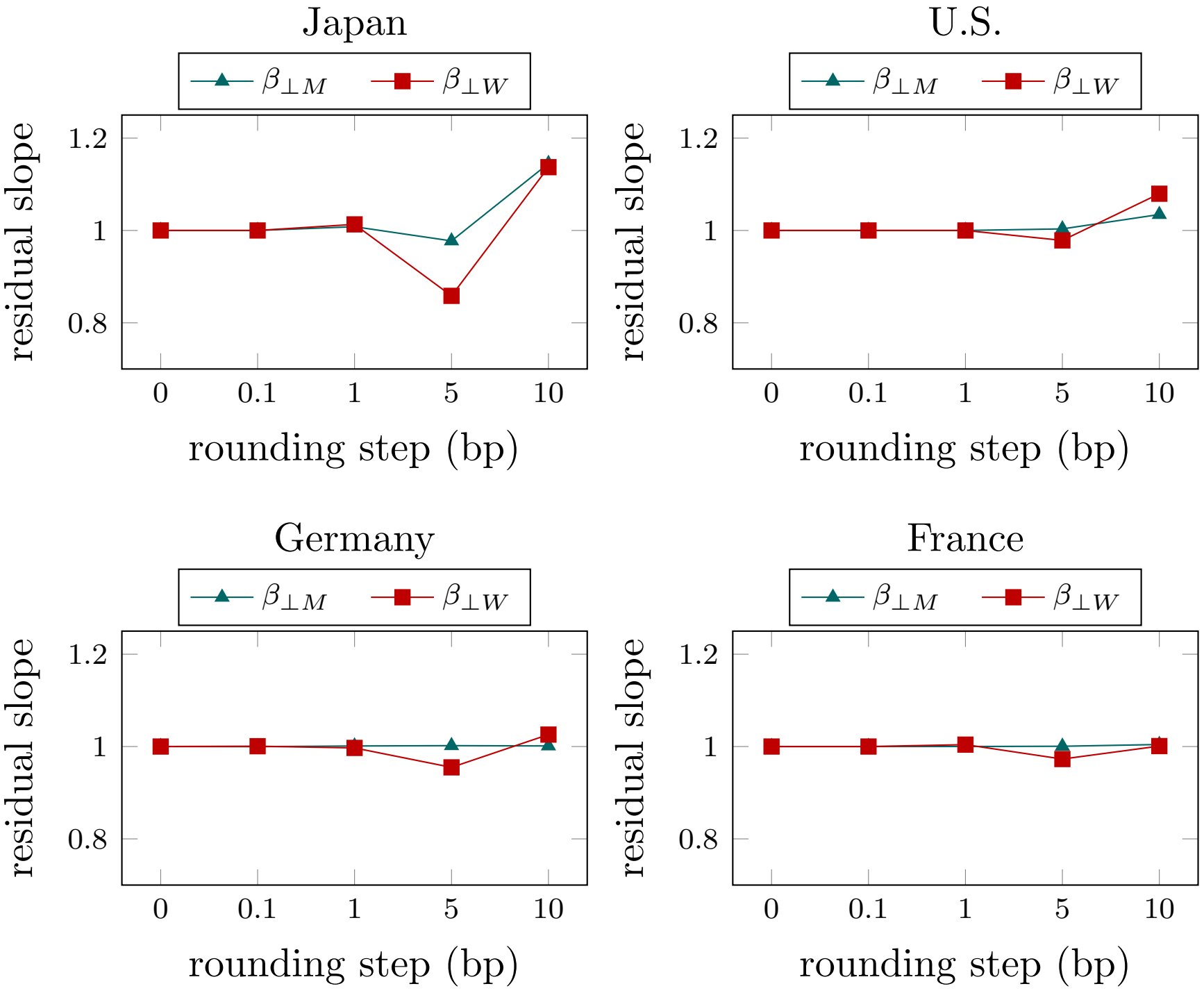

Table~\ref{tab:robust_summary} summarizes these checks for the U.S.\ above-weekly slope of the closed models. Tables~\ref{tab:wt1010}, \ref{tab:ja}, \ref{tab:repeats}, and~\ref{tab:us_label}--\ref{tab:us_label_mini} report the German \texttt{WT1010} reference-convention sensitivity, Japanese-language prompt comparison, the primary run and three repeated generations of Opus 4.5 on U.S.\ yields, and U.S.\ non-constant-maturity label sensitivity checks for Opus 4.5 and GPT-5.4-mini. Tables~\ref{tab:subperiod_profiles} and~\ref{tab:trimmed_profiles} report above-weekly slopes by pre-boundary subperiod and full profiles after excluding the highest-variance blocks across all 32 model--country cells; these two analyses are shown separately so that every cell remains readable. Figure~\ref{fig:rounding} plots the deterministic noise-free rounding ablation across 0.1--10~bp grids.
\begin{table*}[!htb]\centering\setlength{\tabcolsep}{3.5pt}\tabseven
\caption{German Bund reference-convention sensitivity across all eight models: term-structure benchmark vs.\ Bundesbank official on-the-run 10-year Bund (\texttt{WT1010}, 3,901 common dates, mean spread \ensuremath{-}3.12 bp $\pm$ 5.35 bp, daily-change correlation 0.977). All 8 of 8 models retain identical discrete gates, with 0 control flags under \texttt{WT1010}. CM: the term-structure par yield used as the main reference; WT: \texttt{WT1010}.}\label{tab:wt1010}
\begin{tabular*}{\linewidth}{@{\extracolsep{\fill}}lccll}
\toprule
Model & Gate (CM) & Gate (WT) & $\beta_{\perp Y}$ (CM) & $\beta_{\perp Y}$ (WT) \\
\midrule
Llama 3.3 70B & Y & Y & 0.23 [0.06, 0.40] & 0.22 [0.05, 0.39] \\
Gemma 3 27B & ND & ND & 0.03 [\ensuremath{-}0.17, 0.20] & 0.03 [\ensuremath{-}0.14, 0.19] \\
Gemma 3 12B & ND & ND & \ensuremath{-}0.10 [\ensuremath{-}0.46, 0.23] & \ensuremath{-}0.10 [\ensuremath{-}0.46, 0.22] \\
Olmo 3.1 32B & ND & ND & 0.02 [\ensuremath{-}0.08, 0.11] & 0.01 [\ensuremath{-}0.08, 0.11] \\
gpt-oss-120b & ND & ND & \ensuremath{-}0.23 [\ensuremath{-}0.72, 0.09] & \ensuremath{-}0.23 [\ensuremath{-}0.72, 0.07] \\
Opus 4.5 & M & M & 0.67 [0.53, 0.78] & 0.67 [0.54, 0.77] \\
GPT-5.4-mini & M & M & 0.49 [0.35, 0.61] & 0.50 [0.36, 0.62] \\
GPT-5.5 & W & W & 0.78 [0.67, 0.86] & 0.79 [0.68, 0.87] \\
\bottomrule\end{tabular*}
\par\medskip
\begin{tabular*}{\linewidth}{@{\extracolsep{\fill}}llll}
\toprule
Model & $\beta_{\perp M}$ (CM) & $\beta_{\perp M}$ (WT) & $\beta_{\perp W}$ (WT) \\
\midrule
Llama 3.3 70B & 0.16 [\ensuremath{-}0.04, 0.31] & 0.18 [\ensuremath{-}0.02, 0.32] & \ensuremath{-}0.08 [\ensuremath{-}0.24, 0.09] \\
Gemma 3 27B & 0.05 [\ensuremath{-}0.13, 0.19] & 0.05 [\ensuremath{-}0.13, 0.19] & 0.14 [\ensuremath{-}0.06, 0.39] \\
Gemma 3 12B & \ensuremath{-}0.08 [\ensuremath{-}0.31, 0.11] & \ensuremath{-}0.09 [\ensuremath{-}0.32, 0.10] & 0.07 [\ensuremath{-}0.30, 0.38] \\
Olmo 3.1 32B & 0.07 [\ensuremath{-}0.13, 0.30] & 0.06 [\ensuremath{-}0.14, 0.29] & 0.23 [\ensuremath{-}0.25, 1.04] \\
gpt-oss-120b & \ensuremath{-}0.27 [\ensuremath{-}0.88, 0.13] & \ensuremath{-}0.30 [\ensuremath{-}0.91, 0.08] & \ensuremath{-}0.21 [\ensuremath{-}0.86, 0.35] \\
Opus 4.5 & 0.49 [0.25, 0.72] & 0.49 [0.27, 0.72] & 0.10 [\ensuremath{-}0.02, 0.20] \\
GPT-5.4-mini & 0.37 [0.13, 0.58] & 0.37 [0.14, 0.59] & 0.06 [\ensuremath{-}0.07, 0.16] \\
GPT-5.5 & 0.64 [0.47, 0.78] & 0.64 [0.48, 0.78] & 0.32 [0.20, 0.43] \\
\bottomrule\end{tabular*}
\end{table*}
{}
\begin{table*}[t]\centering\setlength{\tabcolsep}{3.5pt}\tabseven
\caption{Japanese-language prompt comparison for Llama 3.3 70B, Gemma 3 27B, and Opus 4.5 (identical blocks and dates; one generation per language). All 12 cells carry 0 control flags (ND cells excluded from the warning rule); $\Delta\beta_{\perp W}$ gives the paired Japanese-minus-English block-bootstrap difference.}\label{tab:ja}
\begin{tabular*}{\linewidth}{@{\extracolsep{\fill}}llccll}
\toprule
Model & Country & Gate (EN) & Gate (JA) & $\beta_{\perp Y}$ (JA) & $\beta_{\perp M}$ (JA) \\
\midrule
Llama 3.3 70B & Japan & ND & ND & 0.02 [\ensuremath{-}0.08, 0.11] & \ensuremath{-}0.09 [\ensuremath{-}0.29, 0.06] \\
Llama 3.3 70B & U.S. & Y & ND & 0.07 [\ensuremath{-}0.24, 0.33] & \ensuremath{-}0.20 [\ensuremath{-}0.53, 0.14] \\
Llama 3.3 70B & Germany & Y & ND & \ensuremath{-}0.01 [\ensuremath{-}0.15, 0.13] & 0.09 [\ensuremath{-}0.05, 0.29] \\
Llama 3.3 70B & France & ND & ND & \ensuremath{-}0.02 [\ensuremath{-}0.22, 0.16] & \ensuremath{-}0.03 [\ensuremath{-}0.10, 0.07] \\
Gemma 3 27B & Japan & ND & Y & 0.25 [0.02, 0.52] & 0.02 [\ensuremath{-}0.10, 0.14] \\
Gemma 3 27B & U.S. & M & ND & 0.17 [\ensuremath{-}0.001, 0.34] & 0.08 [\ensuremath{-}0.14, 0.29] \\
Gemma 3 27B & Germany & ND & Y & 0.19 [0.01, 0.41] & 0.14 [\ensuremath{-}0.10, 0.35] \\
Gemma 3 27B & France & ND & ND & \ensuremath{-}0.02 [\ensuremath{-}0.34, 0.34] & \ensuremath{-}0.18 [\ensuremath{-}0.53, 0.25] \\
Opus 4.5 & Japan & M & M & 0.62 [0.47, 0.72] & 0.39 [0.20, 0.56] \\
Opus 4.5 & U.S. & W & W & 0.87 [0.83, 0.90] & 0.80 [0.73, 0.85] \\
Opus 4.5 & Germany & M & M & 0.75 [0.62, 0.85] & 0.57 [0.36, 0.77] \\
Opus 4.5 & France & M & M & 0.43 [0.28, 0.56] & 0.37 [0.19, 0.52] \\
\bottomrule\end{tabular*}
\par\medskip
\begin{tabular*}{\linewidth}{@{\extracolsep{\fill}}llll}
\toprule
Model & Country & $\beta_{\perp W}$ (JA) & $\Delta\beta_{\perp W}$ (JA$-$EN) \\
\midrule
Llama 3.3 70B & Japan & 0.08 [\ensuremath{-}0.08, 0.25] & 0.18 [\ensuremath{-}0.07, 0.43] \\
Llama 3.3 70B & U.S. & 0.31 [0.09, 0.48] & 0.34 [0.13, 0.64] \\
Llama 3.3 70B & Germany & \ensuremath{-}0.06 [\ensuremath{-}0.17, 0.09] & 0.05 [\ensuremath{-}0.17, 0.30] \\
Llama 3.3 70B & France & 0.00 [\ensuremath{-}0.10, 0.10] & 0.00 [\ensuremath{-}0.16, 0.22] \\
Gemma 3 27B & Japan & 0.11 [\ensuremath{-}0.22, 0.42] & \ensuremath{-}0.03 [\ensuremath{-}0.35, 0.30] \\
Gemma 3 27B & U.S. & \ensuremath{-}0.20 [\ensuremath{-}0.35, \ensuremath{-}0.0005] & \ensuremath{-}0.23 [\ensuremath{-}0.64, 0.23] \\
Gemma 3 27B & Germany & \ensuremath{-}0.11 [\ensuremath{-}0.33, 0.09] & \ensuremath{-}0.22 [\ensuremath{-}0.52, 0.06] \\
Gemma 3 27B & France & 0.14 [\ensuremath{-}0.02, 0.36] & 0.10 [\ensuremath{-}0.24, 0.38] \\
Opus 4.5 & Japan & 0.22 [\ensuremath{-}0.05, 0.50] & 0.24 [\ensuremath{-}0.02, 0.55] \\
Opus 4.5 & U.S. & 0.47 [0.29, 0.60] & \ensuremath{-}0.18 [\ensuremath{-}0.27, \ensuremath{-}0.06] \\
Opus 4.5 & Germany & 0.09 [\ensuremath{-}0.02, 0.20] & \ensuremath{-}0.02 [\ensuremath{-}0.15, 0.12] \\
Opus 4.5 & France & 0.15 [\ensuremath{-}0.03, 0.41] & 0.04 [\ensuremath{-}0.09, 0.26] \\
\bottomrule\end{tabular*}
\end{table*}
{}
\begin{table*}[t]\centering\setlength{\tabcolsep}{3.5pt}\tabseven
\caption{Same-prompt repeat generations for Opus 4.5 on U.S.\ 10-year yields (primary plus three independent Batch runs). All 4 runs classify as W with 0 control flags; $\Delta\beta_{\perp W}$ is the paired difference relative to the primary run. Intervals use this analysis's own bootstrap draws; for the primary run they differ from those of Table~\ref{tab:us_label} in the third decimal.}\label{tab:repeats}
\byvenue{%
\begin{adjustbox}{max width=\linewidth}\begin{tabular}{lcrlllll}
\toprule
Run & Gate & MedAE & $\beta_{\perp Y}$ & $\beta_{\perp M}$ & $\beta_{\perp W}$ & \begin{tabular}[b]{@{}r@{}}Shift-250\\lower bound\end{tabular} & $\Delta\beta_{\perp W}$ \\
\midrule
primary & W & 1.0 & 0.889 [0.838, 0.927] & 0.838 [0.747, 0.892] & 0.651 [0.460, 0.802] & \ensuremath{-}0.056 & -- \\
repeat1 & W & 1.0 & 0.892 [0.842, 0.931] & 0.844 [0.761, 0.894] & 0.661 [0.477, 0.817] & \ensuremath{-}0.083 & 0.011 [\ensuremath{-}0.013, 0.039] \\
repeat2 & W & 1.0 & 0.907 [0.856, 0.943] & 0.853 [0.770, 0.904] & 0.658 [0.469, 0.827] & \ensuremath{-}0.104 & 0.007 [\ensuremath{-}0.025, 0.041] \\
repeat3 & W & 1.0 & 0.889 [0.836, 0.926] & 0.840 [0.747, 0.893] & 0.645 [0.449, 0.798] & \ensuremath{-}0.056 & \ensuremath{-}0.005 [\ensuremath{-}0.025, 0.018] \\
\bottomrule\end{tabular}\end{adjustbox}
}{%
\begin{tabular*}{\linewidth}{@{\extracolsep{\fill}}lcrll}
\toprule
Run & Gate & MedAE & $\beta_{\perp Y}$ & $\beta_{\perp M}$ \\
\midrule
primary & W & 1.0 & 0.889 [0.838, 0.927] & 0.838 [0.747, 0.892] \\
repeat1 & W & 1.0 & 0.892 [0.842, 0.931] & 0.844 [0.761, 0.894] \\
repeat2 & W & 1.0 & 0.907 [0.856, 0.943] & 0.853 [0.770, 0.904] \\
repeat3 & W & 1.0 & 0.889 [0.836, 0.926] & 0.840 [0.747, 0.893] \\
\bottomrule\end{tabular*}
\par\medskip
\begin{tabular*}{\linewidth}{@{\extracolsep{\fill}}lclll}
\toprule
Run & Gate & $\beta_{\perp W}$ & \begin{tabular}[b]{@{}r@{}}Shift-250\\lower bound\end{tabular} & $\Delta\beta_{\perp W}$ \\
\midrule
primary & W & 0.651 [0.460, 0.802] & \ensuremath{-}0.056 & -- \\
repeat1 & W & 0.661 [0.477, 0.817] & \ensuremath{-}0.083 & 0.011 [\ensuremath{-}0.013, 0.039] \\
repeat2 & W & 0.658 [0.469, 0.827] & \ensuremath{-}0.104 & 0.007 [\ensuremath{-}0.025, 0.041] \\
repeat3 & W & 0.645 [0.449, 0.798] & \ensuremath{-}0.056 & \ensuremath{-}0.005 [\ensuremath{-}0.025, 0.018] \\
\bottomrule\end{tabular*}
}
\end{table*}
{}
\begin{table*}[ht!]\centering\setlength{\tabcolsep}{3.5pt}\tabseven
\caption{Opus 4.5 U.S.\ series-label sensitivity check substituting ``US 10-year government bond (Treasury) yield'' for ``US 10-year Treasury constant maturity yield'' (all 1,575/1,575 valid; 1,055/1,260 identical pre-boundary values, median $|\Delta| = 0.0$ bp, p90 = 2.0 bp). Primary row and U.S.\ contrasts report main-table estimates (Table~\ref{tab:full_tiers} and Table~\ref{tab:country_diffs}; level contrasts are in the code repository); paired difference uses matched bootstrap draws. Column MedAE / Blk: MedAE (bp) for the two runs, the median absolute difference between their answers for the paired row, and the number of blocks for the contrasts. The check run achieves 100/100 seed stability at \textbf{W}, \textbf{W} at $B=20{,}000$, and carries 0 control flags; paired contrasts combine wording change with run-to-run variation.}\label{tab:us_label}
\byvenue{%
\begin{tabular*}{\linewidth}{@{\extracolsep{\fill}}lccrll}
\toprule
Condition / Contrast & Gate & Flags & MedAE / Blk & $\beta_{\mathrm{level}}$ & $\beta_{\perp Y}$ \\
\midrule
Primary (constant maturity) & W & 0 & 1.0 & 1.004 [1.001, 1.009] & 0.889 [0.839, 0.929] \\
Non-CM phrasing check & W & 0 & 1.0 & 1.002 [0.999, 1.006] & 0.905 [0.862, 0.939] \\
Paired diff.\ (Check $-$ Primary) & -- & -- & med.\ 0.0 bp & \ensuremath{-}0.002 [\ensuremath{-}0.004, \ensuremath{-}0.0003] & 0.016 [0.001, 0.035] \\
Primary: U.S. $-$ Japan & -- & -- & 60 & 0.013 [0.005, 0.022] & 0.334 [0.154, 0.499] \\
Non-CM Check: U.S. $-$ Japan & -- & -- & 60 & 0.011 [0.003, 0.020] & 0.351 [0.179, 0.510] \\
Primary: U.S. $-$ Germany & -- & -- & 60 & 0.038 [0.026, 0.050] & 0.216 [0.123, 0.331] \\
Non-CM Check: U.S. $-$ Germany & -- & -- & 60 & 0.036 [0.025, 0.048] & 0.232 [0.136, 0.348] \\
Primary: U.S. $-$ France & -- & -- & 60 & \ensuremath{-}0.001 [\ensuremath{-}0.015, 0.012] & 0.457 [0.332, 0.581] \\
Non-CM Check: U.S. $-$ France & -- & -- & 60 & \ensuremath{-}0.003 [\ensuremath{-}0.016, 0.011] & 0.473 [0.345, 0.605] \\
\bottomrule\end{tabular*}
\par\medskip
\begin{tabular*}{\linewidth}{@{\extracolsep{\fill}}lll}
\toprule
Condition / Contrast & $\beta_{\perp M}$ & $\beta_{\perp W}$ \\
\midrule
Primary (constant maturity) & 0.838 [0.748, 0.892] & 0.651 [0.458, 0.803] \\
Non-CM phrasing check & 0.846 [0.767, 0.896] & 0.648 [0.461, 0.806] \\
Paired diff.\ (Check $-$ Primary) & 0.007 [\ensuremath{-}0.012, 0.033] & \ensuremath{-}0.002 [\ensuremath{-}0.035, 0.033] \\
Primary: U.S. $-$ Japan & 0.564 [0.435, 0.680] & 0.678 [0.480, 0.818] \\
Non-CM Check: U.S. $-$ Japan & 0.571 [0.436, 0.678] & 0.676 [0.481, 0.814] \\
Primary: U.S. $-$ Germany & 0.345 [0.145, 0.548] & 0.543 [0.310, 0.728] \\
Non-CM Check: U.S. $-$ Germany & 0.353 [0.152, 0.556] & 0.540 [0.321, 0.712] \\
Primary: U.S. $-$ France & 0.496 [0.406, 0.615] & 0.548 [0.330, 0.661] \\
Non-CM Check: U.S. $-$ France & 0.503 [0.413, 0.631] & 0.546 [0.348, 0.649] \\
\bottomrule\end{tabular*}
}{%
\setlength{\tabcolsep}{1.8pt}%
\begin{tabular*}{\linewidth}{@{\extracolsep{\fill}}lccrl}
\toprule
Condition / Contrast & Gate & Flags & MedAE / Blk & $\beta_{\mathrm{level}}$ \\
\midrule
Primary (constant maturity) & W & 0 & 1.0 & 1.004 [1.001, 1.009] \\
Non-CM phrasing check & W & 0 & 1.0 & 1.002 [0.999, 1.006] \\
Paired diff.\ (Check $-$ Primary) & -- & -- & med.\ 0.0 bp & \ensuremath{-}0.002 [\ensuremath{-}0.004, \ensuremath{-}0.0003] \\
Primary: U.S. $-$ Japan & -- & -- & 60 & 0.013 [0.005, 0.022] \\
Non-CM Check: U.S. $-$ Japan & -- & -- & 60 & 0.011 [0.003, 0.020] \\
Primary: U.S. $-$ Germany & -- & -- & 60 & 0.038 [0.026, 0.050] \\
Non-CM Check: U.S. $-$ Germany & -- & -- & 60 & 0.036 [0.025, 0.048] \\
Primary: U.S. $-$ France & -- & -- & 60 & \ensuremath{-}0.001 [\ensuremath{-}0.015, 0.012] \\
Non-CM Check: U.S. $-$ France & -- & -- & 60 & \ensuremath{-}0.003 [\ensuremath{-}0.016, 0.011] \\
\bottomrule\end{tabular*}
\par\medskip
\begin{tabular*}{\linewidth}{@{\extracolsep{\fill}}llll}
\toprule
Condition / Contrast & $\beta_{\perp Y}$ & $\beta_{\perp M}$ & $\beta_{\perp W}$ \\
\midrule
Primary (constant maturity) & 0.889 [0.839, 0.929] & 0.838 [0.748, 0.892] & 0.651 [0.458, 0.803] \\
Non-CM phrasing check & 0.905 [0.862, 0.939] & 0.846 [0.767, 0.896] & 0.648 [0.461, 0.806] \\
Paired diff.\ (Check $-$ Primary) & 0.016 [0.001, 0.035] & 0.007 [\ensuremath{-}0.012, 0.033] & \ensuremath{-}0.002 [\ensuremath{-}0.035, 0.033] \\
Primary: U.S. $-$ Japan & 0.334 [0.154, 0.499] & 0.564 [0.435, 0.680] & 0.678 [0.480, 0.818] \\
Non-CM Check: U.S. $-$ Japan & 0.351 [0.179, 0.510] & 0.571 [0.436, 0.678] & 0.676 [0.481, 0.814] \\
Primary: U.S. $-$ Germany & 0.216 [0.123, 0.331] & 0.345 [0.145, 0.548] & 0.543 [0.310, 0.728] \\
Non-CM Check: U.S. $-$ Germany & 0.232 [0.136, 0.348] & 0.353 [0.152, 0.556] & 0.540 [0.321, 0.712] \\
Primary: U.S. $-$ France & 0.457 [0.332, 0.581] & 0.496 [0.406, 0.615] & 0.548 [0.330, 0.661] \\
Non-CM Check: U.S. $-$ France & 0.473 [0.345, 0.605] & 0.503 [0.413, 0.631] & 0.546 [0.348, 0.649] \\
\bottomrule\end{tabular*}
}
\end{table*}
{}
\begin{table*}[ht!]\centering\setlength{\tabcolsep}{3.5pt}\tabseven
\caption{GPT-5.4-mini U.S.\ series-label sensitivity check substituting ``US 10-year government bond (Treasury) yield'' for ``US 10-year Treasury constant maturity yield'' (all 1,575/1,575 valid; 485/1,260 identical pre-boundary values, median $|\Delta| = 1.0$ bp, p90 = 4.0 bp). Primary row and U.S.\ contrasts report main-table estimates (Table~\ref{tab:full_tiers} and Table~\ref{tab:country_diffs}; level contrasts are in the code repository); paired difference uses matched bootstrap draws. Column MedAE / Blk as in Table~\ref{tab:us_label}. The check run achieves 100/100 seed stability at \textbf{W}, \textbf{W} at $B=20{,}000$, and carries 0 control flags; paired contrasts combine wording change with run-to-run variation.}\label{tab:us_label_mini}
\byvenue{%
\begin{tabular*}{\linewidth}{@{\extracolsep{\fill}}lccrll}
\toprule
Condition / Contrast & Gate & Flags & MedAE / Blk & $\beta_{\mathrm{level}}$ & $\beta_{\perp Y}$ \\
\midrule
Primary (constant maturity) & W & 0 & 1.0 & 1.001 [0.998, 1.005] & 0.807 [0.707, 0.880] \\
Non-CM phrasing check & W & 0 & 2.0 & 0.998 [0.994, 1.003] & 0.815 [0.719, 0.883] \\
Paired diff.\ (Check $-$ Primary) & -- & -- & med.\ 1.0 bp & \ensuremath{-}0.003 [\ensuremath{-}0.006, \ensuremath{-}0.0001] & 0.008 [\ensuremath{-}0.017, 0.037] \\
Primary: U.S. $-$ Japan & -- & -- & 60 & 0.020 [0.007, 0.033] & 0.690 [0.574, 0.789] \\
Non-CM Check: U.S. $-$ Japan & -- & -- & 60 & 0.017 [0.005, 0.029] & 0.698 [0.576, 0.797] \\
Primary: U.S. $-$ Germany & -- & -- & 60 & 0.039 [0.025, 0.053] & 0.313 [0.200, 0.447] \\
Non-CM Check: U.S. $-$ Germany & -- & -- & 60 & 0.037 [0.022, 0.050] & 0.321 [0.212, 0.452] \\
Primary: U.S. $-$ France & -- & -- & 60 & 0.008 [\ensuremath{-}0.020, 0.032] & 0.613 [0.512, 0.715] \\
Non-CM Check: U.S. $-$ France & -- & -- & 60 & 0.005 [\ensuremath{-}0.025, 0.032] & 0.621 [0.527, 0.727] \\
\bottomrule\end{tabular*}
\par\medskip
\begin{tabular*}{\linewidth}{@{\extracolsep{\fill}}lll}
\toprule
Condition / Contrast & $\beta_{\perp M}$ & $\beta_{\perp W}$ \\
\midrule
Primary (constant maturity) & 0.704 [0.542, 0.801] & 0.527 [0.267, 0.699] \\
Non-CM phrasing check & 0.721 [0.565, 0.819] & 0.486 [0.225, 0.673] \\
Paired diff.\ (Check $-$ Primary) & 0.017 [\ensuremath{-}0.018, 0.054] & \ensuremath{-}0.041 [\ensuremath{-}0.146, 0.065] \\
Primary: U.S. $-$ Japan & 0.680 [0.518, 0.794] & 0.596 [0.280, 0.876] \\
Non-CM Check: U.S. $-$ Japan & 0.697 [0.534, 0.814] & 0.556 [0.209, 0.832] \\
Primary: U.S. $-$ Germany & 0.335 [0.170, 0.529] & 0.480 [0.222, 0.671] \\
Non-CM Check: U.S. $-$ Germany & 0.352 [0.192, 0.549] & 0.440 [0.173, 0.641] \\
Primary: U.S. $-$ France & 0.624 [0.490, 0.788] & 0.593 [0.071, 0.955] \\
Non-CM Check: U.S. $-$ France & 0.641 [0.518, 0.793] & 0.552 [0.017, 0.921] \\
\bottomrule\end{tabular*}
}{%
\setlength{\tabcolsep}{1.8pt}%
\begin{tabular*}{\linewidth}{@{\extracolsep{\fill}}lccrl}
\toprule
Condition / Contrast & Gate & Flags & MedAE / Blk & $\beta_{\mathrm{level}}$ \\
\midrule
Primary (constant maturity) & W & 0 & 1.0 & 1.001 [0.998, 1.005] \\
Non-CM phrasing check & W & 0 & 2.0 & 0.998 [0.994, 1.003] \\
Paired diff.\ (Check $-$ Primary) & -- & -- & med.\ 1.0 bp & \ensuremath{-}0.003 [\ensuremath{-}0.006, \ensuremath{-}0.0001] \\
Primary: U.S. $-$ Japan & -- & -- & 60 & 0.020 [0.007, 0.033] \\
Non-CM Check: U.S. $-$ Japan & -- & -- & 60 & 0.017 [0.005, 0.029] \\
Primary: U.S. $-$ Germany & -- & -- & 60 & 0.039 [0.025, 0.053] \\
Non-CM Check: U.S. $-$ Germany & -- & -- & 60 & 0.037 [0.022, 0.050] \\
Primary: U.S. $-$ France & -- & -- & 60 & 0.008 [\ensuremath{-}0.020, 0.032] \\
Non-CM Check: U.S. $-$ France & -- & -- & 60 & 0.005 [\ensuremath{-}0.025, 0.032] \\
\bottomrule\end{tabular*}
\par\medskip
\begin{tabular*}{\linewidth}{@{\extracolsep{\fill}}llll}
\toprule
Condition / Contrast & $\beta_{\perp Y}$ & $\beta_{\perp M}$ & $\beta_{\perp W}$ \\
\midrule
Primary (constant maturity) & 0.807 [0.707, 0.880] & 0.704 [0.542, 0.801] & 0.527 [0.267, 0.699] \\
Non-CM phrasing check & 0.815 [0.719, 0.883] & 0.721 [0.565, 0.819] & 0.486 [0.225, 0.673] \\
Paired diff.\ (Check $-$ Primary) & 0.008 [\ensuremath{-}0.017, 0.037] & 0.017 [\ensuremath{-}0.018, 0.054] & \ensuremath{-}0.041 [\ensuremath{-}0.146, 0.065] \\
Primary: U.S. $-$ Japan & 0.690 [0.574, 0.789] & 0.680 [0.518, 0.794] & 0.596 [0.280, 0.876] \\
Non-CM Check: U.S. $-$ Japan & 0.698 [0.576, 0.797] & 0.697 [0.534, 0.814] & 0.556 [0.209, 0.832] \\
Primary: U.S. $-$ Germany & 0.313 [0.200, 0.447] & 0.335 [0.170, 0.529] & 0.480 [0.222, 0.671] \\
Non-CM Check: U.S. $-$ Germany & 0.321 [0.212, 0.452] & 0.352 [0.192, 0.549] & 0.440 [0.173, 0.641] \\
Primary: U.S. $-$ France & 0.613 [0.512, 0.715] & 0.624 [0.490, 0.788] & 0.593 [0.071, 0.955] \\
Non-CM Check: U.S. $-$ France & 0.621 [0.527, 0.727] & 0.641 [0.518, 0.793] & 0.552 [0.017, 0.921] \\
\bottomrule\end{tabular*}
}
\end{table*}
{}
\FloatBarrier
{\tabeight\setlength{\tabcolsep}{4.5pt}\begin{longtable}{llcll}
\caption{Subperiod profiles: 2011--2016 (31 blocks, eligible for sequential classification when at least 30 are valid) and 2017--2022 (29 blocks, below the 30-block gate floor; intervals are descriptive). Values are above-weekly slopes $\beta_{\perp W}$ with 95\% block-bootstrap intervals. UD: fewer than 30 valid blocks, or $>10\%$ unsolvable bootstrap draws (Section~\ref{sec:labels}).}\label{tab:subperiod_profiles}\\*
\toprule Model & Mkt & 11--16 Gate & 11--16 $\beta_{\perp W}$ & 17--22 $\beta_{\perp W}$ \\ \midrule\endfirsthead
\endhead
Llama & JP & ND & \ensuremath{-}0.10 [\ensuremath{-}0.24, 0.01] & \ensuremath{-}0.09 [\ensuremath{-}0.44, 0.40] \\*
Llama & US & Y & \ensuremath{-}0.38 [\ensuremath{-}0.83, \ensuremath{-}0.01] & 0.16 [\ensuremath{-}0.30, 0.41] \\*
Llama & DE & Y & \ensuremath{-}0.15 [\ensuremath{-}0.44, 0.07] & \ensuremath{-}0.06 [\ensuremath{-}0.29, 0.19] \\*
Llama & FR & ND & \ensuremath{-}0.03 [\ensuremath{-}0.41, 0.11] & 0.04 [\ensuremath{-}0.22, 0.41] \\*
G27B & JP & ND & 0.07 [\ensuremath{-}0.02, 0.24] & 0.28 [\ensuremath{-}0.07, 0.56] \\*
G27B & US & Y & 0.02 [\ensuremath{-}0.19, 0.20] & 0.04 [\ensuremath{-}0.70, 0.38] \\*
G27B & DE & ND & 0.28 [\ensuremath{-}0.02, 0.71] & \ensuremath{-}0.07 [\ensuremath{-}0.49, 0.18] \\*
G27B & FR & ND & 0.03 [\ensuremath{-}0.05, 0.19] & 0.06 [\ensuremath{-}0.35, 0.79] \\*
G12B & JP & ND & \ensuremath{-}0.78 [\ensuremath{-}2.49, 0.63] & 0.45 [\ensuremath{-}0.75, 1.43] \\*
G12B & US & Y & 0.00 [\ensuremath{-}0.12, 0.17] & \ensuremath{-}0.02 [\ensuremath{-}0.32, 0.18] \\*
G12B & DE & ND & \ensuremath{-}0.10 [\ensuremath{-}0.47, 0.30] & 0.13 [\ensuremath{-}0.80, 0.70] \\*
G12B & FR & ND & \ensuremath{-}0.12 [\ensuremath{-}0.79, 0.18] & \ensuremath{-}0.13 [\ensuremath{-}0.50, 0.43] \\*
Olmo & JP & ND & \ensuremath{-}1.32 [\ensuremath{-}2.88, \ensuremath{-}0.13] & 0.54 [\ensuremath{-}1.13, 2.70] \\*
Olmo & US & UD & \ensuremath{-}0.02 [\ensuremath{-}0.13, 0.07] & \ensuremath{-}0.16 [\ensuremath{-}0.53, \ensuremath{-}0.01] \\*
Olmo & DE & ND & 0.59 [\ensuremath{-}0.18, 1.97] & \ensuremath{-}0.19 [\ensuremath{-}0.44, 0.10] \\*
Olmo & FR & ND & \ensuremath{-}0.11 [\ensuremath{-}0.41, \ensuremath{-}0.01] & 0.21 [\ensuremath{-}0.22, 0.72] \\*
OSS & JP & ND & 2.12 [0.27, 4.99] & 0.10 [\ensuremath{-}0.58, 0.80] \\*
OSS & US & ND & 0.22 [\ensuremath{-}0.33, 0.84] & 0.23 [\ensuremath{-}0.48, 2.08] \\*
OSS & DE & ND & 0.04 [\ensuremath{-}0.85, 0.94] & \ensuremath{-}0.19 [\ensuremath{-}1.26, 0.74] \\*
OSS & FR & ND & \ensuremath{-}0.70 [\ensuremath{-}2.00, 0.19] & 0.13 [\ensuremath{-}0.92, 1.38] \\*
Opus & JP & M & \ensuremath{-}0.06 [\ensuremath{-}0.14, 0.04] & 0.05 [\ensuremath{-}0.11, 0.16] \\*
Opus & US & W & 0.43 [0.28, 0.56] & 0.77 [0.52, 0.93] \\*
Opus & DE & M & 0.09 [\ensuremath{-}0.09, 0.26] & 0.13 [0.04, 0.19] \\*
Opus & FR & M & 0.14 [\ensuremath{-}0.003, 0.39] & 0.06 [\ensuremath{-}0.21, 0.35] \\*
Mini & JP & ND & \ensuremath{-}0.06 [\ensuremath{-}0.34, 0.21] & \ensuremath{-}0.10 [\ensuremath{-}0.25, 0.06] \\*
Mini & US & W & 0.26 [0.15, 0.37] & 0.67 [0.31, 0.84] \\*
Mini & DE & M & 0.00 [\ensuremath{-}0.21, 0.18] & 0.10 [\ensuremath{-}0.01, 0.17] \\*
Mini & FR & ND & \ensuremath{-}0.43 [\ensuremath{-}0.59, \ensuremath{-}0.06] & 0.45 [\ensuremath{-}0.31, 0.90] \\*
GPT-5.5 & JP & M & 0.04 [\ensuremath{-}0.08, 0.19] & \ensuremath{-}0.02 [\ensuremath{-}0.12, 0.13] \\*
GPT-5.5 & US & W & 0.79 [0.71, 0.88] & 1.00 [0.92, 1.03] \\*
GPT-5.5 & DE & W & 0.21 [0.05, 0.35] & 0.48 [0.32, 0.65] \\*
GPT-5.5 & FR & Y & \ensuremath{-}0.11 [\ensuremath{-}0.29, 0.03] & 0.19 [\ensuremath{-}0.10, 0.40] \\*
\bottomrule
\end{longtable}}
{}
{\tabeight\setlength{\tabcolsep}{4.5pt}\begin{longtable}{llclll}
\caption{Profiles after excluding the six highest within-block variance blocks per country (top 10\%, 54 blocks retained). All 32 model--country cells are reported with 95\% whole-block bootstrap intervals.}\label{tab:trimmed_profiles}\\*
\toprule Model & Mkt & Gate & Trim $\beta_{\perp Y}$ & Trim $\beta_{\perp M}$ & Trim $\beta_{\perp W}$ \\ \midrule\endfirsthead
\endhead
Llama & JP & ND & 0.07 [\ensuremath{-}0.02, 0.19] & 0.10 [\ensuremath{-}0.06, 0.29] & 0.01 [\ensuremath{-}0.11, 0.17] \\*
Llama & US & Y & 0.25 [0.06, 0.43] & 0.06 [\ensuremath{-}0.07, 0.20] & \ensuremath{-}0.21 [\ensuremath{-}0.54, 0.07] \\*
Llama & DE & Y & 0.15 [0.001, 0.33] & 0.02 [\ensuremath{-}0.15, 0.18] & \ensuremath{-}0.11 [\ensuremath{-}0.37, 0.10] \\*
Llama & FR & ND & 0.14 [\ensuremath{-}0.15, 0.42] & 0.01 [\ensuremath{-}0.09, 0.10] & \ensuremath{-}0.19 [\ensuremath{-}0.39, 0.02] \\*
G27B & JP & ND & 0.08 [\ensuremath{-}0.07, 0.24] & 0.03 [\ensuremath{-}0.03, 0.11] & 0.12 [\ensuremath{-}0.01, 0.31] \\*
G27B & US & Y & 0.26 [0.09, 0.43] & 0.04 [\ensuremath{-}0.05, 0.16] & \ensuremath{-}0.28 [\ensuremath{-}0.55, \ensuremath{-}0.03] \\*
G27B & DE & ND & \ensuremath{-}0.14 [\ensuremath{-}0.35, 0.06] & \ensuremath{-}0.09 [\ensuremath{-}0.23, 0.03] & 0.11 [\ensuremath{-}0.25, 0.48] \\*
G27B & FR & ND & 0.09 [\ensuremath{-}0.17, 0.42] & \ensuremath{-}0.10 [\ensuremath{-}0.25, 0.01] & 0.15 [\ensuremath{-}0.17, 0.60] \\*
G12B & JP & ND & 2.17 [\ensuremath{-}0.81, 6.54] & 0.39 [\ensuremath{-}1.59, 2.41] & \ensuremath{-}0.46 [\ensuremath{-}2.39, 1.02] \\*
G12B & US & Y & 0.17 [0.01, 0.40] & 0.19 [\ensuremath{-}0.07, 0.55] & 0.01 [\ensuremath{-}0.13, 0.17] \\*
G12B & DE & ND & 0.11 [\ensuremath{-}0.25, 0.44] & \ensuremath{-}0.12 [\ensuremath{-}0.47, 0.21] & 0.00 [\ensuremath{-}0.55, 0.52] \\*
G12B & FR & ND & \ensuremath{-}0.02 [\ensuremath{-}0.39, 0.54] & 0.00 [\ensuremath{-}0.39, 0.38] & \ensuremath{-}0.03 [\ensuremath{-}0.53, 0.36] \\*
Olmo & JP & ND & \ensuremath{-}0.35 [\ensuremath{-}1.20, 0.50] & \ensuremath{-}0.01 [\ensuremath{-}0.41, 0.44] & \ensuremath{-}0.34 [\ensuremath{-}1.31, 0.67] \\*
Olmo & US & ND & 0.20 [\ensuremath{-}0.09, 0.65] & 0.17 [\ensuremath{-}0.05, 0.52] & \ensuremath{-}0.19 [\ensuremath{-}0.47, 0.004] \\*
Olmo & DE & ND & \ensuremath{-}0.01 [\ensuremath{-}0.17, 0.19] & 0.06 [\ensuremath{-}0.23, 0.46] & 0.49 [\ensuremath{-}0.16, 1.62] \\*
Olmo & FR & ND & 0.19 [\ensuremath{-}0.15, 0.53] & \ensuremath{-}0.06 [\ensuremath{-}0.34, 0.11] & 0.05 [\ensuremath{-}0.41, 0.47] \\*
OSS & JP & ND & 0.12 [\ensuremath{-}0.33, 0.49] & 0.10 [\ensuremath{-}0.65, 0.91] & 2.60 [0.70, 4.95] \\*
OSS & US & ND & \ensuremath{-}0.06 [\ensuremath{-}0.26, 0.18] & 0.04 [\ensuremath{-}0.28, 0.37] & 0.54 [\ensuremath{-}0.35, 1.81] \\*
OSS & DE & ND & \ensuremath{-}0.50 [\ensuremath{-}1.29, 0.12] & \ensuremath{-}0.47 [\ensuremath{-}1.38, 0.20] & \ensuremath{-}0.11 [\ensuremath{-}1.08, 0.85] \\*
OSS & FR & ND & \ensuremath{-}0.28 [\ensuremath{-}0.64, 0.10] & \ensuremath{-}0.26 [\ensuremath{-}0.70, 0.17] & \ensuremath{-}0.41 [\ensuremath{-}1.74, 0.77] \\*
Opus & JP & M & 0.37 [0.26, 0.46] & 0.22 [0.10, 0.37] & \ensuremath{-}0.01 [\ensuremath{-}0.10, 0.07] \\*
Opus & US & W & 0.86 [0.82, 0.90] & 0.76 [0.69, 0.82] & 0.51 [0.41, 0.62] \\*
Opus & DE & M & 0.57 [0.42, 0.68] & 0.33 [0.23, 0.44] & 0.02 [\ensuremath{-}0.10, 0.13] \\*
Opus & FR & M & 0.45 [0.31, 0.58] & 0.25 [0.13, 0.35] & 0.10 [\ensuremath{-}0.08, 0.28] \\*
Mini & JP & ND & 0.05 [\ensuremath{-}0.02, 0.14] & 0.05 [\ensuremath{-}0.03, 0.15] & \ensuremath{-}0.13 [\ensuremath{-}0.33, 0.10] \\*
Mini & US & W & 0.73 [0.64, 0.81] & 0.57 [0.46, 0.67] & 0.28 [0.19, 0.38] \\*
Mini & DE & M & 0.32 [0.21, 0.42] & 0.13 [0.05, 0.20] & \ensuremath{-}0.02 [\ensuremath{-}0.20, 0.13] \\*
Mini & FR & ND & 0.10 [\ensuremath{-}0.05, 0.22] & \ensuremath{-}0.07 [\ensuremath{-}0.22, 0.06] & \ensuremath{-}0.07 [\ensuremath{-}0.51, 0.37] \\*
GPT-5.5 & JP & W & 0.36 [0.28, 0.45] & 0.20 [0.09, 0.30] & 0.13 [0.03, 0.24] \\*
GPT-5.5 & US & W & 0.95 [0.93, 0.98] & 0.91 [0.87, 0.95] & 0.83 [0.77, 0.89] \\*
GPT-5.5 & DE & W & 0.69 [0.57, 0.80] & 0.47 [0.38, 0.55] & 0.23 [0.11, 0.33] \\*
GPT-5.5 & FR & Y & 0.33 [0.12, 0.50] & 0.09 [\ensuremath{-}0.04, 0.20] & \ensuremath{-}0.10 [\ensuremath{-}0.28, 0.11] \\*
\bottomrule
\end{longtable}}
{}
{}

\FloatBarrier
\section{Provenance of the reported numbers}\label{app:repro}
We generate the main tables, figures, and reported numerical results from saved aggregate results. SHA-256 digests identify the fixed reference series, block definitions, parsed model answers, and the scoring code used in the label checks. The sensitivity analyses use these fixed inputs and retain the primary scoring procedure as their reference.

The tables in this document summarize several analyses over countries, noise levels, or models. From the same aggregate results, the table generator in the code repository (\url{https://github.com/yukioda-research/rcrt}) also writes the complete grids:
\providecommand{\closinglistpage}{}\closinglistpage
\begin{itemize}\tightlist
\item calibration rates for the 26 scenarios in each country--noise condition;
\item stress-test rates for the six anchor-only rules with Wilson intervals;
\item detection rates, Wilson intervals, and label distributions at every point of the power-floor grids;
\item paired contrasts across the seven models scored first, six country pairs, and four coefficients;
\item 125-, 250-, and 375-observation shifted-date, post-boundary, and recent-block estimates for the 28 cells of the seven models scored first;
\item tier profiles at every rounding step; and
\item subperiod residual standard deviations and complete tier profiles by subperiod and after excluding the highest-variance blocks for the 28 cells of the seven models scored first.
\end{itemize}

{}
\end{document}